\documentclass[10pt,twocolumn,letterpaper]{article}

\PassOptionsToPackage{numbers, sort}{natbib}
\PassOptionsToPackage{hyphens}{url} %

\usepackage[utf8]{inputenc} %
\usepackage[T1]{fontenc}    %
\usepackage{booktabs}       %
\usepackage{amsfonts}       %
\usepackage{nicefrac}       %
\usepackage{microtype}      %
\usepackage[dvipsnames]{xcolor}         %
\usepackage{setspace}
\usepackage{titletoc}
\usepackage[framemethod=TikZ]{mdframed}
\usepackage{graphicx}
\usepackage{comment} %
\usepackage{caption}
\usepackage[accsupp]{axessibility}  %
\usepackage{colortbl}
\usepackage{lipsum}
\usepackage{soul}
\usepackage{caption}
\usepackage{multirow}
\usepackage{multicol}
\usepackage{xspace}
\usepackage{wrapfig} %
\usepackage{siunitx}
\usepackage{makecell}
\usepackage[normalem]{ulem}

\definecolor{cvprblue}{rgb}{0.21,0.49,0.74}
\usepackage[pagebackref,breaklinks,colorlinks,allcolors=cvprblue]{hyperref}
\usepackage[pagenumbers]{cvpr} %
\def\confName{CVPR}
\def\confYear{2027}

\renewcommand{\paragraph}[1]{\vspace{1mm}\noindent\textbf{#1}}

\newcommand{\methodname}{Fortuna}
\newcommand{\methodP}{Fortuna-P}
\newcommand{\methodS}{Fortuna-S}
\newcommand{\verifiername}{Fortuna Verifier} %
\newcommand{\verifiernameshort}{FV}  %

\newcommand{\vaeD}{D_\text{VAE}} %
\newcommand{\vaeE}{E_\text{VAE}} %
\newcommand{\mcG}{\mathcal{G}} %
\newcommand{\mcY}{\mathcal{Y}} %
\newcommand{\mcL}{\mathcal{L}} %
\newcommand{\mcD}{\mathcal{D}} %
\newcommand{\mcDlat}{\mathcal{D}_\text{latent}} %
\newcommand{\mcDpref}{\mathcal{D}_\text{pref}} %
\newcommand{\mcS}{\mathcal{S}} %
\newcommand{\mllm}{\mathcal{M}} %
\newcommand{\mcV}{\mathcal{V}} %
\newcommand{\mcVlat}{\mathcal{V}_\text{latent}} %
\newcommand{\bfe}{\mathbf{e}} %
\newcommand{\elat}{\bfe_\text{lat}} %
\newcommand{\eimg}{\bfe_\text{img}} %

\AtBeginDocument{ %
    \crefname{figure}{Fig.}{Figs.}
    \Crefname{figure}{Figure}{Figures}
    \crefname{section}{Sec.}{Secs.}
    \Crefname{section}{Section}{Sections}
    \crefname{table}{Tab.}{Tabs.}
    \Crefname{table}{Table}{Tables}
    \crefname{equation}{Eq.}{Eqs.}
    \Crefname{equation}{Equation}{Equations}
}

\makeatletter
\DeclareRobustCommand\onedot{\futurelet\@let@token\@onedot}
\def\@onedot{\ifx\@let@token.\else.\null\fi\xspace}

\def\eg{\emph{e.g}\onedot} 
\def\ie{\emph{i.e}\onedot} 
 
 \def\vs{\emph{vs}\onedot}

\makeatother

\title{Efficient Inference-Time Scaling for Text-to-Image Flow Models}

\author{
Shivank Saxena$^1$, \hspace{0.1cm}
Dhruv Srivastava$^{1,2}$, \hspace{0.1cm}
Aishwarya Agarwal$^{1,2}$, \hspace{0.1cm}
Vineet Gandhi$^1$, \hspace{0.1cm}
Makarand Tapaswi$^1$\\
$^1$CVIT, IIIT Hyderabad, India \hspace{0.5cm}
$^2$Adobe Research, Bengaluru, India \\
{\small \url{http://katha-ai.github.io/projects/fortuna} }
}

\begin{document}

\twocolumn[{%
\renewcommand\twocolumn[1][]{#1}%
\maketitle

\centering
\vspace{-2mm}
\includegraphics[width=0.99\linewidth]{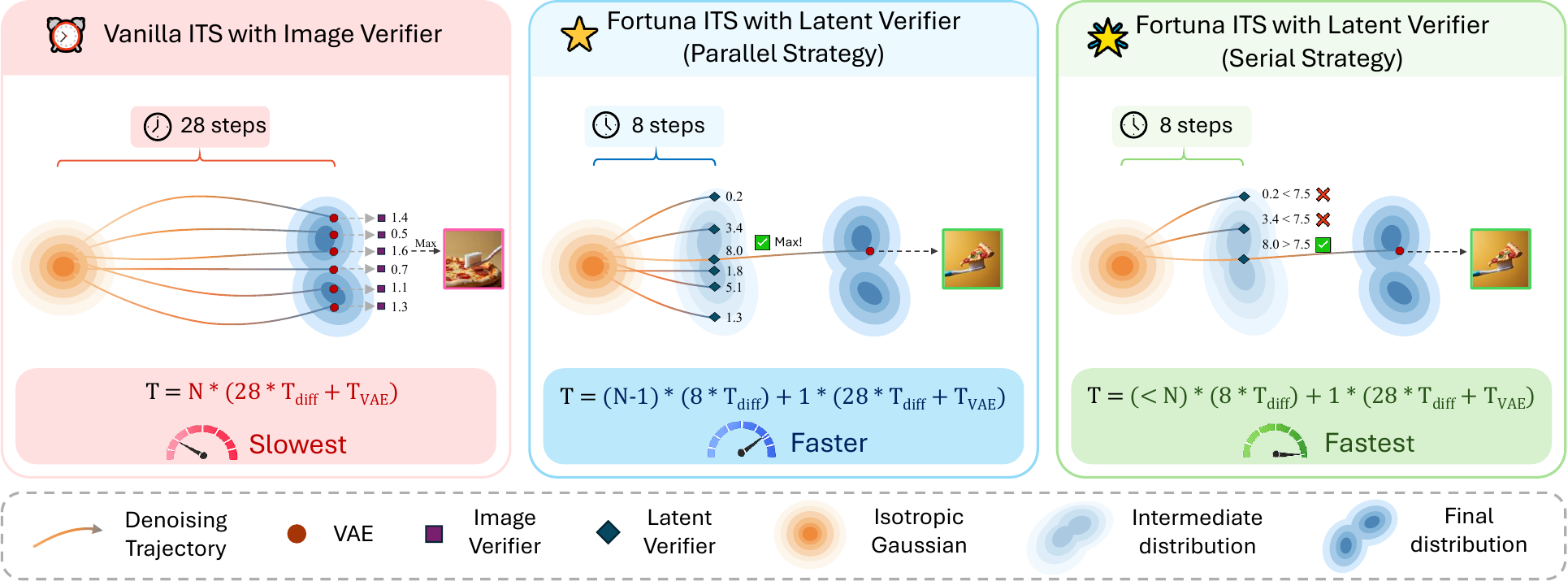}
\vspace{-2mm}
\captionof{figure}{We propose \textbf{\methodname{}}, an efficient ITS approach that scores candidates directly in the latent space bypassing the full reverse diffusion process and VAE decoding. Illustrated for FLUX.1-dev with 28 reverse diffusion steps, vanilla ITS runs each seed incurring a high compute cost. Instead, \methodname{} estimates the clean latent at step 8, and all candidates are evaluated here (parallel, middle); or the first that scores $>$ a threshold is selected (serial, right). In both cases, only one seed goes through all reverse diffusion steps and VAE denoising.}
\label{fig:teaser}
\vspace{6mm}
}]
\maketitle

\begin{abstract}
Inference-time scaling (ITS) improves text-to-image (T2I) diffusion models by generating several candidates from different noise seeds and selecting the one that best matches the prompt. 
However, ITS is expensive because each candidate must be fully denoised and decoded by the VAE before it can be scored.
ITS is also limited by its verifier, common verifiers do not reliably score complex compositional prompts, which are the prompts where ITS is needed most.
We propose \textbf{\emph{\methodname{}}}, an efficient ITS framework that addresses both problems.
\emph{\methodname{}} estimates the clean latent at an early denoising step and scores candidates directly in the latent space, using a lightweight mapper that adapts an image verifier to latents.
Only the selected candidate is fully denoised and decoded.
To improve scoring, we fine-tune a CLIP-based verifier with preference-based training on synthetic data with hard negatives. \methodname{} has two variants: \methodP{} scores all candidates in parallel, and \methodS{} scores them one by one and stops at the first candidate above a score threshold. Experiments on GenEval and DrawBench show that \methodname{} improves compositional generation at a fraction of the computational cost.
With FLUX.1-dev, our lightweight verifier outperforms an 8.8B vision-language verifier by 6.8\%, and \methodP{} and \methodS{} reduce inference time by 71\% and 90\% compared with standard ITS.

\end{abstract}

\section{Introduction}
\label{sec:intro}

Vast amounts of pretraining data and large models have led to remarkable success for generative  modeling~\cite{yang2025qwen3, google2023gemini, flux2024}.
But, as pre-training costs become increasingly prohibitive, \textit{inference-time scaling} (ITS) has emerged as a complementary paradigm, allocating additional compute during inference rather than training~\cite{brown2024large, snell2024scaling, wu2024inference}.
By leveraging search strategies and verifier feedback, ITS allows models to explore beyond the first response and solve complex problems.
In large language models (LLMs), this improves response quality and reasoning ability~\cite{wangself, yao2023tree, biforest, naik2023diversity, wei2022chain}, opening a new axis for enhancing model performance.

Diffusion models~\cite{ho2020denoising, songscore, songddim, flux2024} are a powerful class of generative models that synthesize images by transforming pure noise into clean samples through an iterative denoising process.
Their inference cost is commonly measured by the number of function evaluations (NFEs), counting passes through the denoising network.
However, gains saturate upon increasing the denoising steps beyond a certain value~\cite{songddim, songscore, karras2022elucidating}.
Motivated by ITS's success in LLMs, recent works~\cite{ma2025inference, singhal2025general, jaindiffusion, rameshtest, jajal2025inference, yang2025scalingnoise} apply ITS to diffusion models to improve generation quality for complex prompts.

Based on an observation that some noise samples are more favorable than others~\cite{ahn2024noiseworth, qi2024notallnoise, zhou2025goldennoise}, these methods often search over multiple noise candidates.
Each noise seed is denoised into an image, scored by an image-text verifier, and the highest-scoring candidate is chosen as the final output.
Thus, ITS for diffusion models is verifier-guided search over the space of initial noise seeds.
However, this search is computationally expensive as every candidate undergoes the full reverse diffusion process, is decoded from the latent space by a VAE, and is evaluated for alignment in pixel space.
Thus, the end-to-end inference latency and total NFEs grow linearly with the number of candidates, creating a bottleneck that limits exploration given a fixed compute budget.

We propose \textbf{\methodname{}}, an efficient ITS framework that addresses the high cost of the search process. Instead of the full denoising process and pixel-space decoding for every candidate, \methodname{} operates directly in the latent space by using clean latent estimates
from an early timestep.
We also
introduce a training strategy for a lightweight mapper that adapts a pixel-space verifier to directly score intermediate latents.
Consequently, only the highest-scoring candidate needs to complete the full reverse diffusion process (\cref{fig:teaser}), yielding massive compute savings when exploring a fixed number of noise seeds \textit{or} enabling exploration of more noise seeds under a capped compute budget.

Beyond search efficiency, ITS's success relies heavily on the quality of the verifier guiding the search.
We identify a critical issue with commonly used off-the-shelf verifiers
(\eg~CLIP~\cite{radford2021learning}, ImageReward~\cite{xu2023imagereward}, PickScore~\cite{kirstain2023pickscore}, HPSv2~\cite{wu2023hpsv2}):
they fail to accurately score complex prompts such as spatial relationships or counting, \textit{where ITS is most required}.
As \cref{fig:verifier_dists} demonstrates, these verifiers produce overlapping score distributions for correct and incorrect images, making reliable selection difficult.
To address this, we introduce \textbf{\verifiername{}}, a lightweight verifier fine-tuned via preference learning on a curated synthetic dataset, yielding reliable scoring signals.

\methodname{} offers two inference strategies, parallel and serial, adapting to available compute.
Extensive experiments on
GenEval~\cite{ghosh2023geneval} and DrawBench~\cite{saharia2022drawbench},
using FLUX.1-dev~\cite{flux2024} and SD3-Medium~\cite{esser2024scaling} diffusion models,
show that \methodname{} with our latent verifier reduces inference time up to 90\% and achieves strong compositional alignment with accuracy higher than previous verifiers.

In summary,
(i)~we introduce \textbf{\methodname{}}, an efficient ITS framework for diffusion models that scores candidates directly in the latent space.
\methodname{} substantially reduces inference costs as it bypasses the full reverse diffusion process and VAE decoding for every candidate.
(ii)~We identify a critical limitation of commonly used verifiers: their inability to reliably score complex compositional prompts that most require ITS.
To address this, we introduce \textbf{\verifiername{}}, fine-tuned via preference learning on a curated synthetic dataset, and show that it outperforms human preference or general purpose verifiers on standard image generation benchmarks.
(iii)~We propose \textbf{parallel} and \textbf{serial} inference strategies that adapt \methodname{} to available compute, reducing inference time up to $\sim$90\%, at par accuracy.

\section{Related Work}
\label{sec:relatedWorks}

\paragraph{Inference-time scaling}  
(ITS) has recently demonstrated strong gains in improving language models on complex reasoning tasks by using additional compute during inference~\cite{welleckdecoding, liu2025can, zhang2025reinforced, zhaosample, madaan2023self, balachandran2025inference}.
Contemporary studies focus on using ITS with improved search strategies~\cite{gandhi2024stream, sudualformer, wei2022chain, xie2024monte}, including approaches based on majority voting~\cite{wangself, naik2023diversity} and explicit tree search over reasoning paths~\cite{yao2023tree, biforest, hao2023reasoning}.
Alternatively, other approaches emphasize the importance of better verifiers~\cite{cobbe2021training, liprmq, lightman2023let, wang2024math, wu2024inference, brown2024large, liu2026hpsv3plusplus}.
Ongoing research on test time scaling laws~\cite{brown2024large, wu2024inference, snell2024scaling} shows that the effectiveness of scaling approaches depends on the problem difficulty~\cite{snell2024scaling,chen2024more}.
Overall, they highlight that test-time compute should be allocated effectively, balancing search and verification under fixed compute budgets.
Our work focuses on efficient latent-space search that is enabled with an improved verifier.

\paragraph{ITS for diffusion models}
helps improve alignment and sample quality in image generation.
Initial noise is identified as a key determinant of generation quality,  introducing the concept of a \textit{golden noise}, wherein certain noise samples are inherently more favorable~\cite{qi2024notallnoise, zhou2025goldennoise, ahn2024noiseworth, samuel2023normguided, staniszewski2024thereandback, xu2025good, samuel2024generating, wang2025silent}.
Motivated by this, recent approaches scale compute by searching over noise candidates with
verifier guidance~\cite{ma2025inference},
strategies such as sequential Monte Carlo~\cite{singhal2025general},
beam search~\cite{oshimainference, yang2025scalingnoise},
evolutionary search~\cite{he2025evoscaling, jajal2025inference}, and
search over noise trajectories~\cite{ma2025inference, rameshtest, jaindiffusion, li2025dynamic}.
However, they require processing each candidate through all reverse diffusion steps and VAE decoding, leading to compute costs growing linearly with candidates.
The best candidate is chosen as the highest scoring candidate based on off-the-shelf image verifiers (\eg~CLIP~\cite{radford2021learning}, ImageReward~\cite{xu2023imagereward}, PickScore~\cite{kirstain2023pickscore}, HPSv2~\cite{wu2023hpsv2}, HPSv3++~\cite{liu2026hpsv3plusplus}).
However, we show that \textit{existing verifiers are unreliable and perform poorly on complex compositional prompts} where ITS is most required (common in DrawBench~\cite{saharia2022drawbench} and GenEval~\cite{ghosh2023geneval}).
We address this with an approach to fine-tune a verifier on a synthetic dataset.

\paragraph{Efficient ITS.}
In language modeling, efficient ITS methods rely on intermediate feedback, employing Process Reward Models (PRMs) to evaluate intermediate reasoning steps rather than final answers~\cite{lightman2023let, setlurrewarding, zhang2025lessons, khalifa2025process, ma2023steplevel, zhao2026genprm,zoureasonfluxPRM}. 
This facilitates early stopping~\cite{zhang2025reasoning}, PRM-guided pruning~\cite{suhthinkhard} and 
reasoning-driven step verification~\cite{zhao2026genprm, khalifa2025process}.
Recent methods even leverage internal LLM hidden states as early signals to rapidly prune unpromising paths~\cite{liang2026hidden}.
Our work brings this efficiency perspective to ITS for diffusion models. 
Concurrent efforts explore efficient ITS via reward-guided search in video diffusion~\cite{zhao2026latsearch},
temporal trimming in 3D Gaussian diffusion~\cite{yintrim},
early DiT-feature verification in one-step diffusion~\cite{bucciarelli2026tiny}, and 
diversity-aware search for human preference alignment in pixel-space~\cite{yu2025rethinking}. Recent work~\cite{su2026rethinking} uses preference training to improve verification for compositional tasks in pixel-space.
Instead, we propose to operate entirely in the latent space of the diffusion model, directly scoring clean latent estimates from early denoising timesteps (\cref{subsec:efficient_its}).
This results in massive computational efficiency while balancing alignment to the prompt.

\section{Background}
\label{sec:background}

\paragraph{Diffusion models}
operate in the latent space where a VAE-based autoencoder encodes an image $x_0$ to the latent space $z_0 = \vaeE(x_0)$, and a decoder reconstructs the image $\tilde{x} = \vaeD(z_0)$.
The denoising process is performed on the latent variable; starting from Gaussian noise and iteratively refining it to a representation that can be decoded into an image.
Here, rectified flows~\cite{liuflow, lipmanflow, albergobuilding, esser2024scaling} is a popular approach that connects data and noise on a straight path.

Let $z_0\sim p_\text{data}$ be a clean latent and noise $\epsilon \sim \mathcal{N}(0,I)$.
Flow matching defines the forward process as:
\begin{equation}
z_t = (1-t)z_0 + t\epsilon, \qquad t \in [0,1],
\label{eq:interpolant}
\end{equation}
On this linear path, the instantaneous target velocity $\hat{u} \triangleq \frac{d}{dt}z_t = \epsilon - z_0$, is constant and defines a learnable flow field.
During sampling, the reverse process is approximated by integrating the learned velocity field.
For $t' < t$
\begin{equation}
z_{t'} = z_t + \hat{u} \cdot (t'-t),
\end{equation}
where a neural network $\omega$ 
estimates velocity
$\hat{u} = \omega(z_t, t)$.

\paragraph{Inference-time scaling}
(ITS) in diffusion models is naturally cast as a search over multiple initial candidates (random noise seeds).
It is governed by two components: a verifier and a search procedure.
In the standard image-space formulation, a verifier $\mcV$ assigns a scalar score to a fully denoised image $x_0 \in \mathbb{R}^{H \times W \times C}$ conditioned on an auxiliary input (\eg~a text prompt) $y$, \ie~$\mcV(x_0, y) \rightarrow \mathbb{R}$.

Search evaluates a set of $N$ candidates.
For each, a pretrained diffusion model $\mcG$ executes the reverse process, and the VAE decoder $\vaeD$ decodes the image. 
The verifier assigns a score to each image conditioned on $y$ and selects the sample that maximizes $\mcV$'s score.
Formally, this is given by:
\begin{equation}
\begin{gathered}
x^{(i)}_0 =
\vaeD(\mcG(\epsilon^{(i)}, y)),\\
\epsilon^{(i)} \sim \mathcal{N}(0,I),
\quad i \in \{1,\ldots,N\}.
\end{gathered}
\end{equation}
The best candidate is selected as: 
\begin{equation}
\label{eq:vanilla_its}
x_0^\star = x_0^{(i^\star)}, \qquad 
i^\star = \operatorname*{arg\,max}_{i\in\{1,\dots,N\}} \mcV(x_0^{(i)},y) .
\end{equation}

However, verifying candidates in image space is computationally expensive, as each candidate must undergo the \textit{full reverse process and VAE decoding} before it can be scored.
This limits the number of candidates that can be explored under a fixed compute budget, or increases total inference latency for a fixed number of candidates.

\section{Our Approach: \methodname}
\label{sec:methodology}

We propose \methodname{}, an efficient ITS approach that conducts search for the best candidates directly in the latent space.
In this section, we first present the key insight that allows efficient ITS (\cref{subsec:efficient_its}).
In \cref{subsec:improve_verifier}, we demonstrate how pixel-space verifiers can be improved for compositional reasoning using synthetic data.
Our architectural novelty lies in adapting these pixel-space verifiers to work directly with latents (\cref{subsec:latent_verifier}).
Finally, we present Fortuna's \textit{serial} strategy that results in additional efficiency by reducing the number of explored candidates (\cref{subsec:serial_parallel}).

\subsection{Efficient ITS by Early Latent Verification}
\label{subsec:efficient_its}

The computational cost of vanilla ITS is dominated by the full reverse diffusion process, with VAE decoding adding a small overhead. 
We avoid both.
First, we bypass the full reverse process through clean image estimation, commonly referred to as $x_0$-prediction~\cite{songddim}, which estimates the denoised image from an intermediate timestep. Second, we forego the VAE decoding step, and directly use $\hat{z}_{0}$, an estimate of the latent representation of the clean image from an intermediate timestep $t$.
Specifically, this is computed as:
\begin{equation}
\hat{z}_{0}= z_t - t \cdot \omega(z_t,t) .
\end{equation}

Next, we employ a latent-space verifier $\mcVlat$ that directly scores adherence between prompt and latent.
We replace image candidates $x_0$ with latents $\hat{z}_{0}$ and select the optimal candidate as follows:
\begin{equation}
\label{eq:fortuna_its}
\hat{z}^{(i)}_0 = \mcG'(\epsilon^{(i)}, y), \qquad
i^\star = \operatorname*{arg\,max}_{i\in\{1,\dots,N\}} \mcVlat(\hat{z}_0^{(i)}, y).
\end{equation}
Only the highest scoring candidate, $i^\star$, completes the full reverse diffusion process and VAE decoding to generate the image $x_0^\star$.
Thus, \methodname{} allows for
either a faster exploration of $N$ candidates,
\textit{or} exploration of more candidates given a fixed compute budget.

\begin{figure*}[t]
\begin{minipage}[c]{0.58\linewidth}
\includegraphics[width=\linewidth]{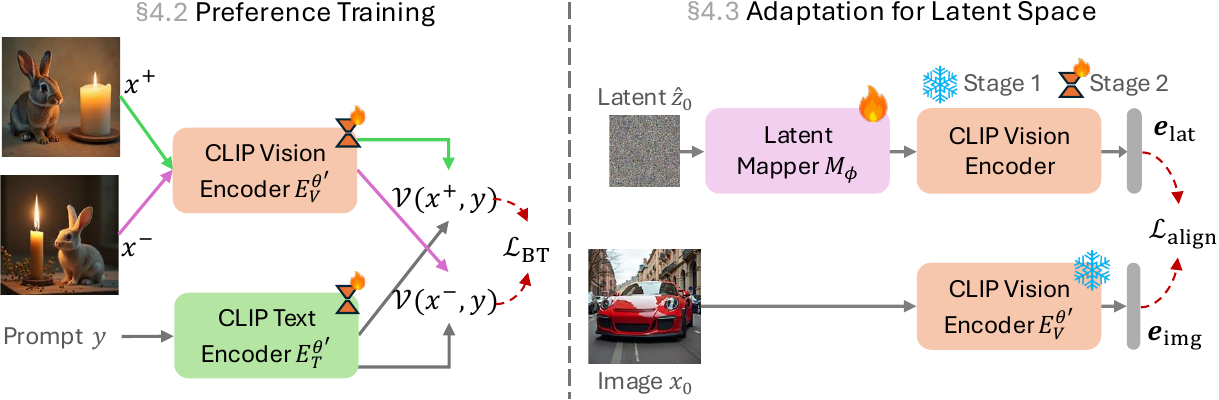}
\end{minipage}
\hfill
\begin{minipage}[c]{0.38\linewidth}
\caption{Verifier fine-tuning and adaptation. \\
\textbf{Left}: We illustrate the preference training process that minimizes $\mcL_\text{BT}$ for a triplet $(y, x^+, x^-)$.
Note, $x^-$ is a hard negative as it contains the same subjects (\textit{hare, candle}) but with a flipped spatial relationship.
\textbf{Right}: We introduce a lightweight mapper $M_\phi$ to project the latent into pixel space.
In stage 1, we only train the mapper.
In stage 2, we jointly train the mapper and new LoRA parameters for the CLIP vision encoder, $E_V^{\theta''}$.
The final verifiers are: $\mcV {=} (E_V^{\theta'}, E_T^{\theta'})$ and $\mcVlat {=} (E_V^{\theta''}, E_T^{\theta'})$.
}
\label{fig:architecture}
\end{minipage}
\vspace{-6mm}
\end{figure*}

\subsection{Compositional Verifier Training}
\label{subsec:improve_verifier}

ITS is beneficial if a verifier can reliably select the correct image.
We first improve the image-based verifier $\mcV$ to work with compositional prompts by training on synthetic data.

\subsubsection{Creating a Synthetic Dataset of Complex Prompts}
\label{ssubsec:datacreation}
We propose a synthetic data generation pipeline tailored for three aspects of compositional image generation: spatial relationships, attribute binding, and counting.

\paragraph{Prompts.}
We construct a set of compositional prompts $\mcY$ from a base vocabulary of $\mathcal{O}$
distinct objects.
\textit{Spatial} prompts describe an object pair in one of four relations: left of, right of, above, or below.
\textit{Color attribution} prompts assign a distinct color to object pairs, from a set of 9 colors.
\textit{Counting} prompts specify a single object category with a count from 1--8.

\paragraph{Image synthesis and MLLM verification.}
For each prompt $y \in \mcY$, we generate $m$ candidate images $\tilde{X} = \{\tilde{x}^{(1)}, \ldots, \tilde{x}^{(m)}\}$ with a pretrained text-to-image (T2I) model $\mcG$, where $\tilde{x}^{(j)} = \mcG(\epsilon^{(j)}, y)$ and $\epsilon^{(j)} \sim \mathcal{N}(0, I)$. We then filter out non-adherent images using a closed-source MLLM $\mllm$. To guard against MLLM errors, each image is queried twice and retained only if it passes both checks: (i)~prompt adherence confirms if the image adheres to the prompt via a binary Yes/No response;
(ii)~attribute verification explictly asks $\mllm$ to state the spatial relation, object colors, or object count, and compares the answer with the value specified in the prompt.
Details are in \cref{app:dataset_details}.

The resulting dataset $\mcD = \{(y, X) \mid y \in \mcY\}$ pairs each prompt with up to $K$ verified images $X \subset \tilde{X}$.
These verified images serve as positives for their own prompt and as hard negatives for prompts with differing relations, colors, or counts.
Additionally, while generating $X$, we also store the clean latent estimates $\hat{z}_{0,t}^{(j)}$ from early timesteps $t \in \mathcal{T}$ for each verified image $x^{(j)} \in X$.
This yields a dataset $\mcDlat = \{(y, \{x^{(j)}, \hat{z}_{0,t}^{(j)})\}^K \}$, which we will use to train the latent verifier (\cref{subsec:latent_verifier}).

\paragraph{Preference pair construction.}
We exploit the structure of our dataset to construct hard negatives, which are images that contain the same objects but with a conflicting relation, color, or count.
For a prompt $y_i$, the positive image set is simply $X^+_i = X_i$.
We define a negative prompt set $\mcS(y_{i})$ as a set of all prompts with the same objects but mutually exclusive relation, color, or count (\eg~prompts with relation \textit{right, top, bottom} when $y_i$ has \textit{left}).
Then, the hard negative image set is a union across all prompts: $X^-_i = \bigcup_{y_j \in \mathcal{S}(y_i)} X_j$.
Finally, the preference dataset is all triplets:
\begin{equation}
\mcDpref = \{ (y_i, x^+, x^-) \,\, | \,\, y_i {\in} \mcY, \,\, x^+ {\in} X^+_i, \,\, x^- {\in} X^-_i \} .
\end{equation}

\subsubsection{Verifier Training}
\label{subsubsec:preference_training}

We use CLIP~\cite{radford2021learning} as our base verifier.
Let $E_V^\theta$ and $E_T^\theta$ denote the pretrained CLIP vision and text encoder, with parameters $\theta$.
For an image $x$ and prompt $y$, the score $\mcV(x, y) = T \cdot \langle E_V^\theta(x), E_T^\theta(y) \rangle$ is the cosine similarity between embeddings, scaled by the learnable temperature $T$.

\paragraph{Preference training.}
To train the verifier to distinguish between fine-grained differences, we choose the Bradley-Terry approach~\cite{bradley1952rank}, following preference modeling strategies in language models~\cite{ouyang2022humanfeedback, stiennon2020summarize} (\cref{fig:architecture}A).
For a given prompt $y$, the preference for image $x^+$ over $x^-$ is given by:
\begin{equation}
\begin{aligned}
P(x^+ \succ x^- \ ; y)
&= \frac{
\exp(\mcV(x^+,y))
}{
\exp(\mcV(x^+,y)) + \exp(\mcV(x^-,y))
}\\[3pt]
&= \sigma \big(
\mcV(x^+,y) - \mcV(x^-,y)
\big).
\end{aligned}
\end{equation}
where $\sigma(\cdot)$ represents the sigmoid function.
We LoRA fine-tune both the vision and text encoders using the negative log-likelihood loss:
\begin{equation}
\mcL_\text{BT} = - \mathbb{E}_{(y, x^+, x^-) \sim \mcDpref} \left[ \log \sigma \big( \mcV (x^+, y) - \mcV (x^-, y) \big) \right].
\end{equation}
Post preference training, we refer to the model parameters as $E_V^{\theta'}, E_T^{\theta'}$.
Additional details are in \cref{app:train_details}.

\subsection{Adapting the Verifier for Latent States}
\label{subsec:latent_verifier}

We now convert $\mcV$, a pixel-space verifier, to $\mcVlat$ to score the latent representation (\cref{fig:architecture}B).

\paragraph{Stage 1: Mapper training.}
We introduce a \textit{mapper} $M_{\phi}$, a lightweight convolutional adapter network that projects the clean latent estimate $\hat{z}_{0}$ into an (image-like) input representation appropriate for $E_V^{\theta'}$.
At the first stage, we train $M_{\phi}$ using the latent and image pairs $(\hat{z}_0, x_0) \in \mcDlat$.
We compute the latent's embedding
$\elat = E_V^{\theta'} ( M_\phi ( \hat{z}_0 ) )$ and
obtain the reference embedding for the corresponding image
$\eimg = E_V^{\theta'} (x_0)$.
We freeze $E_V^{\theta'}$ and only train $M_\phi$ to minimize
$\mcL_{\text{align}} = \| \elat - \eimg \|_2^2$.

\paragraph{Stage 2: Joint training.}
In stage~2, we jointly optimize both $M_\phi$ and the CLIP vision encoder to further align $\elat$ with $\eimg$ by minimizing the MSE alignment loss $\mcL_{\text{align}}$. %
Specifically, in addition to the mapper parameters, we add a new set of LoRA weights to the vision encoder and align embeddings
$\elat = E_V^{\theta''} ( M_\phi ( \hat{z}_0 ) )$ with
$\eimg = E_V^{\theta'} ( x_0 )$.

At inference, we bypass the VAE decoder during candidate scoring. For each noise seed, we compute the clean latent estimate $\hat{z}_0$ at an early timestep $t$ and score it as $\mcVlat(\hat{z}_0, y) = T \cdot \langle E_V^{\theta''}(M_\phi(\hat{z}_0)), E_T^{\theta'}(y) \rangle$, a temperature-scaled cosine similarity.

\subsection{Inference Strategies: Parallel and Serial}
\label{subsec:serial_parallel}

We suggest two \methodname{} strategies, depending on the compute available for a prompt. 
When multiple noise seeds can be processed concurrently (\eg, across multiple GPUs), we score all $N$ candidates and select the highest-scoring one by \cref{eq:fortuna_its}.
We call this the \textit{parallel} strategy (\methodP) as it minimizes wall-clock time by leveraging parallel compute.

While the parallel strategy can also work on a single node, evaluating $N$ seeds may result in a high latency.
To counter this, we recommend a \textit{serial} strategy (\methodS) that returns the first candidate whose score crosses a pre-defined threshold $\gamma$:
\begin{equation}
i^\star = \operatorname*{first}_{i\in\{1,\dots,N\}} \mcVlat(\hat{z}_0^{(i)}, y) > \gamma.
\end{equation}
\cref{fig:teaser} illustrates both strategies.
If none of the $N$ candidates' scores cross $\gamma$, a rare occurrence, we fall back to the parallel strategy, now fast as all scores are already computed.
Note, the serial strategy relies on a discriminative verifier (with a decision threshold that can be reliably identified), which is enabled by our preference training with synthetic data.

\section{Experiments}
\label{sec:exps}

\paragraph{T2I benchmark prompts.}
ITS is most useful for challenging prompts where the base T2I models (\eg~FLUX.dev-1) are likely to go wrong.
Thus, we focus on prompts that require compositional reasoning such as spatial relations, numerical count, and color attributes.
We conduct experiments on subsets~\cite{phung2024grounded, dahary2024yourself, saxena2025maler} of two widely used benchmarks:
(i)~For GenEval~\cite{ghosh2023geneval}, we evaluate spatial (100), color (100), and counting (80) prompts.
(ii)~For DrawBench~\cite{saharia2022drawbench}, we evaluate spatial (20) and counting (19);
color prompts are ignored as we observed high accuracy without ITS.

\paragraph{Baselines.}
We compare \methodname{} against the standard ITS baseline~\cite{ma2025inference}, where verification is performed after decoding the image.
We evaluate human-preference verifier (HPV) models
(ImageReward~\cite{xu2023imagereward} (IR),
PickScore~\cite{kirstain2023pickscore} (PS), HPSv2~\cite{wu2023hpsv2}, HPSv3++~\cite{liu2026hpsv3plusplus})
and general-purpose models
(CLIP-L/14~\cite{radford2021learning},
Qwen3-VL-8B-Instruct~\cite{yang2025qwen3})
as verifiers.
We also evaluate our \verifiername{} (FV) in the same way.
Finally, we report Oracle accuracy, defined as the fraction of prompts where at least one of the sampled seeds resulted in correct generation, providing an upper bound for ITS.

\paragraph{Implementation details.}
We use FLUX.1-dev~\cite{flux2024} as the base diffusion model.
It uses a 28-step denoising process with a flow-matching scheduler~\cite{lipmanflow}, and we obtain clean latent estimates from steps 5, 8, and 14 where we observe early blob-like structures, presence of color, and eventually better texture.
We perform ITS by sampling $N{=}40$ noise candidates (seeds 0-39) per prompt.
We LoRA (rank 16) fine-tune a single verifier with a CLIP-L/14 backbone.
For robust evaluation of image-text alignment, we use Gemini 3.1 Pro~\cite{google2023gemini}, which assigns a binary score based on strict adherence to the prompt.
All experiments and runtime measurements are conducted on NVIDIA A6000 GPUs.
Time-based metrics and NFE are reported on a per-prompt basis.
Additional details are in \cref{app:train_details}.
We also present results with Stable Diffusion family (SD3-M~\cite{sd3m}) to demonstrate generalizability of \methodname{}.

\begin{table*}[t]
\centering
\small
\tabcolsep=0.3mm
\begin{minipage}[c]{0.25\linewidth}
\caption{
Runtime and accuracy for ITS over 40 candidates across different verifiers on GenEval~\cite{ghosh2023geneval} and DrawBench~\cite{saharia2022drawbench}.
Older human preference or general purpose verifiers do not perform well.
While HPSv3++ and Qwen3-VL boost accuracy (row 5 and 7)
they come at a significant memory and latency cost.
Using \verifiername{} (row 8) substantially improves accuracy to 86.4\%.
Our efficient latent state strategies, Fortuna-P (row 9) and Fortuna-S (row 10) maintain comparably high accuracies while reducing inference time by 71.5\% and 90.2\% respectively.
Performance change is shown with respect to the best performing baseline verifier (underline).
}

\label{tab:summary}
\end{minipage}
\hfill
\begin{minipage}[c]{0.73\linewidth}
\begin{tabular}{ll cc ccc cc c}
\toprule

& &
\multirow{2}{*}{\begin{tabular}[c]{@{}c@{}}Total\\ Time\end{tabular}}     &
\multirow{2}{*}{\begin{tabular}[c]{@{}c@{}}Verifier\\ Time\end{tabular}}  &
\multicolumn{3}{c}{GenEval}     &
\multicolumn{2}{c}{DrawBench}   &
\multirow{2}{*}{\begin{tabular}[c]{@{}c@{}}Avg.\\ Acc.\end{tabular}}
\\

\#               &
                &
                &
                &
Spatial         &
Colors          &
Counting        &
Spatial         &
Counting
\\

\midrule

1       &
FLUX (No ITS) &
27.7       &
-       &
37.3   &
75.7   &
85.3   &
46.4   &
39.2   &
56.8
\\

\midrule
\rowcolor[gray]{.95}
\multicolumn{10}{c}{ITS with Human Preference Verifiers}
\\

2                       &
ImageReward & 
1097                    &
1.00                    &
50.0                    &
88.0                    &
93.7                    &
55.0                    &
42.1                    &
65.8
\\

3           &
PickScore &
1098         &
1.70          &
49.0           &
77.0           &
98.7           &
45.0           &
52.6           &
64.5
\\

4        &
HPSv2 &
1098     &
1.81      &
46.0       &
84.0       &
\underline{100}      &
50.0       &
52.6       &
66.5
\\

5 &
HPSv3++ (8.8B) &
1107 &
10.2 &
\underline{66.0} &
\underline{89.0} &
\underline{100} &
\underline{85.0} &
\underline{57.9} &
\underline{79.6}
\\

\midrule
\rowcolor[gray]{.95}
\multicolumn{10}{c}{ITS with General Purpose Verifiers}
\\

6     &
CLIP-L/14 &
1097     &
0.71      &
45.0       &
86.0       &
92.5       &
50.0       &
52.6       &
65.2
\\

7     &
Qwen3-VL-8B &
1109                 &
12.9                  &
\underline{66.0}                   &
87.0                   &
98.7                   &
80.0                   &
\underline{57.9}                   &
77.9
\\

\midrule
\rowcolor{blue!7}
\multicolumn{10}{c}{ITS with proposed \verifiername{} on final image}
\\

8     &
\verifiername{} &
1097             &
1.22              &
77.0 {\scriptsize \textcolor{ForestGreen}{$\uparrow$11\%}}               &
91.0 {\scriptsize \textcolor{ForestGreen}{$\uparrow$2\%}}              &
100 {\scriptsize \textcolor{NavyBlue}{=}}               &
85.0 {\scriptsize \textcolor{NavyBlue}{=}}               &
78.9 {\scriptsize \textcolor{ForestGreen}{$\uparrow$21\%}}               &
86.4 {\scriptsize \textcolor{ForestGreen}{$\uparrow$6.8\%}}
\\

\midrule
\rowcolor{green!10}
\multicolumn{10}{c}{ITS in the latent-space with \methodname{} parallel and serial strategies}
\\

9     &
\methodP@8  &
313 {\scriptsize \textcolor{ForestGreen}{$\downarrow$71.5\%}}                           &
1.40                                  &
74.0 {\scriptsize \textcolor{ForestGreen}{$\uparrow$8\%}}                             &
90.0 {\scriptsize \textcolor{ForestGreen}{$\uparrow$1\%}}                             &
100 {\scriptsize \textcolor{NavyBlue}{=}}                            &
80.0 {\scriptsize \textcolor{BrickRed}{$\downarrow$5.0\%}}                                 &
78.9 {\scriptsize \textcolor{ForestGreen}{$\uparrow$21\%}}                                  &
84.6 {\scriptsize \textcolor{ForestGreen}{$\uparrow$5.0\%}}
\\

10     &
\methodS@8 &
107  {\scriptsize \textcolor{ForestGreen}{$\downarrow$90.2\%}}                    &
0.42                            &
73.0  {\scriptsize \textcolor{ForestGreen}{$\uparrow$7\%}}                      &
90.0  {\scriptsize \textcolor{ForestGreen}{$\uparrow$1\%}}                     &
100  {\scriptsize \textcolor{NavyBlue}{=}}                     &
80.0  {\scriptsize \textcolor{BrickRed}{$\downarrow$5.0\%}}                          &
73.7  {\scriptsize \textcolor{ForestGreen}{$\uparrow$15.8\%}}                          &
83.3  {\scriptsize \textcolor{ForestGreen}{$\uparrow$3.7\%}}
\\

\midrule
\rowcolor[gray]{.95}

11     &
Gemini (Oracle)  &
-               &
-               &
85.0           &
96.0           &
100           &
95.0           &
84.2           &
92.0
\\

\bottomrule
\end{tabular}
\end{minipage}
\vspace{-3mm}
\end{table*}

\subsection{Efficiency and Effectiveness}

\Cref{tab:summary} compares \methodname{} against baseline ITS with different verifiers on GenEval and DrawBench.
First, in row 1, we report average success rate over prompts and seeds for the base FLUX model, and see that it particularly struggles with GenEval:Spatial and DrawBench:Counting.
Next, in rows 2-4, ITS with human preference verifiers improves average accuracy by about 8-10\%.
HPSv3++ (row 5) achieves higher accuracy but with a heavy model (8.8B parameters) that increases verifier time.
Among general-purpose verifiers, CLIP slightly underperforms ImageReward and HPSv2.
Using an MLLM (Qwen3-VL-8B) increases generation accuracy, but also at the cost of increased time.
Note, large verifiers may not fit on the same GPU as the image generator, and require an additional GPU (or node) to process image candidates incurring further costs.

\paragraph{ITS with \verifiername{} substantially boosts accuracy.}
Despite using a CLIP-L/14 backbone ($\sim$430M parameters) trained with LoRA (5.7M parameters), ITS+FV achieves an average accuracy of 86.4\% (row 8), a large gain of +6.8\% over the strongest baseline, HPSv3++ (row 5).
It also surpasses the best-performing general purpose verifier (Qwen3-VL-8B, row 7) by +8.5\% points.
The largest gains are seen on the challenging tasks of GenEval:Spatial and DrawBench:Counting.
Indeed, the \textit{Oracle} (Gemini-3.1-Pro) results (row 11) indicate their difficulty where none of the 40 candidates generate a correct image for $\sim$15\% prompts.

\begin{figure}[t]
\centering
\includegraphics[width=0.99\linewidth]{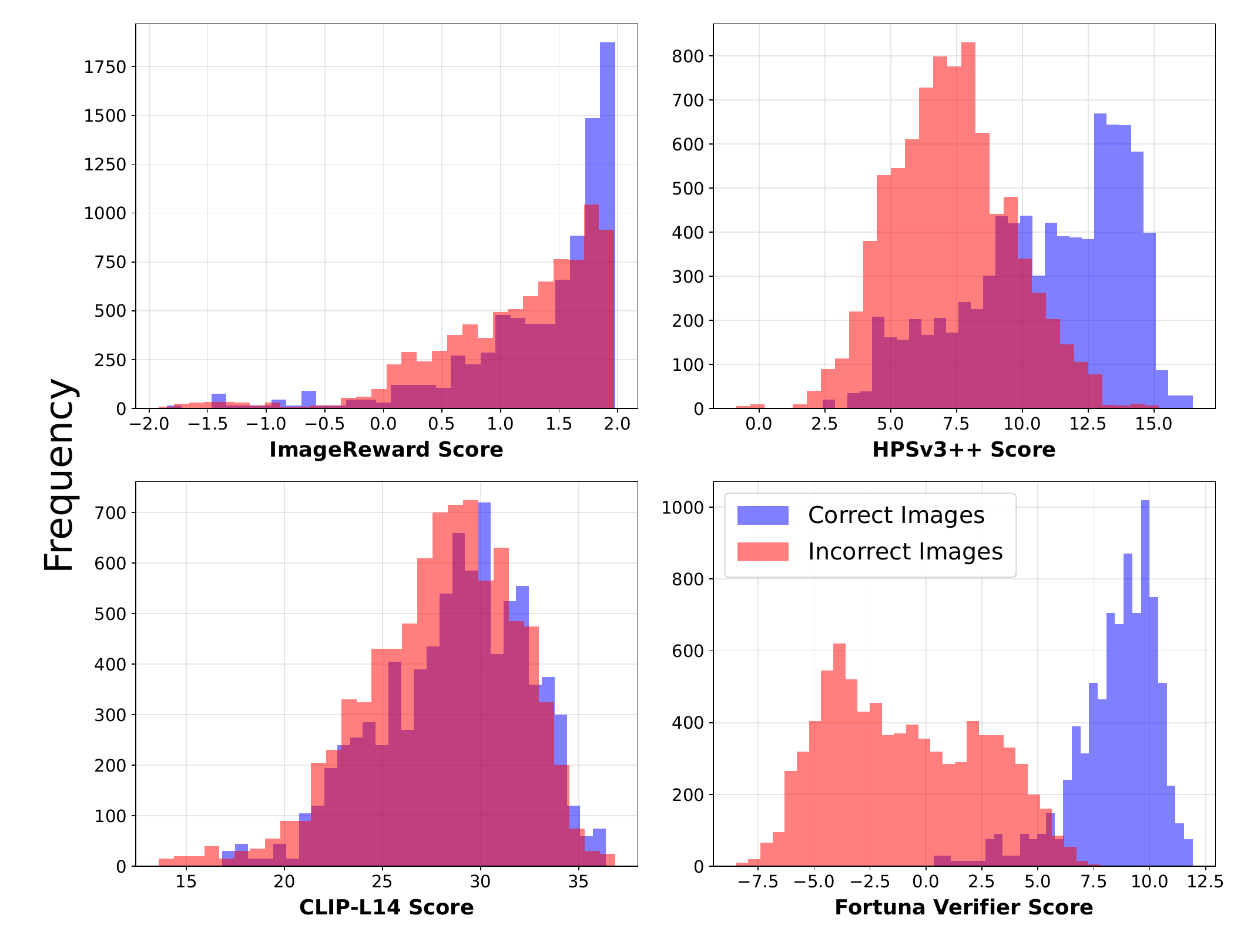}
\vspace{-2mm}
\caption{Verifier scores for \textit{unseen} spatial prompts on correct (blue) and incorrect (red) images.
FV (bottom-right) shows a clean separation, enabling threshold based strategies, while others (ImageReward, HPSv3++, CLIP-L/14) show high overlap.
}
\label{fig:verifier_dists}
\vspace{-6mm}
\end{figure}

\begin{figure}[t]
\includegraphics[width=0.99\linewidth]{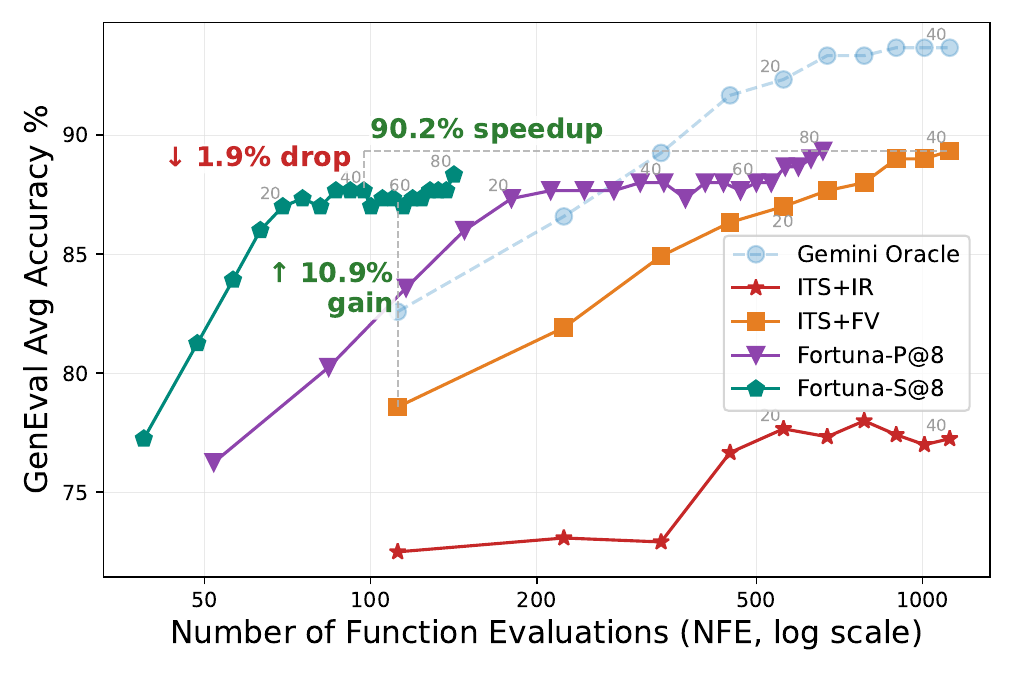}
\vspace{-3mm}
\caption{Accuracy \vs~NFEs (compute cost) on the GenEval benchmark.
Each marker on the line corresponds to 4 seeds.
Results with 40 seeds for ITS+IR and ITS+FV, and 80 seeds for Fortuna-P/S (small number in gray).
Overall, \methodname{} achieves comparable accuracy with a dramatic speedup at the same number of seeds \textit{or} allows exploration of more seeds resulting in improved performance at the same compute budget.
}
\label{fig:geneval_accuracy_vs_nfe}
\vspace{-5mm}
\end{figure}

The performance gap between ITS+FV and other verifiers can be understood by studying the underlying score distributions.
\cref{fig:verifier_dists} shows that models such as IR and CLIP-L/14 exhibit substantial score overlap for correct and incorrect images, indicating weak discriminability for compositional prompts.
Consequently, selecting the candidate with the highest score may result in an incorrect choice.
In contrast, FV shows a clear separation, enabling reliable selection, and \textbf{even efficient threshold-based search}.
This validates our preference-based training with synthetic data.

\paragraph{\methodname{} achieves large gains on the accuracy/efficiency trade-off.}
Results for Fortuna-P/S strategies are presented in rows 9, 10 of \Cref{tab:summary}.
They are based on the clean latent estimate obtained from step $t{=}8$.
The accuracy is slightly worse than denoising and decoding the full image (-1.8\% for parallel, -3.1\% for serial), but still better than the best previous verifier (HPSv3++, +5.0\% and +3.7\% resp.).
\methodP@8 denoises all $N$ seeds for 8 steps and picks the highest scoring among them.
This reduces the total time by 71.5\%.
Further, \methodS@8 picks the first seed that crosses a threshold ($\gamma{=}7.5$, chosen based on \cref{fig:verifier_dists}), \textbf{reducing compute time by a whopping 90.2\%}.
Note, the \textit{serial strategy is feasible only due to our discriminative verifier} with a stable score distribution.
\methodS{} performs well on the challenging DrawBench:Counting, showing a +15.8\% improvement over both HPSv3++ and Qwen3-VL.
In fact, \methodS{} almost doubles the performance over base FLUX (39.2$\rightarrow$73.7\%) at about 4$\times$ the compute time (instead of 40$\times$).

Finally, it is interesting to note the verifier time.
With a relatively light model (CLIP-L/14), \methodS{} evaluates $< N$ seeds (till one scores $> \gamma$), resulting in a verifier time of only \SI{0.42}{\second}, while ITS+Qwen3-VL requires \SI{12.9}{\second} and ITS+HPSv3++ requires \SI{10.2}{\second}, 30$\times$ and 24$\times$ more.
This demonstrates the efficiency of the \methodname{} framework, and the effectiveness of the \verifiername{} on complex prompts.

\cref{fig:geneval_accuracy_vs_nfe} shows the trade-off between accuracy and compute budget (counted via NFEs).
The performance of ITS+IR stagnates due to a poor verifier, while ITS+FV continues to increase even at 40 seeds.
Both \methodP@8 and \methodS@8 establish new Pareto frontiers.
At a fixed compute budget, running 4 seeds of ITS+FV is equivalent to up to 60 seeds with \methodS{}, resulting in 10.9\% improvement.
Alternatively, at a fixed number of 40 seeds, \methodS{} achieves a 90.2\% speedup at the cost of 1.9\% accuracy.
Note, all proposed methods overwhelmingly outperform ITS+IR.

\begin{table}[t]
\small
\centering
\tabcolsep=0.8mm
\begin{minipage}[c]{0.40\linewidth}
\caption{GenEval prompts, mean accuracy.
\methodname{} generalizes to SD3-M, another rectified-flow based T2I model and shows similar accuracy and efficiency trade-offs.
FLUX is at latent $t{=}8$, SD3-M at $t{=}9$.
}
\label{tab:ablation_backbones}
\end{minipage}
\hfill
\begin{minipage}[c]{0.56\linewidth}
\begin{tabular}{l cc cc}
\toprule
                           &
\multicolumn{2}{c}{FLUX}   &
\multicolumn{2}{c}{SD3-M}
\\

Strategy  &
Time          &
Acc            &
Time          &
Acc
\\

\midrule

No ITS  &
27.7   &  56.8  &
7.28     &  63.9    \\

ITS+IR          &
1118            &
77.2            &
292             &
74.9
\\

ITS+\verifiernameshort     &
1118            &
89.3            &
292             &
91.1
\\

\midrule
\methodP{}  &
\phantom{0}318                        &
88.0                       &
106                       &
87.7
\\

\methodS{}    &
98.8                       &
87.7                       &
29.5                       &
85.4
\\

\bottomrule

\end{tabular}
\end{minipage}
\vspace{-3mm}
\end{table}

\begin{table}[t]
\centering
\footnotesize
\tabcolsep=0.5mm

\caption{ITS accuracy with CLIP-L/14 and SigLIP~2-B/16 as verifiers, before and after preference training.
Our preference-training approach generalizes across verifier backbones.
Row in blue is from the main \Cref{tab:summary}.}
\label{tab:fv_siglip}
\vspace{-2mm}

\begin{tabular}{l lll ll l}
\toprule
&
\multicolumn{3}{c}{GenEval} &
\multicolumn{2}{c}{DrawBench} &
Avg.
\\

Verifier &
Spa & Clr & Cnt &
Spa & Cnt & Acc.
\\
\midrule

CLIP-L/14 &
45.0 & 86.0 & 92.5 & 50.0 & 52.6 & 65.2
\\

\rowcolor{blue!7}
ITS + FV (CLIP) &
77.0{\tiny\textcolor{ForestGreen}{$\uparrow$32.0}} &
91.0{\tiny\textcolor{ForestGreen}{$\uparrow$5.0}} &
100{\tiny\textcolor{ForestGreen}{$\uparrow$7.5}} &
85.0{\tiny\textcolor{ForestGreen}{$\uparrow$35.0}} &
78.9{\tiny\textcolor{ForestGreen}{$\uparrow$26.3}} &
86.4{\tiny\textcolor{ForestGreen}{$\uparrow$21.2}}
\\

\midrule
SigLIP~2-B/16 &
53.0 & 89.0 & 97.5 & 60.0 & 42.1 & 68.3
\\

ITS + FV (SigLIP) &
69.0{\tiny\textcolor{ForestGreen}{$\uparrow$16.0}} &
93.0{\tiny\textcolor{ForestGreen}{$\uparrow$4.0}} &
100{\tiny\textcolor{ForestGreen}{$\uparrow$2.5}} &
90.0{\tiny\textcolor{ForestGreen}{$\uparrow$30.0}} &
78.9{\tiny\textcolor{ForestGreen}{$\uparrow$36.8}} &
86.2{\tiny\textcolor{ForestGreen}{$\uparrow$17.9}}
\\
\bottomrule
\end{tabular}%
\vspace{-3mm}
\end{table}

\paragraph{Fortuna and verifier generalization to other backbones.}
In \Cref{tab:ablation_backbones}, we see that \methodname{}'s latent-space verification generalizes well to a different T2I backbone, SD3-Medium~\cite{sd3m}, and shows comparable accuracy \vs~compute tradeoffs.
Detailed SD3 results are in \cref{app:quantitative}.

In \Cref{tab:fv_siglip}, we see that preference training generalizes across verifier backbones.
Specifically, fine-tuning a SigLIP~2-B/16~\cite{tschannen2025siglip2} shows performance improvements comparable to CLIP-L/14.

\begin{table}[t]
\centering
\small
\tabcolsep=0.06cm

\caption{Experiments on time \vs~accuracy trade-offs for \methodname{}: strategy, timestep, and threshold.
Results on GenEval prompts.
Alongside NFEs, we divide total time into  denoising, VAE, and verifier.
Rows from the main \Cref{tab:summary} are highlighted in green.
}
\label{tab:strategies}
\vspace{-2mm}
\begin{tabular}{l cc|cccc|ccc c}
\toprule

&
               &
               &
\multicolumn{4}{c|}{Time (s)}    &
\multicolumn{3}{c}{GenEval}    &
Avg.

\\

\#           &
Step            &
NFE     &
Den.   &
VAE         &
Ver.          &
Total   &
Spat.       &
Color         &
Count         &
Acc.
\\

\midrule
\rowcolor[gray]{.95}
\multicolumn{11}{c}{\footnotesize  ITS+\verifiername}
\\

1           &
28                          &
1120                        &
1108                        &
9.12                        &
1.17                        &
1118                        &
77.0                        &
91.0                        &
100                         &
89.3
\\

\midrule
\rowcolor[gray]{.95}
\multicolumn{11}{c}{\footnotesize \methodname{} Parallel Strategy (Max at Step)}
\\

2       &
5                       &
223                     &
198                     &
0.23                    &
1.34                    &
200                     &
71.0                    &
89.0                    &
100                    &
86.7
\\

\rowcolor{green!10}
3       &
8                       &
340                     &
316                     &
0.23                    &
1.35                    &
318                     &
74.0                    &
90.0                    &
100                     &
88.0
\\

4       &
14                      &
574                     &
554                     &
0.23                    &
1.35                    &
556                     &
75.0                    &
90.0                    &
100                     &
88.3
\\

\midrule
\rowcolor[gray]{.95}
\multicolumn{11}{c}{\footnotesize \methodname{} Serial Strategy (Thresholding at Step)}
\\

5       &
5 \tiny{($>$5.0)} &
56.8                    &
57.3                    &
0.23                    &
0.27                    &
57.8                    &
66.0                    &
88.0                    &
97.5                    &
83.8
\\

6                       &
5 \tiny{($>$7.5)} &
72.8                    &
73.5                    &
0.23                    &
0.39                    &
74.1                    &
69.0                    &
89.0                    &
100                    &
86.0
\\

7                       &
5 \tiny{($>$10)}  &
118                     &
117                     &
0.23                    &
0.68                    &
118                     &
70.0                    &
88.0                    &
100                     &
86.0
\\

\midrule

8       &
8 \tiny{($>$5.0)} &
73.4                    &
74.5                    &
0.23                    &
0.27                    &
75.0                    &
66.0                    &
89.0                    &
98.7                    &
84.6
\\

\rowcolor{green!10}
9                       &
8 \tiny{($>$7.5)} &
97.2                    &
98.2                    &
0.23                    &
0.38                    &
98.8                    &
73.0                    &
90.0                    &
100                    &
87.7
\\

10                      &
8 \tiny{($>$10)}  &
178                     &
178                     &
0.23                    &
0.72                    &
179                     &
73.0                    &
90.0                    &
100                     &
87.7
\\

\midrule

11       &
14 \tiny{($>$5.0)} &
108                    &
110                    &
0.23                    &
0.27                    &
110                    &
71.0                    &
90.0                    &
100                    &
87.0
\\

12                      &
14 \tiny{($>$7.5)} &
161                     &
163                     &
0.23                    &
0.40                    &
164                     &
73.0                    &
90.0                    &
100                    &
87.7
\\

13                      &
14 \tiny{($>$10)} &
290                     &
291                     &
0.23                    &
0.72                    &
292                     &
75.0                    &
89.0                    &
100                     &
88.0
\\

\bottomrule

\end{tabular}
\vspace{-2mm}
\vspace{-3mm}
\end{table}

\begin{figure*}[t]
\footnotesize
\centering
\tabcolsep=0.02cm

\begin{tabular}{
p{0.11\textwidth} p{0.07\textwidth} @{\hspace{2.5mm}}
p{0.11\textwidth} p{0.07\textwidth} @{\hspace{2.5mm}}
p{0.11\textwidth} p{0.07\textwidth} @{\hspace{2.5mm}}
>{\columncolor{blue!10}[4pt][4pt]}p{0.11\textwidth} 
@{\hskip 0pt} 
>{\columncolor{blue!10}[4pt][3mm]}p{0.07\textwidth} 
@{\hspace{2.5mm}}
>{\columncolor{green!10}[4pt][4pt]}p{0.11\textwidth} 
@{\hskip 0pt} 
>{\columncolor{green!10}[4pt][8pt]}p{0.07\textwidth}
}

\rowcolor{gray!10}[0pt][8pt]
\multicolumn{10}{c}{\normalsize \textbf{Spatial}: A toothbrush below a pizza} \\

\includegraphics[width=\linewidth]{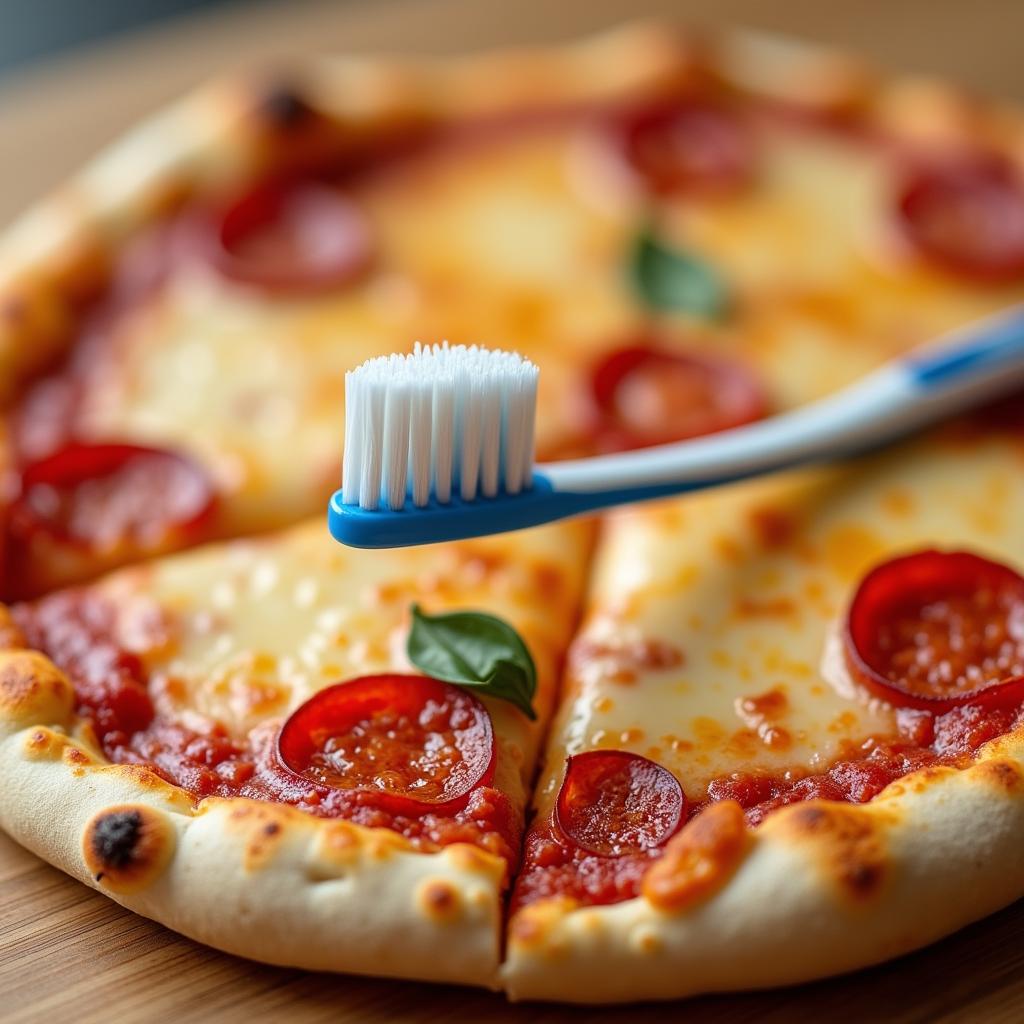} &
\shortstack{\textcolor{gray}{\verifiernameshort: }\textcolor[RGB]{31,119,180}{-1.56} \\\\ \textcolor{gray}{IR: }\textcolor[RGB]{255,127,14}{1.48} \\\\ \textcolor{gray}{PS: }\textcolor[RGB]{214,39,40}{24.3} \\\\ \textcolor{gray}{HP: }\textcolor[RGB]{44,160,44}{0.34}} &
\includegraphics[width=\linewidth]{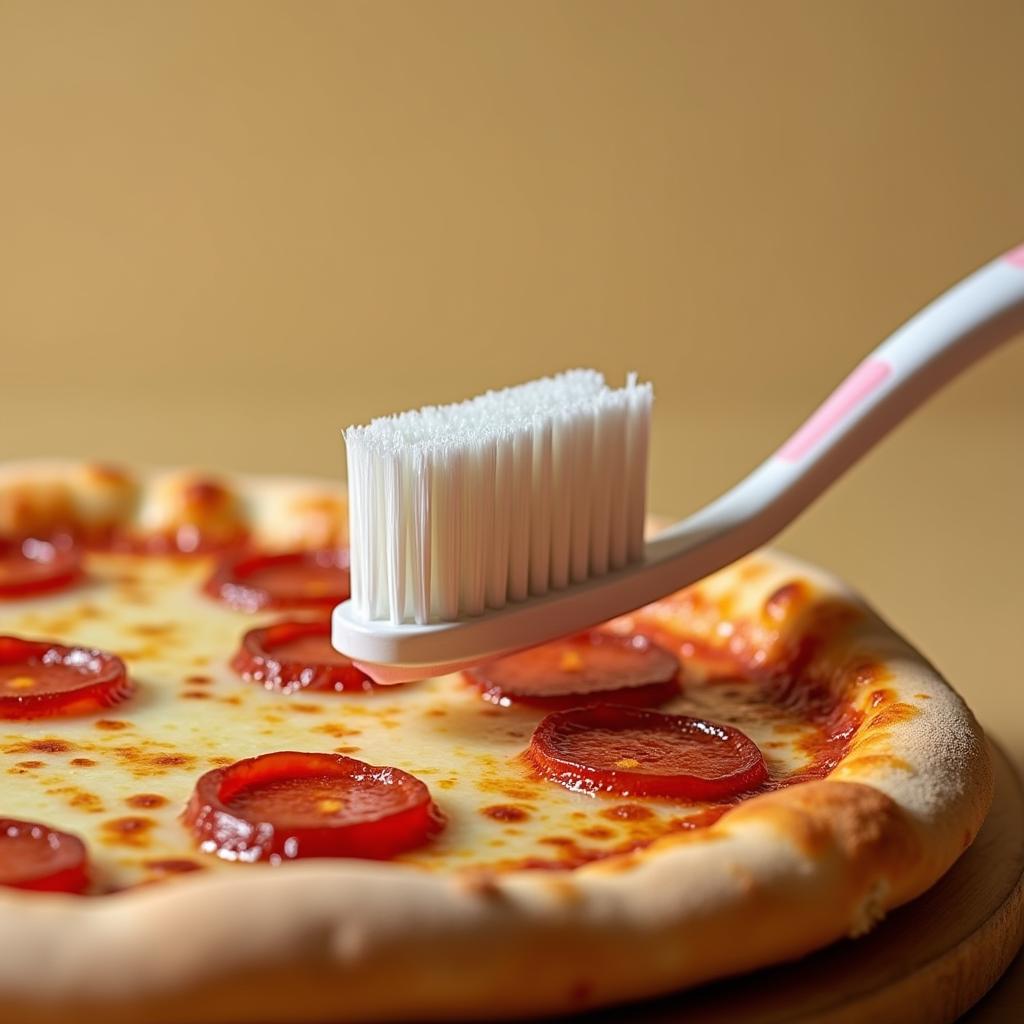} &
\shortstack{\textcolor{gray}{\verifiernameshort: }\textcolor[RGB]{31,119,180}{-1.43} \\\\ \textcolor{gray}{IR: }\textcolor[RGB]{255,127,14}{1.59} \\\\ \textcolor{gray}{PS: }\textcolor[RGB]{214,39,40}{24.5} \\\\ \textcolor{gray}{HP: }\textcolor[RGB]{44,160,44}{0.33}} &
\includegraphics[width=\linewidth]{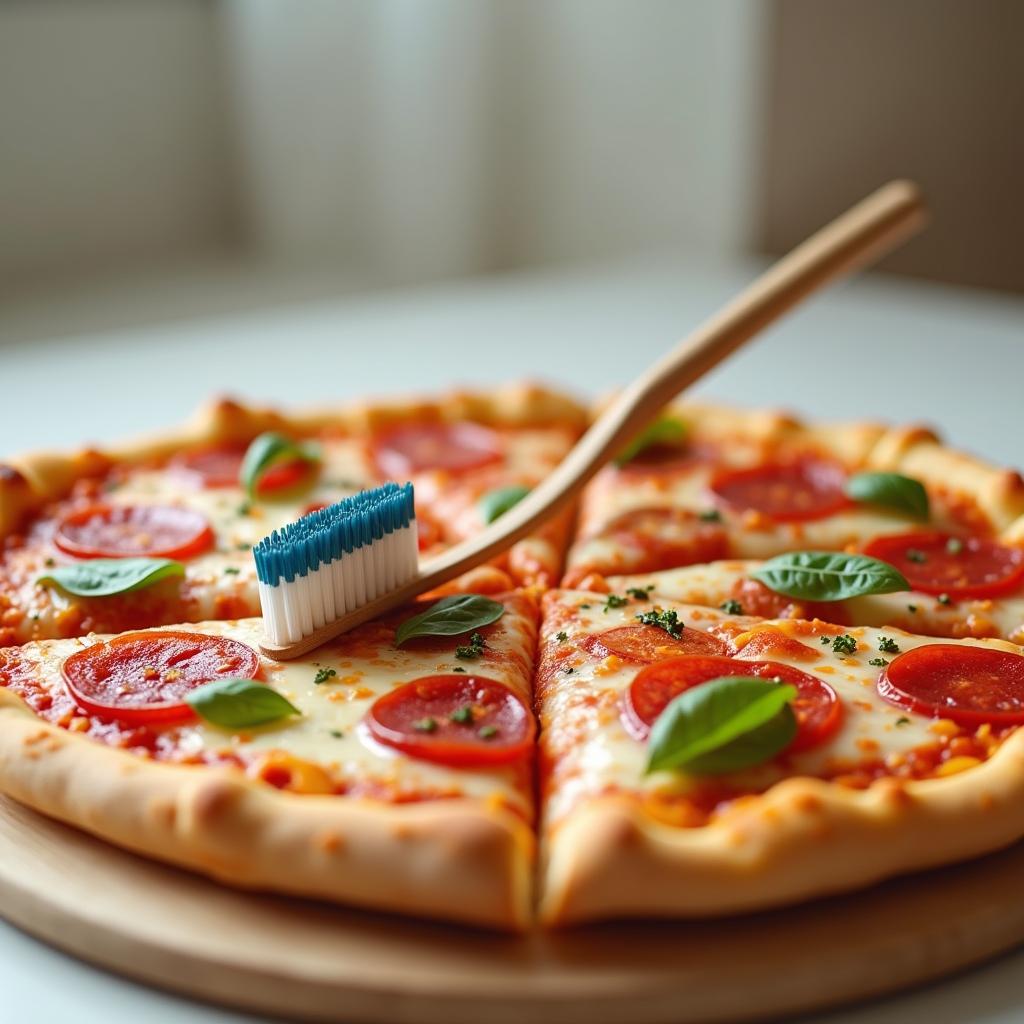} &
\shortstack{\textcolor{gray}{\verifiernameshort: }\textcolor[RGB]{31,119,180}{-1.00} \\\\ \textcolor{gray}{IR: }\textcolor[RGB]{255,127,14}{1.64} \\\\ \textcolor{gray}{PS: }\textcolor[RGB]{214,39,40}{23.5} \\\\ \textcolor{gray}{HP: }\textcolor[RGB]{44,160,44}{0.33}} &
\includegraphics[width=\linewidth]{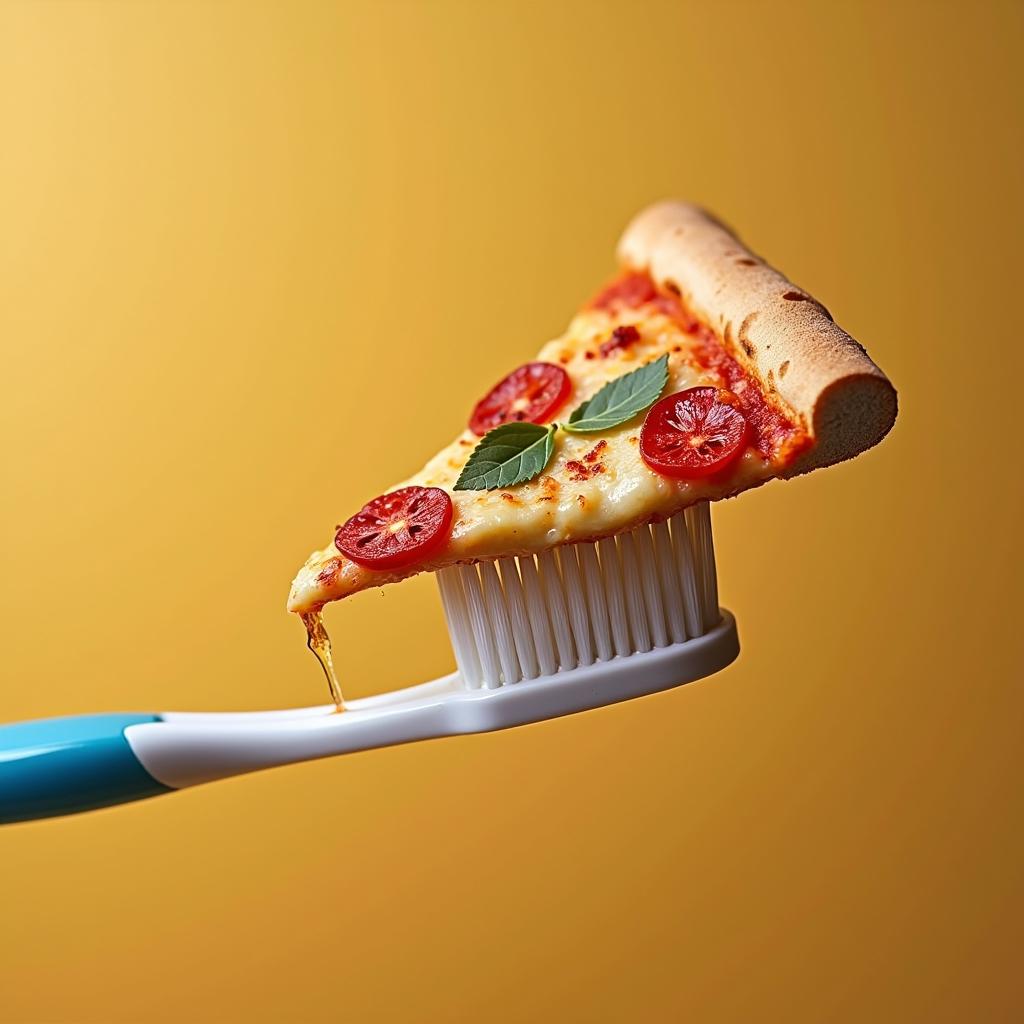} &
\shortstack{\textcolor{gray}{\verifiernameshort: }\textcolor[RGB]{31,119,180}{7.78} \\\\ \textcolor{gray}{IR: }\textcolor[RGB]{255,127,14}{0.78} \\\\ \textcolor{gray}{PS: }\textcolor[RGB]{214,39,40}{24.2} \\\\ \textcolor{gray}{HP: }\textcolor[RGB]{44,160,44}{0.31}} &
\includegraphics[width=\linewidth]{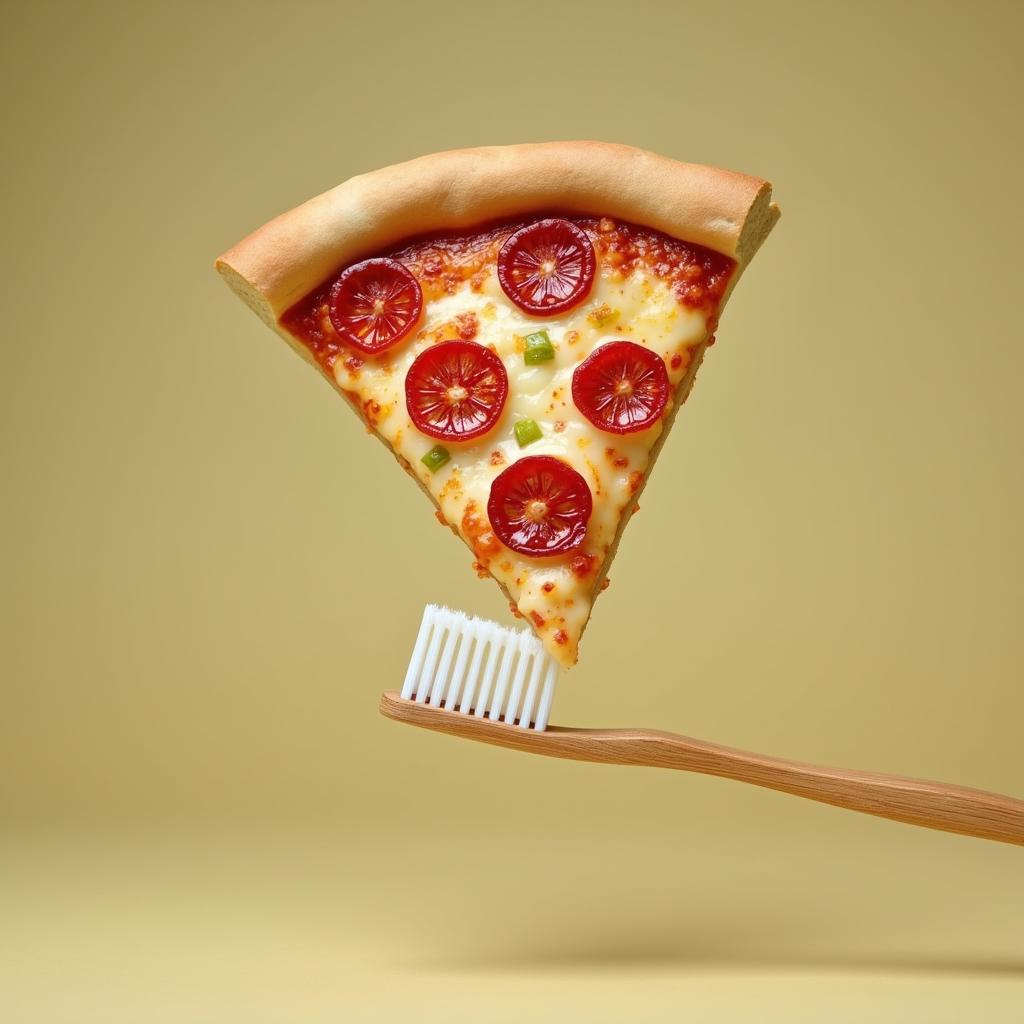} &
\shortstack{\textcolor{gray}{\verifiernameshort: }\textcolor[RGB]{31,119,180}{9.44} \\\\ \textcolor{gray}{IR: }\textcolor[RGB]{255,127,14}{0.37} \\\\ \textcolor{gray}{PS: }\textcolor[RGB]{214,39,40}{23.6} \\\\ \textcolor{gray}{HP: }\textcolor[RGB]{44,160,44}{0.29}} \\ [6pt]

\rowcolor{gray!10}[0pt][8pt]
\multicolumn{10}{c}{\normalsize \textbf{Counting}: Two cats and two dogs sitting on the grass} \\

\includegraphics[width=\linewidth]{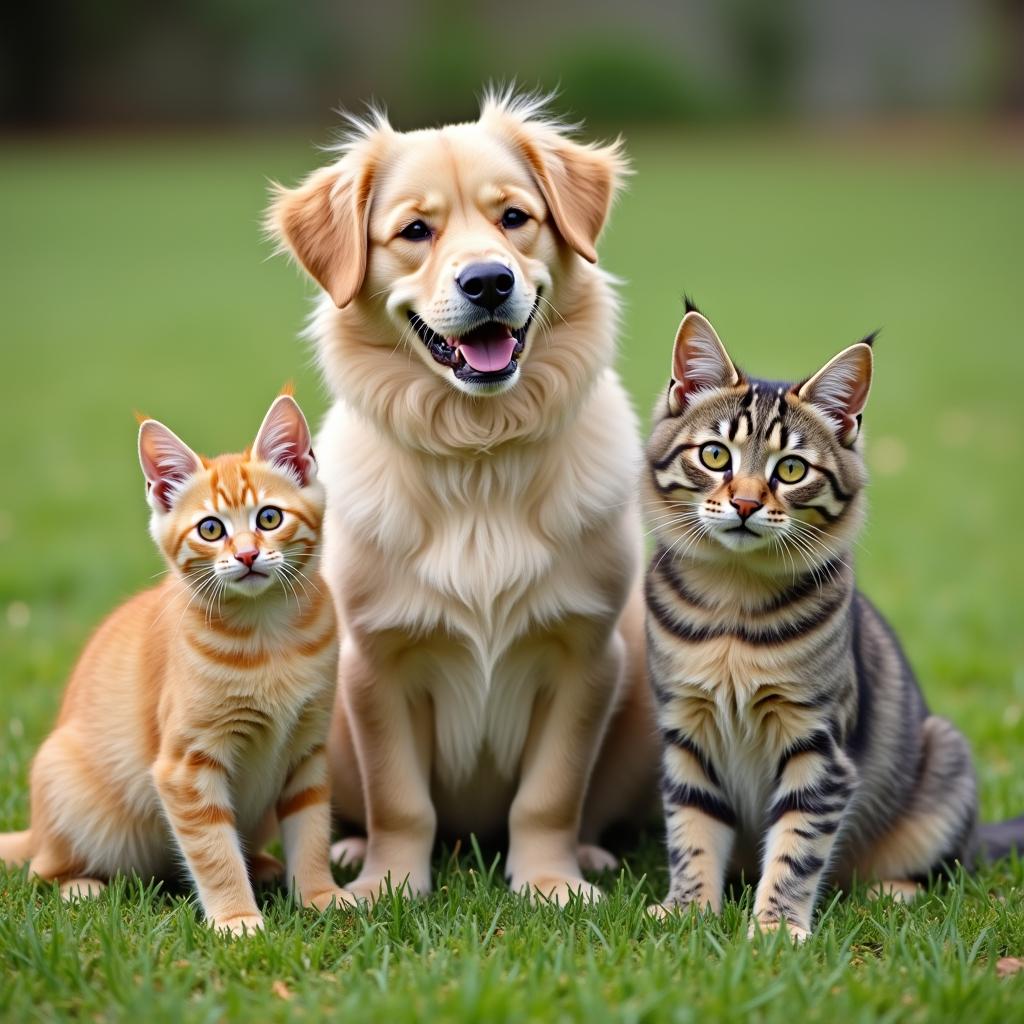} &
\shortstack{\textcolor{gray}{\verifiernameshort: }\textcolor[RGB]{31,119,180}{-0.50} \\\\ \textcolor{gray}{IR: }\textcolor[RGB]{255,127,14}{1.52} \\\\ \textcolor{gray}{PS: }\textcolor[RGB]{214,39,40}{25.12} \\\\ \textcolor{gray}{HP: }\textcolor[RGB]{44,160,44}{0.33}} &
\includegraphics[width=\linewidth]{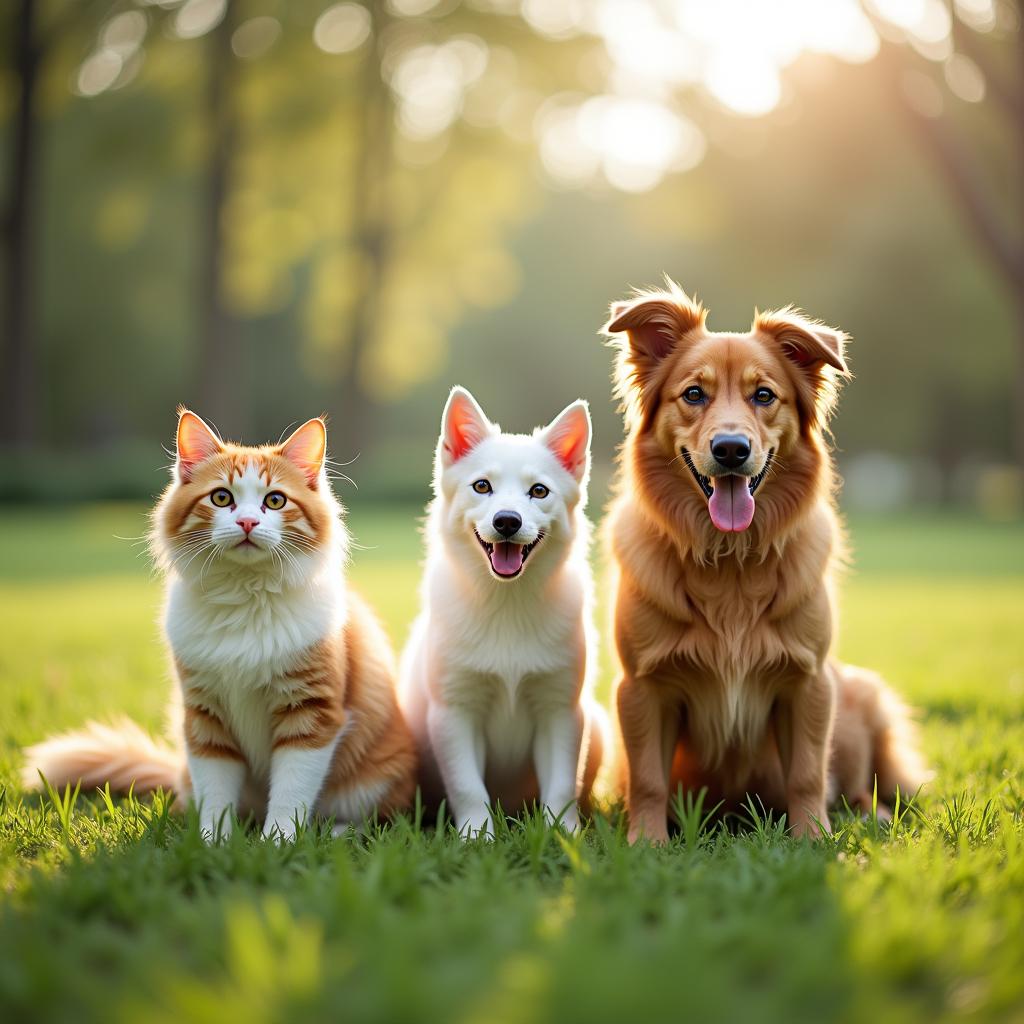} &
\shortstack{\textcolor{gray}{\verifiernameshort: }\textcolor[RGB]{31,119,180}{0.16} \\\\ \textcolor{gray}{IR: }\textcolor[RGB]{255,127,14}{1.61} \\\\ \textcolor{gray}{PS: }\textcolor[RGB]{214,39,40}{25.7} \\\\ \textcolor{gray}{HP: }\textcolor[RGB]{44,160,44}{0.33}} &
\includegraphics[width=\linewidth]{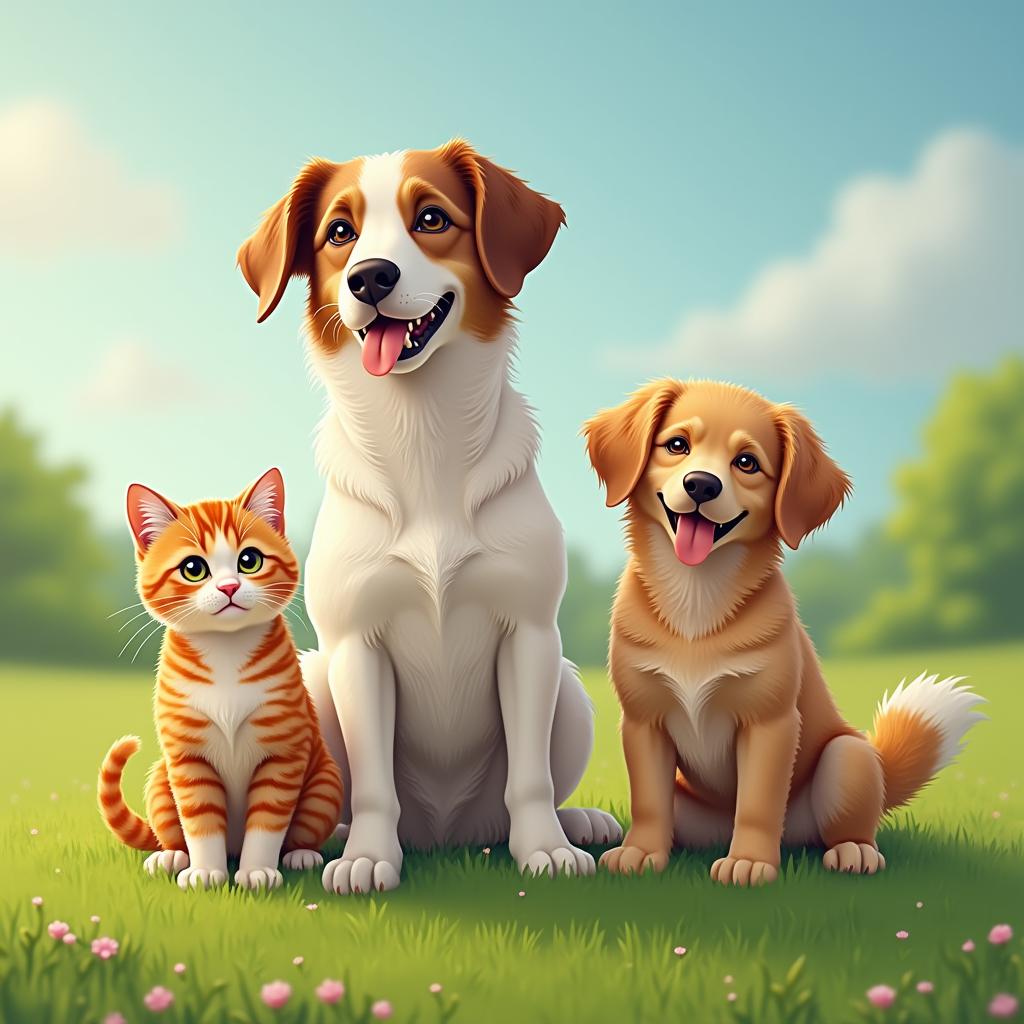} &
\shortstack{\textcolor{gray}{\verifiernameshort: }\textcolor[RGB]{31,119,180}{1.36} \\\\ \textcolor{gray}{IR: }\textcolor[RGB]{255,127,14}{1.82} \\\\ \textcolor{gray}{PS: }\textcolor[RGB]{214,39,40}{23.8} \\\\ \textcolor{gray}{HP: }\textcolor[RGB]{44,160,44}{0.31}} &
\includegraphics[width=\linewidth]{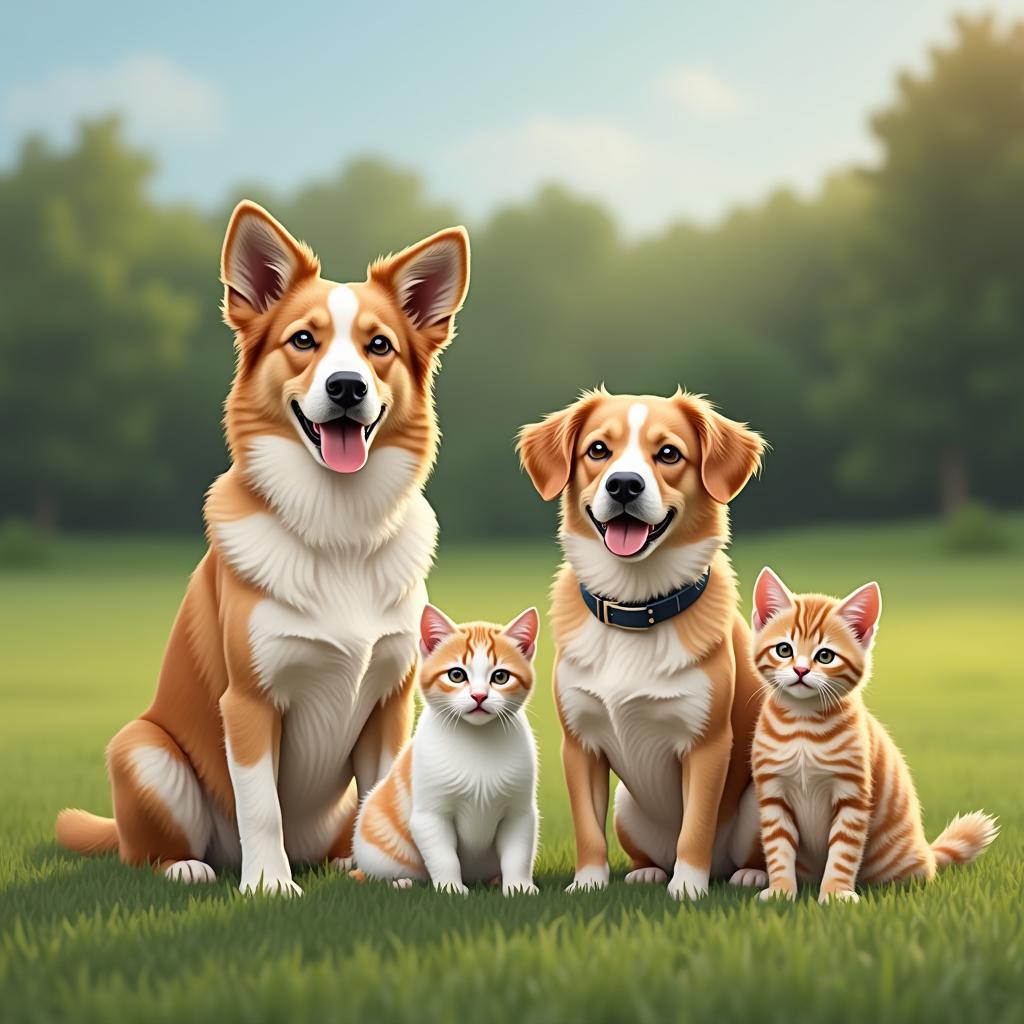} &
\shortstack{\textcolor{gray}{\verifiernameshort: }\textcolor[RGB]{31,119,180}{10.4} \\\\ \textcolor{gray}{IR: }\textcolor[RGB]{255,127,14}{1.77} \\\\ \textcolor{gray}{PS: }\textcolor[RGB]{214,39,40}{24.3} \\\\ \textcolor{gray}{HP: }\textcolor[RGB]{44,160,44}{0.33}} &
\includegraphics[width=\linewidth]{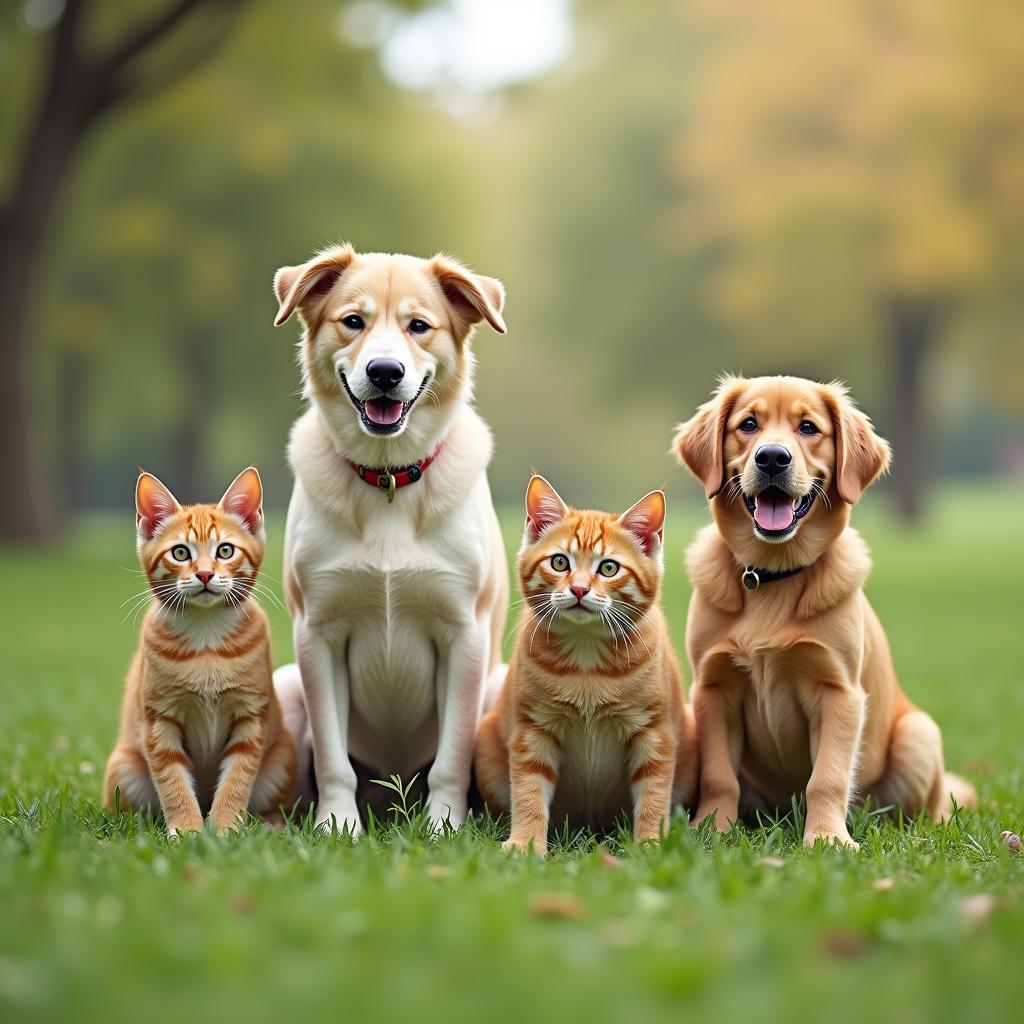} &
\shortstack{\textcolor{gray}{\verifiernameshort: }\textcolor[RGB]{31,119,180}{10.6} \\\\ \textcolor{gray}{IR: }\textcolor[RGB]{255,127,14}{1.29} \\\\ \textcolor{gray}{PS: }\textcolor[RGB]{214,39,40}{25.0} \\\\ \textcolor{gray}{HP: }\textcolor[RGB]{44,160,44}{0.33}} \\ [6pt]

\rowcolor{gray!10}[0pt][8pt]
\multicolumn{10}{c}{\normalsize \textbf{Colors}: An orange handbag and a green carrot} \\

\includegraphics[width=\linewidth]{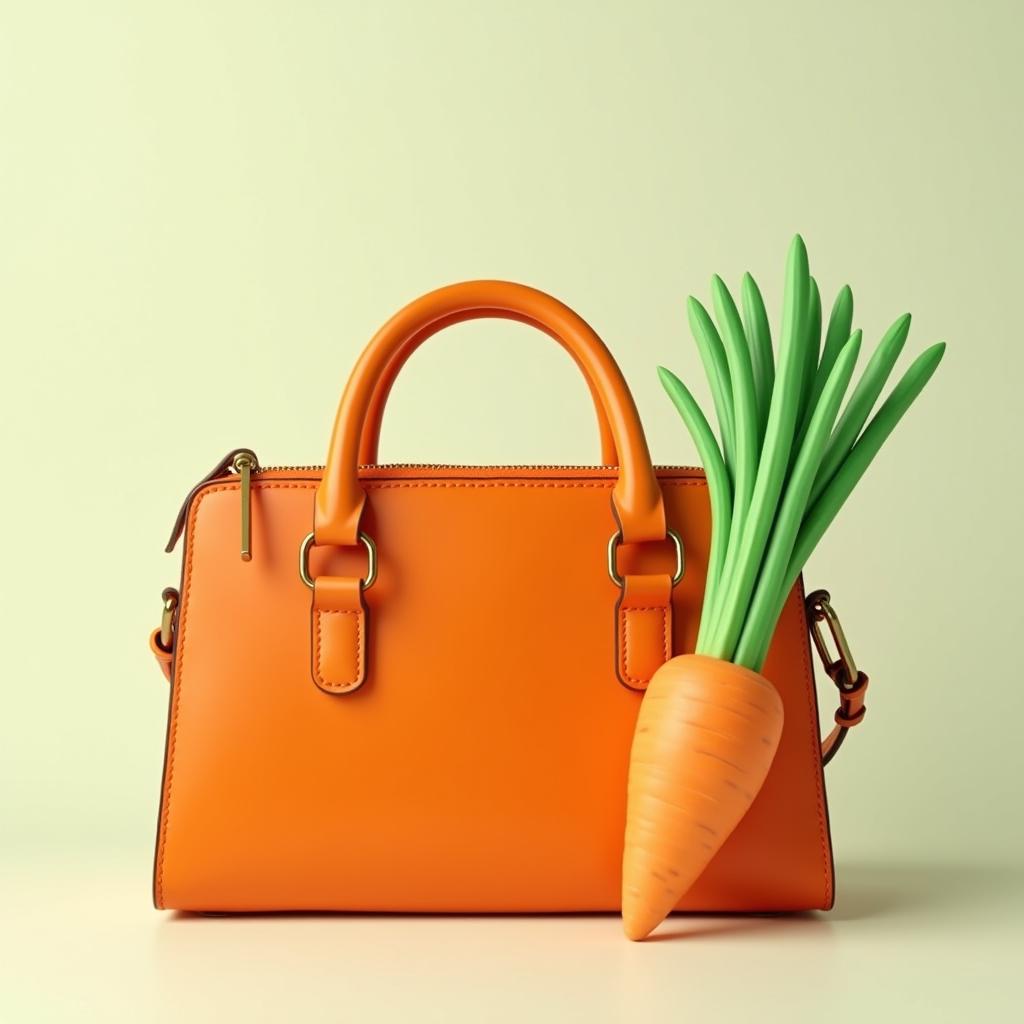} &
\shortstack{\textcolor{gray}{\verifiernameshort: }\textcolor[RGB]{31,119,180}{-2.54} \\\\ \textcolor{gray}{IR: }\textcolor[RGB]{255,127,14}{1.84} \\\\ \textcolor{gray}{PS: }\textcolor[RGB]{214,39,40}{25.0} \\\\ \textcolor{gray}{HP: }\textcolor[RGB]{44,160,44}{0.36}} &
\includegraphics[width=\linewidth]{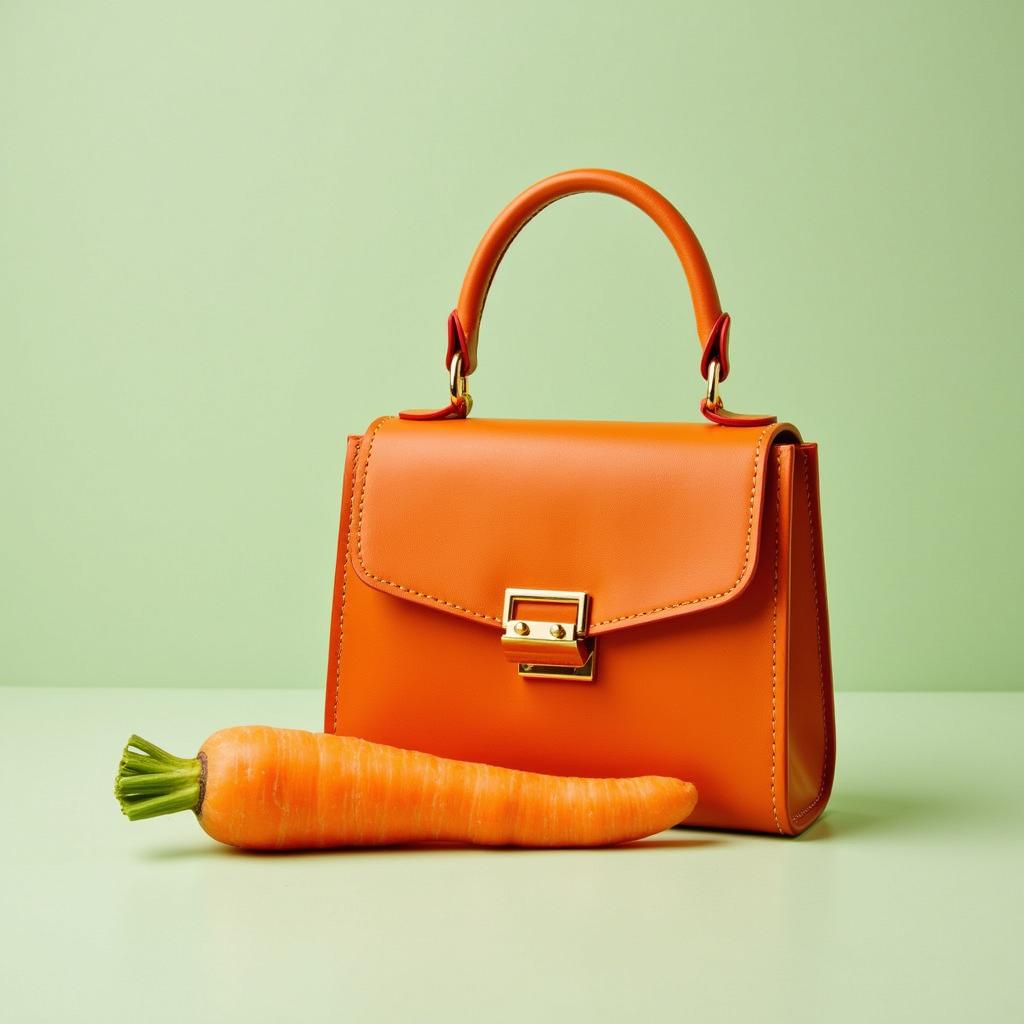} &
\shortstack{\textcolor{gray}{\verifiernameshort: }\textcolor[RGB]{31,119,180}{-0.54} \\\\ \textcolor{gray}{IR: }\textcolor[RGB]{255,127,14}{1.73} \\\\ \textcolor{gray}{PS: }\textcolor[RGB]{214,39,40}{25.5} \\\\ \textcolor{gray}{HP: }\textcolor[RGB]{44,160,44}{0.36}} &
\includegraphics[width=\linewidth]{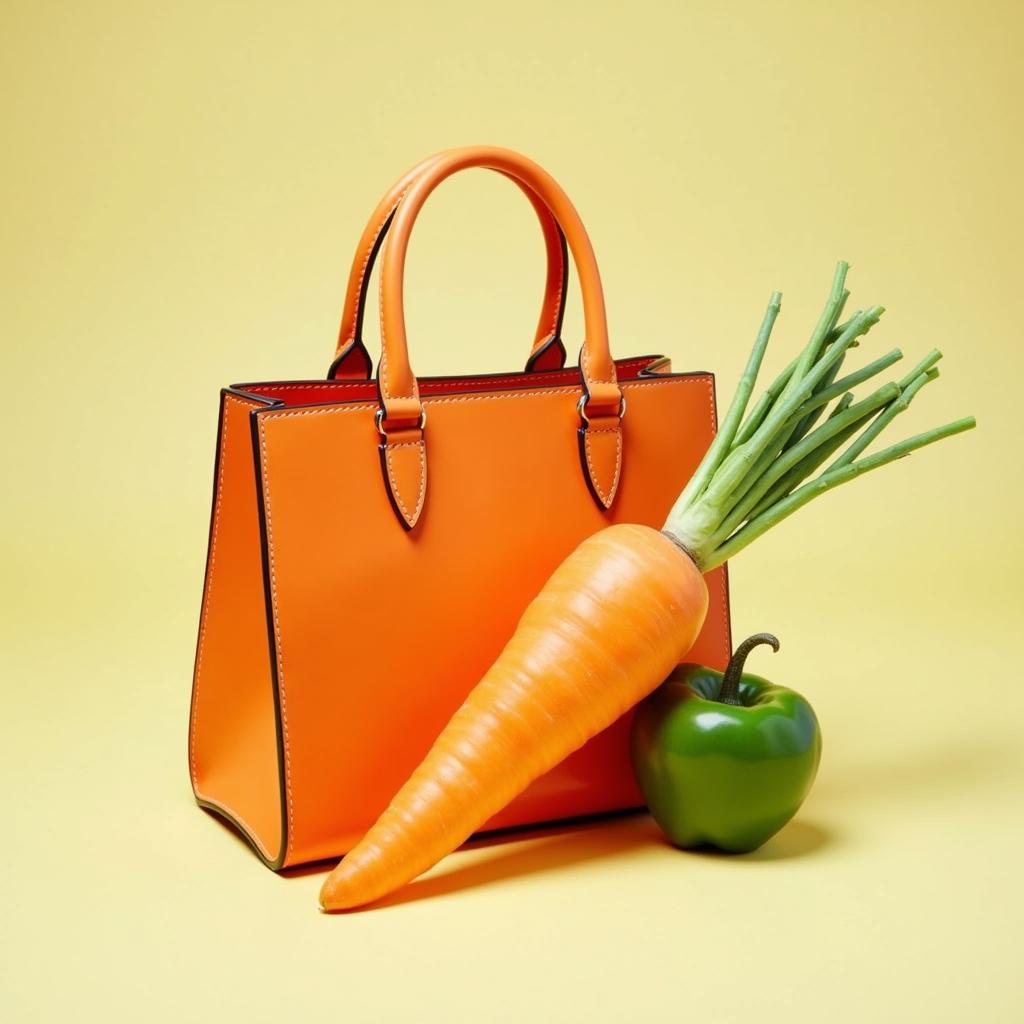} &
\shortstack{\textcolor{gray}{\verifiernameshort: }\textcolor[RGB]{31,119,180}{-0.02} \\\\ \textcolor{gray}{IR: }\textcolor[RGB]{255,127,14}{1.92} \\\\ \textcolor{gray}{PS: }\textcolor[RGB]{214,39,40}{24.2} \\\\ \textcolor{gray}{HP: }\textcolor[RGB]{44,160,44}{0.36}} &
\includegraphics[width=\linewidth]{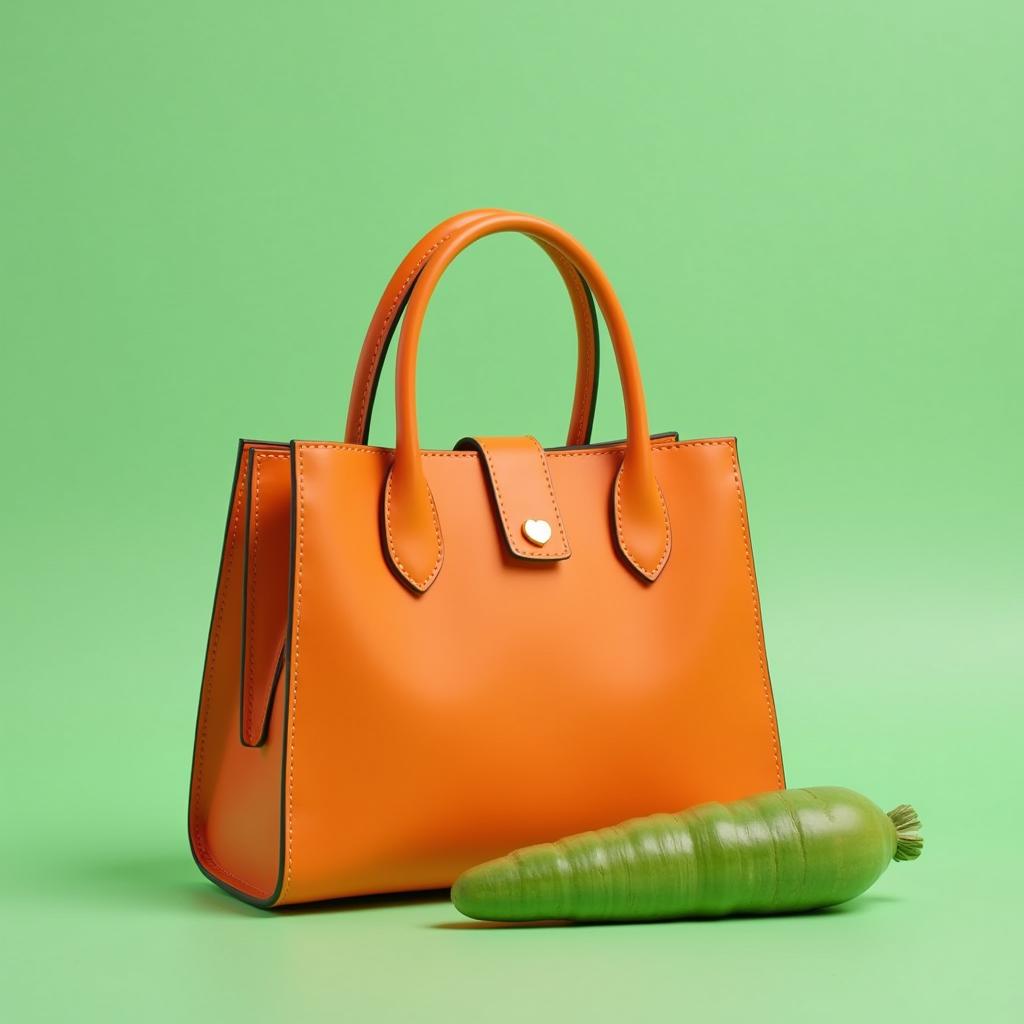} &
\shortstack{\textcolor{gray}{\verifiernameshort: }\textcolor[RGB]{31,119,180}{8.74} \\\\ \textcolor{gray}{IR: }\textcolor[RGB]{255,127,14}{1.87} \\\\ \textcolor{gray}{PS: }\textcolor[RGB]{214,39,40}{23.9} \\\\ \textcolor{gray}{HP: }\textcolor[RGB]{44,160,44}{0.32}} &
\includegraphics[width=\linewidth]{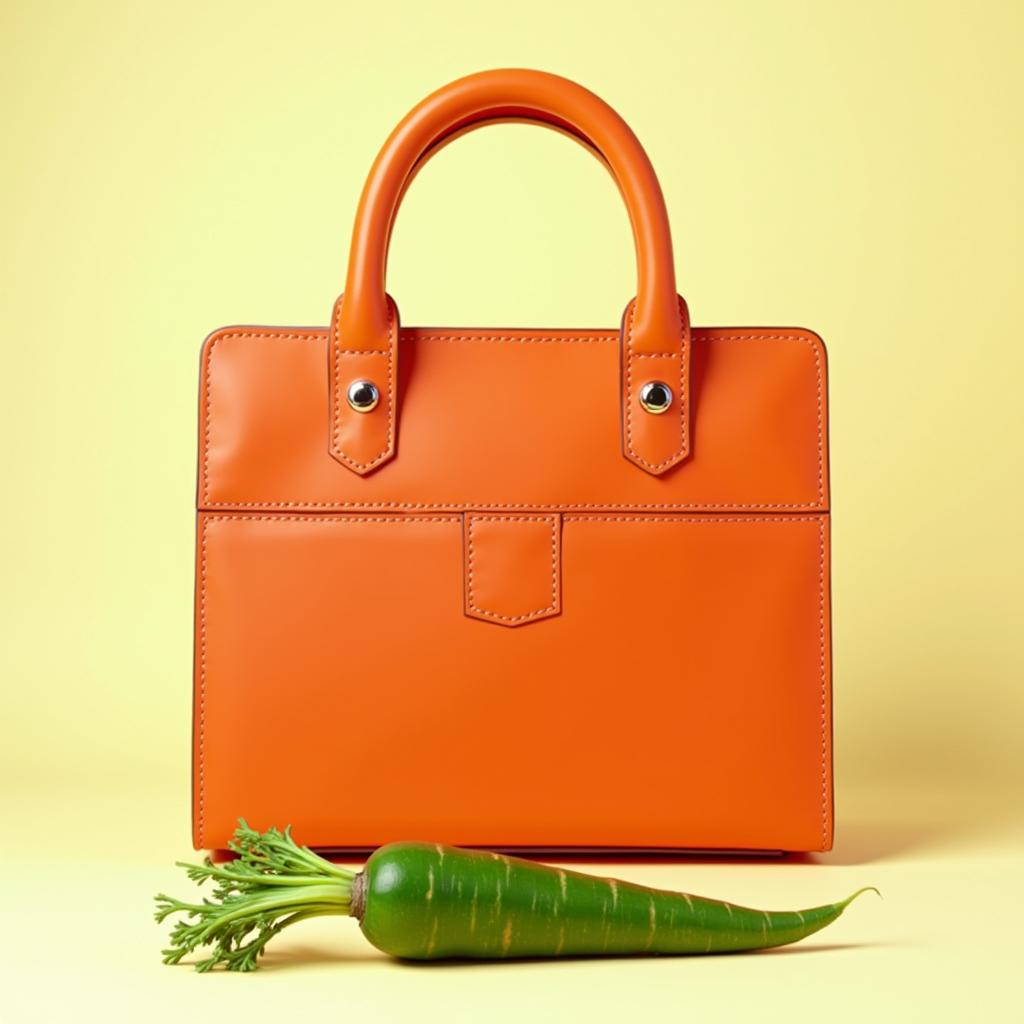} &
\shortstack{\textcolor{gray}{\verifiernameshort: }\textcolor[RGB]{31,119,180}{9.85} \\\\ \textcolor{gray}{IR: }\textcolor[RGB]{255,127,14}{1.84} \\\\ \textcolor{gray}{PS: }\textcolor[RGB]{214,39,40}{24.8} \\\\ \textcolor{gray}{HP: }\textcolor[RGB]{44,160,44}{0.33}} \\
\end{tabular}
\vspace{-2mm}
\caption{Qualitative comparison of verifier scores from our method, \verifiername{} (\verifiernameshort{}), against Image Reward (IR), Pick Score (PS), and HPSv2 (HP).
The first, second, and third columns show the top-ranked images selected by HP, PS, and IR, respectively.
The second-to-last column shows the second-highest ranked image selected by FV, while the last column shows the top-ranked image (among 40 candidates).
IR, PS, and HP, all assign lower scores to the correct images, while \verifiernameshort{} scores images correctly.}
\label{fig:qualitative_results}
\vspace{-3mm}
\end{figure*}

\subsection{\methodname{} Ablations}
\label{subsec:ablations}

\Cref{tab:strategies} presents ablations across
parallel~\vs~serial strategies, 
timesteps, and the choice of threshold in serial.
We present GenEval average accuracy, NFEs, and detailed timing info.
Row 1 presents results of ITS+FV for completeness.

\paragraph{\methodname{} offers controllable accuracy–efficiency trade-offs.}
The \textit{diffusion timestep} at which the clean latent is estimated is the key controlling factor in this trade-off.
Across \methodP{} (rows 2-4) and \methodS{} at $\gamma{=}7.5$ (rows 6, 9, 12) we see that increasing the diffusion timestep improves performance at the cost of additional (mainly) denoising time.
Compared to row 1,
at step 14 (rows 4, 12), T2I performance is slightly worse (-1\%, -1.6\%) with good time saving (50\%, 85\%).
At step 5 (rows 2, 6), T2I performance is worse still (-2.6\%, -3.3\%), but time savings peak (82\%, 93\%).

\paragraph{Thresholding is critical for \methodS.}
T2I performance is not solely determined by the diffusion timestep, but also the threshold $\gamma$ for \methodS.
A lower threshold is easier to cross, requires to explore fewer candidates (less time), but performs poorly.
On the contrary, a higher threshold is hard to cross, requires exploring more candidates (more time), and performs better.
This is validated by analyzing any set of 3 rows (5-7, 8-10, 11-13);
as threshold increases, both time and accuracy increase.

\paragraph{\methodS{} is more compute-efficient than \methodP{} at equivalent accuracy.}
To achieve 86.7\% accuracy, \methodP{} incurs NFE=223 at step 5 (row 2).
In contrast, \methodS{} achieves the similar accuracy (-0.7\%) at step 5 ($\gamma{=}10$) with NFE=118 (row 7).
Interestingly, at step 8 ($\gamma{=}7.5$), \methodS{} has lower NFE=97 and a slightly higher accuracy (row 9).
Similar trends are seen in \cref{fig:geneval_accuracy_vs_nfe} for $\gamma{=}7.5$ and $t{=}8$.

\paragraph{VAE and verifier time.}
A significant bottleneck in standard ITS (row 1) is the requirement to decode multiple candidates into pixel-space for verification, accounting for \SI{9.12}{\second} of VAE latency.
By moving candidate selection to the latent state and requiring only a single VAE decode, \methodname{} reduces VAE overhead to a constant \SI{0.23}{\second}.
Moreover, \methodS{} saves verifier time (\SI{0.38}{\second} for $\gamma{=}7.5$) compared to \methodP{}'s  \SI{1.35}{\second}, as exploration stops after the first seed that crosses the threshold.

\subsection{Analysis and Qualitative Results}
\label{subsec:qualitative}

\paragraph{Latent adaptation improves rank correlation with final image FV.}
We compare candidate rankings (across 40 seeds) obtained by applying FV to the fully denoised image \vs~those obtained using early estimates.
Specifically, \Cref{tab:ranking_exp} (row 1) shows that FV applied to clean image estimates result in medium rank correlation.
Our latent verifier with mapper (Stage 1, row 2) improves correlation at every evaluated step without the need for VAE decoding.
At step 8, correlation increases from 0.642 to 0.762.
Further joint training of the mapper and vision encoder (Stage 2, row 3) improves correlation to 0.809.
Similar trends are seen at step 5 and 14, with step 5 showing the largest gain of +0.221 (row 3 \vs~1).
Thus, our latent verifier is able to closely mimic the candidate ordering  post full denoising and decoding.

\begin{table}[t]
\centering
\small
\tabcolsep=0.9mm

\caption{Spearman rank correlation for GenEval prompts between FV on fully denoised image scores and:
(row 1) clean image estimates with FV; (rows 2, 3) clean latent estimates with the latent verifier ($\mcVlat$).
Our latent adaptation improves rank correlation.}
\label{tab:ranking_exp}
\vspace{-2mm}
\begin{tabular}{cccc}
\toprule
Scoring stage & Step 5 & Step 8 & Step 14 \\
\midrule
FV on clean image (\(\hat{x}_0\)) & 0.535 & 0.642 & 0.785 \\
Latent FV on clean latent (\(\hat{z}_0\)): Stage 1 & 0.680 & 0.762 & 0.842 \\
Latent FV on clean latent (\(\hat{z}_0\)): Stage 2 & 0.756 & 0.809 & 0.874 \\
\bottomrule
\end{tabular}
\vspace{-2mm}
\end{table}

\begin{table}[t]
\centering
\small
\tabcolsep=0.6mm
\begin{minipage}{0.35\linewidth}
\caption{Human evaluation of prompt adherence across FV score intervals.
Higher FV scores correspond to higher human approval.}
\label{tab:fv_human_approval}
\vspace{-2mm}
\end{minipage}
\hfill
\begin{minipage}{0.6\linewidth}
\begin{tabular}{@{}c c cc c@{}}
\toprule
FV score & Total & \multicolumn{2}{c}{Adheres?} & Approval \\
interval & images & Yes & No & (\%) \\

\midrule
$s {\leq} 5$       & 218 & 22  & 196 & 10.1 \\
$5 {<} s {\leq} 7.5$ & 52  & 37  & 15  & 71.2 \\
$s {>} 7.5$        & 130 & 125 & 5   & 96.2 \\
\bottomrule
\end{tabular}
\end{minipage}
\vspace{-4mm}
\end{table}

\paragraph{\verifiername{} scores agree with human preferences.}
We conduct a user study
with 400 images generated from 10 randomly selected GenEval prompts (40 seeds per prompt).
Ten participants evaluate 40 images (4 images $\times$ 10 prompts), and answer whether the image adheres to the given prompt (Yes/No).
\Cref{tab:fv_human_approval} shows the human approval rate for different FV score ranges.
As the score increases, the human approval rate also increases, with a score above 7.5 indicating a strong adherence (96.2\%) as indicated by raters.

\paragraph{\verifiername{} discriminates between correct/incorrect images.}
\cref{fig:qualitative_results}
shows the highest scoring outputs from different verifiers for multiple prompts:
(left-to-right) HPSv2, Pick Score, and ImageReward.
The last 2 columns are highest scoring candidates based on \verifiername{} (\verifiernameshort).
This reveals the robustness and compositional sensitivity of \verifiernameshort{}.
Across spatial, counting, and color-based compositional prompts, \verifiernameshort{}:
(i)~consistently assigns higher scores to semantically faithful generations, and
(ii)~maintains a clear separation between correct and incorrect samples.
This behavior closely mirrors the distributions shown in \cref{fig:verifier_dists}.

\paragraph{Appendix}
includes further experimental details, comprehensive SD3 results, rank correlation and matched NFE analysis, additional distribution plots and qualitative examples.

\section{Conclusion}
\label{sec:conclusion}

We presented \textit{\methodname{}}, an efficient inference-time scaling (ITS) framework for diffusion models.
We identified key bottlenecks in existing ITS approaches
(i)~\textit{Efficiency}: each candidate undergoes the full reverse diffusion process and is decoded before it can be scored by a verifier in pixel-space; and 
(ii)~\textit{Effectiveness}: existing verifiers provide unreliable signals on complex tasks where ITS is most required.
\methodname{} addressed these challenges by directly scoring candidates at an early timestep in the latent space dramatically reducing search cost as validated by our experiments.
Additionally, we introduced an approach to train verifiers capable of reliably scoring complex compositional prompts and adapted them to work in the latent space.
Overall, \methodname{} enabled generation of images with stronger compositional alignment at a fraction of the inference-time.

\paragraph{Acknowledgements.}
This work was supported by a research gift from Adobe Research and Gemini credits by Google.

\bibliographystyle{plainnat}
\bibliography{bib/longstrings, bib/main}

\begin{thebibliography}{82}
\providecommand{\natexlab}[1]{#1}
\providecommand{\url}[1]{\texttt{#1}}
\expandafter\ifx\csname urlstyle\endcsname\relax
  \providecommand{\doi}[1]{doi: #1}\else
  \providecommand{\doi}{doi: \begingroup \urlstyle{rm}\Url}\fi

\bibitem[Ahn et~al.(2026)Ahn, Kang, Lee, Min, Kim, Jang, Cho, Paul, Kim, Cha, et~al.]{ahn2024noiseworth}
Donghoon Ahn, Jiwon Kang, Sanghyun Lee, Jaewon Min, Minjae Kim, Wooseok Jang, Hyoungwon Cho, Sayak Paul, SeonHwa Kim, Eunju Cha, et~al.
\newblock {A Noise Is Worth Diffusion Guidance}.
\newblock In \emph{International Conference on Learning Representations (ICLR)}, 2026.

\bibitem[Albergo and Vanden-Eijnden(2023)]{albergobuilding}
Michael~Samuel Albergo and Eric Vanden-Eijnden.
\newblock {Building Normalizing Flows with Stochastic Interpolants}.
\newblock In \emph{International Conference on Learning Representations (ICLR)}, 2023.

\bibitem[Balachandran et~al.(2025)Balachandran, Chen, Chen, Garg, Joshi, Lara, Langford, Nushi, Vineet, Wu, et~al.]{balachandran2025inference}
Vidhisha Balachandran, Jingya Chen, Lingjiao Chen, Shivam Garg, Neel Joshi, Yash Lara, John Langford, Besmira Nushi, Vibhav Vineet, Yue Wu, et~al.
\newblock {Inference-Time Scaling for Complex Tasks: Where We Stand and What Lies Ahead}.
\newblock \emph{arXiv preprint arXiv:2504.00294}, 2025.

\bibitem[Bi et~al.(2025)Bi, Han, Liu, Tang, and Wang]{biforest}
Zhenni Bi, Kai Han, Chuanjian Liu, Yehui Tang, and Yunhe Wang.
\newblock {Forest-of-Thought: Scaling Test-Time Compute for Enhancing LLM Reasoning}.
\newblock In \emph{International Conference on Machine Learning (ICML)}, 2025.

\bibitem[{Black Forest Labs}(2024)]{flux2024}
{Black Forest Labs}.
\newblock {FLUX.1 [dev]}, 2024.

\bibitem[Bradley and Terry(1952)]{bradley1952rank}
Ralph~Allan Bradley and Milton~E. Terry.
\newblock {Rank Analysis of Incomplete Block Designs: I. The Method of Paired Comparisons}.
\newblock \emph{Biometrika}, pages 324--345, 1952.

\bibitem[Brown et~al.(2024)Brown, Juravsky, Ehrlich, Clark, Le, R{\'e}, and Mirhoseini]{brown2024large}
Bradley Brown, Jordan Juravsky, Ryan Ehrlich, Ronald Clark, Quoc~V Le, Christopher R{\'e}, and Azalia Mirhoseini.
\newblock {Large Language Monkeys: Scaling Inference Compute with Repeated Sampling}.
\newblock \emph{arXiv preprint arXiv:2407.21787}, 2024.

\bibitem[Bucciarelli et~al.(2026)Bucciarelli, Turri, Baraldi, Cornia, and Cucchiara]{bucciarelli2026tiny}
Davide Bucciarelli, Evelyn Turri, Lorenzo Baraldi, Marcella Cornia, and Rita Cucchiara.
\newblock Tiny inference-time scaling with latent verifiers.
\newblock In \emph{Proceedings of the IEEE/CVF Conference on Computer Vision and Pattern Recognition (CVPR) Findings}, 2026.

\bibitem[Chen et~al.(2024)Chen, Davis, Hanin, Bailis, Stoica, Zaharia, and Zou]{chen2024more}
Lingjiao Chen, Jared Davis, Boris Hanin, Peter Bailis, Ion Stoica, Matei Zaharia, and James Zou.
\newblock {Are More LLM Calls All You Need? Towards the Scaling Properties of Compound AI Systems}.
\newblock In \emph{Advances in Neural Information Processing Systems (NeurIPS)}, 2024.

\bibitem[Cobbe et~al.(2021)Cobbe, Kosaraju, Bavarian, Chen, Jun, Kaiser, Plappert, Tworek, Hilton, Nakano, et~al.]{cobbe2021training}
Karl Cobbe, Vineet Kosaraju, Mohammad Bavarian, Mark Chen, Heewoo Jun, Lukasz Kaiser, Matthias Plappert, Jerry Tworek, Jacob Hilton, Reiichiro Nakano, et~al.
\newblock {Training Verifiers to Solve Math Word Problems}.
\newblock \emph{arXiv preprint arXiv:2110.14168}, 2021.

\bibitem[Dahary et~al.(2024)Dahary, Patashnik, Aberman, and Cohen-Or]{dahary2024yourself}
Omer Dahary, Or~Patashnik, Kfir Aberman, and Daniel Cohen-Or.
\newblock {Be Yourself: Bounded Attention for Multi-Subject Text-to-Image Generation}.
\newblock In \emph{European Conference on Computer Vision (ECCV)}, 2024.

\bibitem[Esser et~al.(2024)Esser, Kulal, Blattmann, Entezari, M{\"u}ller, Saini, Levi, Lorenz, Sauer, Boesel, et~al.]{esser2024scaling}
Patrick Esser, Sumith Kulal, Andreas Blattmann, Rahim Entezari, Jonas M{\"u}ller, Harry Saini, Yam Levi, Dominik Lorenz, Axel Sauer, Frederic Boesel, et~al.
\newblock {Scaling Rectified Flow Transformers for High-Resolution Image Synthesis}.
\newblock In \emph{International Conference on Machine Learning (ICML)}, 2024.

\bibitem[Gandhi et~al.(2024)Gandhi, Lee, Grand, Liu, Cheng, Sharma, and Goodman]{gandhi2024stream}
Kanishk Gandhi, Denise Lee, Gabriel Grand, Muxin Liu, Winson Cheng, Archit Sharma, and Noah~D Goodman.
\newblock {Stream of Search (SoS): Learning to Search in Language}.
\newblock In \emph{Conference on Language Modeling (COLM)}, 2024.

\bibitem[Ghosh et~al.(2023)Ghosh, Hajishirzi, and Schmidt]{ghosh2023geneval}
Dhruba Ghosh, Hannaneh Hajishirzi, and Ludwig Schmidt.
\newblock {GenEval: An Object-Focused Framework for Evaluating Text-to-Image Alignment}.
\newblock In \emph{Advances in Neural Information Processing Systems (NeurIPS)}, 2023.

\bibitem[Hao et~al.(2023)Hao, Gu, Ma, Hong, Wang, Wang, and Hu]{hao2023reasoning}
Shibo Hao, Yi~Gu, Haodi Ma, Joshua Hong, Zhen Wang, Daisy Wang, and Zhiting Hu.
\newblock {Reasoning with Language Model is Planning with World Model}.
\newblock In \emph{Empirical Methods in Natural Language Processing (EMNLP)}, 2023.

\bibitem[He et~al.(2025)He, Liang, Wang, Wan, Zhang, Gai, and Pan]{he2025evoscaling}
Haoran He, Jiajun Liang, Xintao Wang, Pengfei Wan, Di~Zhang, Kun Gai, and Ling Pan.
\newblock {Scaling Image and Video Generation via Test-Time Evolutionary Search}.
\newblock \emph{arXiv preprint arXiv:2505.17618}, 2025.

\bibitem[Ho et~al.(2020)Ho, Jain, and Abbeel]{ho2020denoising}
Jonathan Ho, Ajay Jain, and Pieter Abbeel.
\newblock {Denoising Diffusion Probabilistic Models}.
\newblock In \emph{Advances in Neural Information Processing Systems (NeurIPS)}, 2020.

\bibitem[Hsieh et~al.(2023)Hsieh, Zhang, Ma, Kembhavi, and Krishna]{hsieh2023sugarcrepe}
Cheng-Yu Hsieh, Jieyu Zhang, Zixian Ma, Aniruddha Kembhavi, and Ranjay Krishna.
\newblock Sugarcrepe: Fixing hackable benchmarks for vision-language compositionality.
\newblock In \emph{Advances in Neural Information Processing Systems (NeurIPS)}, 2023.

\bibitem[Jain et~al.(2025)Jain, Sareen, Pedramfar, and Ravanbakhsh]{jaindiffusion}
Vineet Jain, Kusha Sareen, Mohammad Pedramfar, and Siamak Ravanbakhsh.
\newblock {Diffusion Tree Sampling: Scalable Inference-Time Alignment of Diffusion Models}.
\newblock In \emph{Advances in Neural Information Processing Systems (NeurIPS)}, 2025.

\bibitem[Jajal et~al.(2025)Jajal, Eliopoulos, Chou, Thiruvathukal, Davis, and Lu]{jajal2025inference}
Purvish Jajal, Nick~John Eliopoulos, Benjamin Shiue-Hal Chou, George~K Thiruvathukal, James~C Davis, and Yung-Hsiang Lu.
\newblock {Inference-Time Alignment of Diffusion Models via Evolutionary Algorithms}.
\newblock \emph{arXiv preprint arXiv:2506.00299}, 2025.

\bibitem[Karras et~al.(2022)Karras, Aittala, Aila, and Laine]{karras2022elucidating}
Tero Karras, Miika Aittala, Timo Aila, and Samuli Laine.
\newblock {Elucidating the Design Space of Diffusion-Based Generative Models}.
\newblock In \emph{Advances in Neural Information Processing Systems (NeurIPS)}, 2022.

\bibitem[Khalifa et~al.(2026)Khalifa, Agarwal, Logeswaran, Kim, Peng, Lee, Lee, and Wang]{khalifa2025process}
Muhammad Khalifa, Rishabh Agarwal, Lajanugen Logeswaran, Jaekyeom Kim, Hao Peng, Moontae Lee, Honglak Lee, and Lu~Wang.
\newblock {Process Reward Models That Think}.
\newblock \emph{Transactions on Machine Learning Research (TMLR)}, 2026.

\bibitem[Kirstain et~al.(2023)Kirstain, Polyak, Singer, Matiana, Penna, and Levy]{kirstain2023pickscore}
Yuval Kirstain, Adam Polyak, Uriel Singer, Shahbuland Matiana, Joe Penna, and Omer Levy.
\newblock {Pick-a-Pic: An Open Dataset of User Preferences for Text-to-Image Generation}.
\newblock In \emph{Advances in Neural Information Processing Systems (NeurIPS)}, 2023.

\bibitem[Li and Li(2025)]{liprmq}
Wendi Li and Yixuan Li.
\newblock {Process Reward Model with Q-value Rankings}.
\newblock In \emph{International Conference on Learning Representations (ICLR)}, 2025.

\bibitem[Li et~al.(2025)Li, Uehara, Su, Scalia, Biancalani, Regev, Levine, and Ji]{li2025dynamic}
Xiner Li, Masatoshi Uehara, Xingyu Su, Gabriele Scalia, Tommaso Biancalani, Aviv Regev, Sergey Levine, and Shuiwang Ji.
\newblock {Dynamic Search for Inference-Time Alignment in Diffusion Models}.
\newblock \emph{arXiv preprint arXiv:2503.02039}, 2025.

\bibitem[Liang et~al.(2026)Liang, Huang, Wang, and Zhang]{liang2026hidden}
Zhixiang Liang, Beichen Huang, Zheng Wang, and Minjia Zhang.
\newblock {Hidden States as Early Signals: Step-level Trace Evaluation and Pruning for Efficient Test-Time Scaling}.
\newblock In \emph{Findings of the Association for Computational Linguistics}, 2026.

\bibitem[Lightman et~al.(2024)Lightman, Kosaraju, Burda, Edwards, Baker, Lee, Leike, Schulman, Sutskever, and Cobbe]{lightman2023let}
Hunter Lightman, Vineet Kosaraju, Yuri Burda, Harrison Edwards, Bowen Baker, Teddy Lee, Jan Leike, John Schulman, Ilya Sutskever, and Karl Cobbe.
\newblock {Let's Verify Step by Step}.
\newblock In \emph{International Conference on Learning Representations (ICLR)}, 2024.

\bibitem[Lipman et~al.(2023)Lipman, Chen, Ben-Hamu, Nickel, and Le]{lipmanflow}
Yaron Lipman, Ricky~TQ Chen, Heli Ben-Hamu, Maximilian Nickel, and Matthew Le.
\newblock {Flow Matching for Generative Modeling}.
\newblock In \emph{International Conference on Learning Representations (ICLR)}, 2023.

\bibitem[Liu et~al.(2025)Liu, Gao, Zhao, Zhang, Li, Qi, Ouyang, and Zhou]{liu2025can}
Runze Liu, Junqi Gao, Jian Zhao, Kaiyan Zhang, Xiu Li, Biqing Qi, Wanli Ouyang, and Bowen Zhou.
\newblock {Can 1B LLM Surpass 405B LLM? Rethinking Compute-Optimal Test-Time Scaling}.
\newblock \emph{arXiv preprint arXiv:2502.06703}, 2025.

\bibitem[Liu et~al.(2023)Liu, Gong, et~al.]{liuflow}
Xingchao Liu, Chengyue Gong, et~al.
\newblock {Flow Straight and Fast: Learning to Generate and Transfer Data with Rectified Flow}.
\newblock In \emph{International Conference on Learning Representations (ICLR)}, 2023.

\bibitem[Liu et~al.(2026)Liu, Huang, Xue, Li, He, and Fu]{liu2026hpsv3plusplus}
Yijun Liu, Jie Huang, Zeyue Xue, Yuming Li, Ruizhe He, and Siming Fu.
\newblock {HPSv3++: Scaling Reward Models Across the Full Spectrum of Diffusion Model Capabilities}.
\newblock In \emph{ACM Multimedia (MM)}, 2026.

\bibitem[Ma et~al.(2025)Ma, Tong, Jia, Hu, Su, Zhang, Yang, Li, Jaakkola, Jia, et~al.]{ma2025inference}
Nanye Ma, Shangyuan Tong, Haolin Jia, Hexiang Hu, Yu-Chuan Su, Mingda Zhang, Xuan Yang, Yandong Li, Tommi Jaakkola, Xuhui Jia, et~al.
\newblock {Scaling Inference Time Compute for Diffusion Models}.
\newblock In \emph{Conference on Computer Vision and Pattern Recognition (CVPR)}, 2025.

\bibitem[Ma et~al.(2023)Ma, Zhou, Liu, Yuan, Liu, You, and Yang]{ma2023steplevel}
Qianli Ma, Haotian Zhou, Tingkai Liu, Jianbo Yuan, Pengfei Liu, Yang You, and Hongxia Yang.
\newblock {Let's Reward Step by Step: Step-Level Reward Model as the Navigators for Reasoning}.
\newblock \emph{arXiv preprint arXiv:2310.10080}, 2023.

\bibitem[Madaan et~al.(2023)Madaan, Tandon, Gupta, Hallinan, Gao, Wiegreffe, Alon, Dziri, Prabhumoye, Yang, et~al.]{madaan2023self}
Aman Madaan, Niket Tandon, Prakhar Gupta, Skyler Hallinan, Luyu Gao, Sarah Wiegreffe, Uri Alon, Nouha Dziri, Shrimai Prabhumoye, Yiming Yang, et~al.
\newblock {Self-Refine: Iterative Refinement with Self-Feedback}.
\newblock In \emph{Advances in Neural Information Processing Systems (NeurIPS)}, 2023.

\bibitem[Naik et~al.(2023)Naik, Chandrasekaran, Yuksekgonul, Palangi, and Nushi]{naik2023diversity}
Ranjita Naik, Varun Chandrasekaran, Mert Yuksekgonul, Hamid Palangi, and Besmira Nushi.
\newblock {Diversity of Thought Improves Reasoning Abilities of LLMs}.
\newblock \emph{arXiv preprint arXiv:2310.07088}, 2023.

\bibitem[Oshima et~al.(2025)Oshima, Suzuki, Matsuo, and Furuta]{oshimainference}
Yuta Oshima, Masahiro Suzuki, Yutaka Matsuo, and Hiroki Furuta.
\newblock {Inference-Time Text-to-Video Alignment with Diffusion Latent Beam Search}.
\newblock In \emph{Advances in Neural Information Processing Systems (NeurIPS)}, 2025.

\bibitem[Ouyang et~al.(2022)Ouyang, Wu, Jiang, Almeida, Wainwright, Mishkin, Zhang, Agarwal, Slama, Ray, et~al.]{ouyang2022humanfeedback}
Long Ouyang, Jeffrey Wu, Xu~Jiang, Diogo Almeida, Carroll Wainwright, Pamela Mishkin, Chong Zhang, Sandhini Agarwal, Katarina Slama, Alex Ray, et~al.
\newblock {Training Language Models to Follow Instructions with Human Feedback}.
\newblock In \emph{Advances in Neural Information Processing Systems (NeurIPS)}, 2022.

\bibitem[Phung et~al.(2024)Phung, Ge, and Huang]{phung2024grounded}
Quynh Phung, Songwei Ge, and Jia-Bin Huang.
\newblock {Grounded Text-to-Image Synthesis with Attention Refocusing}.
\newblock In \emph{Conference on Computer Vision and Pattern Recognition (CVPR)}, 2024.

\bibitem[Qi et~al.(2024)Qi, Bai, Xiong, and Xie]{qi2024notallnoise}
Zipeng Qi, Lichen Bai, Haoyi Xiong, and Zeke Xie.
\newblock {Not All Noises Are Created Equally: Diffusion Noise Selection and Optimization}.
\newblock \emph{arXiv preprint arXiv:2407.14041}, 2024.

\bibitem[Radford et~al.(2021)Radford, Kim, Hallacy, Ramesh, Goh, Agarwal, Sastry, Askell, Mishkin, Clark, et~al.]{radford2021learning}
Alec Radford, Jong~Wook Kim, Chris Hallacy, Aditya Ramesh, Gabriel Goh, Sandhini Agarwal, Girish Sastry, Amanda Askell, Pamela Mishkin, Jack Clark, et~al.
\newblock {Learning Transferable Visual Models from Natural Language Supervision}.
\newblock In \emph{International Conference on Machine Learning (ICML)}, 2021.

\bibitem[Ramesh and Mardani(2025)]{rameshtest}
Vignav Ramesh and Morteza Mardani.
\newblock {Test-Time Scaling of Diffusion Models via Noise Trajectory Search}.
\newblock In \emph{Advances in Neural Information Processing Systems (NeurIPS)}, 2025.

\bibitem[Saharia et~al.(2022)Saharia, Chan, Saxena, Li, Whang, Denton, Ghasemipour, Gontijo~Lopes, Karagol~Ayan, Salimans, et~al.]{saharia2022drawbench}
Chitwan Saharia, William Chan, Saurabh Saxena, Lala Li, Jay Whang, Emily~L Denton, Kamyar Ghasemipour, Raphael Gontijo~Lopes, Burcu Karagol~Ayan, Tim Salimans, et~al.
\newblock {Photorealistic Text-to-Image Diffusion Models with Deep Language Understanding}.
\newblock In \emph{Advances in Neural Information Processing Systems (NeurIPS)}, 2022.

\bibitem[Samuel et~al.(2023)Samuel, Ben-Ari, Darshan, Maron, and Chechik]{samuel2023normguided}
Dvir Samuel, Rami Ben-Ari, Nir Darshan, Haggai Maron, and Gal Chechik.
\newblock {Norm-Guided Latent Space Exploration for Text-to-Image Generation}.
\newblock In \emph{Advances in Neural Information Processing Systems (NeurIPS)}, 2023.

\bibitem[Samuel et~al.(2024)Samuel, Ben-Ari, Raviv, Darshan, and Chechik]{samuel2024generating}
Dvir Samuel, Rami Ben-Ari, Simon Raviv, Nir Darshan, and Gal Chechik.
\newblock {Generating Images of Rare Concepts Using Pre-trained Diffusion Models}.
\newblock In \emph{Association for the Advancement of Artificial Intelligence (AAAI)}, 2024.

\bibitem[Saxena et~al.(2025)Saxena, Srivastava, and Tapaswi]{saxena2025maler}
Shivank Saxena, Dhruv Srivastava, and Makarand Tapaswi.
\newblock {MALeR: Improving Compositional Fidelity in Layout-Guided Generation}.
\newblock \emph{ACM Transactions on Graphics (TOG)}, 44\penalty0 (6):\penalty0 1--12, 2025.

\bibitem[Setlur et~al.(2025)Setlur, Nagpal, Fisch, Geng, Eisenstein, Agarwal, Agarwal, Berant, and Kumar]{setlurrewarding}
Amrith Setlur, Chirag Nagpal, Adam Fisch, Xinyang Geng, Jacob Eisenstein, Rishabh Agarwal, Alekh Agarwal, Jonathan Berant, and Aviral Kumar.
\newblock {Rewarding Progress: Scaling Automated Process Verifiers for LLM Reasoning}.
\newblock In \emph{International Conference on Learning Representations (ICLR)}, 2025.

\bibitem[Singhal et~al.(2025)Singhal, Horvitz, Teehan, Ren, Yu, Mckeown, and Ranganath]{singhal2025general}
Raghav Singhal, Zachary Horvitz, Ryan Teehan, Mengye Ren, Zhou Yu, Kathleen Mckeown, and Rajesh Ranganath.
\newblock {A General Framework for Inference-Time Scaling and Steering of Diffusion Models}.
\newblock In \emph{International Conference on Machine Learning (ICML)}, 2025.

\bibitem[Snell et~al.(2025)Snell, Lee, Xu, and Kumar]{snell2024scaling}
Charlie Snell, Jaehoon Lee, Kelvin Xu, and Aviral Kumar.
\newblock {Scaling LLM Test-Time Compute Optimally Can Be More Effective than Scaling Parameters for Reasoning}.
\newblock In \emph{International Conference on Learning Representations (ICLR)}, 2025.

\bibitem[Song et~al.(2021{\natexlab{a}})Song, Meng, and Ermon]{songddim}
Jiaming Song, Chenlin Meng, and Stefano Ermon.
\newblock {Denoising Diffusion Implicit Models}.
\newblock In \emph{International Conference on Learning Representations (ICLR)}, 2021{\natexlab{a}}.

\bibitem[Song et~al.(2021{\natexlab{b}})Song, Sohl-Dickstein, Kingma, Kumar, Ermon, and Poole]{songscore}
Yang Song, Jascha Sohl-Dickstein, Diederik~P Kingma, Abhishek Kumar, Stefano Ermon, and Ben Poole.
\newblock {Score-Based Generative Modeling through Stochastic Differential Equations}.
\newblock In \emph{International Conference on Learning Representations (ICLR)}, 2021{\natexlab{b}}.

\bibitem[Staniszewski et~al.(2026)Staniszewski, Kuci{\'n}ski, and Deja]{staniszewski2024thereandback}
{\L}ukasz Staniszewski, {\L}ukasz Kuci{\'n}ski, and Kamil Deja.
\newblock {There and Back Again: On the Relation between Noise and Image Inversions in Diffusion Models}.
\newblock In \emph{International Conference on Learning Representations (ICLR)}, 2026.

\bibitem[Stiennon et~al.(2020)Stiennon, Ouyang, Wu, Ziegler, Lowe, Voss, Radford, Amodei, and Christiano]{stiennon2020summarize}
Nisan Stiennon, Long Ouyang, Jeffrey Wu, Daniel Ziegler, Ryan Lowe, Chelsea Voss, Alec Radford, Dario Amodei, and Paul~F Christiano.
\newblock {Learning to Summarize with Human Feedback}.
\newblock In \emph{Advances in Neural Information Processing Systems (NeurIPS)}, 2020.

\bibitem[Su et~al.(2025)Su, Sukhbaatar, Rabbat, Tian, and Zheng]{sudualformer}
DiJia Su, Sainbayar Sukhbaatar, Michael Rabbat, Yuandong Tian, and Qinqing Zheng.
\newblock {Dualformer: Controllable Fast and Slow Thinking by Learning with Randomized Reasoning Traces}.
\newblock In \emph{International Conference on Learning Representations (ICLR)}, 2025.

\bibitem[Su et~al.(2026)Su, Wang, Schmidt, and Yeung-Levy]{su2026rethinking}
Shiye Su, Xiaohan Wang, Ludwig Schmidt, and Serena Yeung-Levy.
\newblock {Rethinking Visual Reasoning in Text-to-Image Reward Modeling}.
\newblock In \emph{Advances in Neural Information Processing Systems (NeurIPS)}, 2026.

\bibitem[Suh et~al.(2026)Suh, Li, Shih, Wang, Xia, Fu, and Lin]{suhthinkhard}
Hyewon Suh, Chaojian Li, Cheng-Jhih Shih, Zheng Wang, Kejing Xia, Yonggan Fu, and Yingyan~Celine Lin.
\newblock {Think Hard Only When Needed: A Hybrid Best-of-N and Beam Search for Efficient Test-Time Compute}.
\newblock In \emph{Findings of the Association for Computational Linguistics (EACL)}, 2026.

\bibitem[Team et~al.(2023)Team, Anil, Borgeaud, Alayrac, Yu, Soricut, Schalkwyk, Dai, Hauth, Millican, et~al.]{google2023gemini}
Gemini Team, Rohan Anil, Sebastian Borgeaud, Jean-Baptiste Alayrac, Jiahui Yu, Radu Soricut, Johan Schalkwyk, Andrew~M Dai, Anja Hauth, Katie Millican, et~al.
\newblock {Gemini: A Family of Highly Capable Multimodal Models}.
\newblock \emph{arXiv preprint arXiv:2312.11805}, 2023.

\bibitem[team(2024)]{sd3m}
Stability.ai team.
\newblock {Stable Diffusion 3 - Medium}, 2024.
\newblock Accessed: May 6, 2026.

\bibitem[Tschannen et~al.(2025)Tschannen, Gritsenko, Wang, Naeem, Alabdulmohsin, Parthasarathy, Evans, Beyer, Xia, Mustafa, et~al.]{tschannen2025siglip2}
Michael Tschannen, Alexey Gritsenko, Xiao Wang, Muhammad~Ferjad Naeem, Ibrahim Alabdulmohsin, Nikhil Parthasarathy, Talfan Evans, Lucas Beyer, Ye~Xia, Basil Mustafa, et~al.
\newblock Siglip 2: Multilingual vision-language encoders with improved semantic understanding, localization, and dense features.
\newblock \emph{arXiv preprint arXiv:2502.14786}, 2025.

\bibitem[von Platen et~al.(2022)von Platen, Patil, Lozhkov, Cuenca, Lambert, Rasul, Davaadorj, Nair, Paul, Berman, Xu, Liu, and Wolf]{von-platen-etal-2022-diffusers}
Patrick von Platen, Suraj Patil, Anton Lozhkov, Pedro Cuenca, Nathan Lambert, Kashif Rasul, Mishig Davaadorj, Dhruv Nair, Sayak Paul, William Berman, Yiyi Xu, Steven Liu, and Thomas Wolf.
\newblock Diffusers: State-of-the-art diffusion models, 2022.

\bibitem[Wang et~al.(2024)Wang, Li, Shao, Xu, Dai, Li, Chen, Wu, and Sui]{wang2024math}
Peiyi Wang, Lei Li, Zhihong Shao, Runxin Xu, Damai Dai, Yifei Li, Deli Chen, Yu~Wu, and Zhifang Sui.
\newblock {Math-Shepherd: Verify and Reinforce LLMs Step-by-Step without Human Annotations}.
\newblock In \emph{Association of Computational Linguistics (ACL)}, 2024.

\bibitem[Wang et~al.(2025)Wang, Huang, Zhu, Russakovsky, and Wu]{wang2025silent}
Ruoyu Wang, Huayang Huang, Ye~Zhu, Olga Russakovsky, and Yu~Wu.
\newblock {The Silent Assistant: NoiseQuery as Implicit Guidance for Goal-Driven Image Generation}.
\newblock In \emph{International Conference on Computer Vision (ICCV)}, 2025.

\bibitem[Wang et~al.(2023)Wang, Wei, Schuurmans, Le, Chi, Narang, Chowdhery, and Zhou]{wangself}
Xuezhi Wang, Jason Wei, Dale Schuurmans, Quoc~V Le, Ed~H Chi, Sharan Narang, Aakanksha Chowdhery, and Denny Zhou.
\newblock {Self-Consistency Improves Chain of Thought Reasoning in Language Models}.
\newblock In \emph{International Conference on Learning Representations (ICLR)}, 2023.

\bibitem[Wei et~al.(2022)Wei, Wang, Schuurmans, Bosma, Ichter, Xia, Chi, Le, Zhou, et~al.]{wei2022chain}
Jason Wei, Xuezhi Wang, Dale Schuurmans, Maarten Bosma, Brian Ichter, Fei Xia, Ed~Chi, Quoc~V Le, Denny Zhou, et~al.
\newblock {Chain-of-Thought Prompting Elicits Reasoning in Large Language Models}.
\newblock In \emph{Advances in Neural Information Processing Systems (NeurIPS)}, 2022.

\bibitem[Welleck et~al.(2024)Welleck, Bertsch, Finlayson, Schoelkopf, Xie, Neubig, Kulikov, and Harchaoui]{welleckdecoding}
Sean Welleck, Amanda Bertsch, Matthew Finlayson, Hailey Schoelkopf, Alex Xie, Graham Neubig, Ilia Kulikov, and Zaid Harchaoui.
\newblock {From Decoding to Meta-Generation: Inference-Time Algorithms for Large Language Models}.
\newblock \emph{Transactions on Machine Learning Research (TMLR)}, 2024.

\bibitem[Wu et~al.(2023)Wu, Hao, Sun, Chen, Zhu, Zhao, and Li]{wu2023hpsv2}
Xiaoshi Wu, Yiming Hao, Keqiang Sun, Yixiong Chen, Feng Zhu, Rui Zhao, and Hongsheng Li.
\newblock {Human Preference Score v2: A Solid Benchmark for Evaluating Human Preferences of Text-to-Image Synthesis}.
\newblock \emph{arXiv preprint arXiv:2306.09341}, 2023.

\bibitem[Wu et~al.(2025)Wu, Sun, Li, Welleck, and Yang]{wu2024inference}
Yangzhen Wu, Zhiqing Sun, Shanda Li, Sean Welleck, and Yiming Yang.
\newblock {Inference Scaling Laws: An Empirical Analysis of Compute-Optimal Inference for LLM Problem-Solving}.
\newblock In \emph{International Conference on Learning Representations (ICLR)}, 2025.

\bibitem[Xie et~al.(2024)Xie, Goyal, Zheng, Kan, Lillicrap, Kawaguchi, and Shieh]{xie2024monte}
Yuxi Xie, Anirudh Goyal, Wenyue Zheng, Min-Yen Kan, Timothy~P Lillicrap, Kenji Kawaguchi, and Michael Shieh.
\newblock {Monte Carlo Tree Search Boosts Reasoning via Iterative Preference Learning}.
\newblock \emph{arXiv preprint arXiv:2405.00451}, 2024.

\bibitem[Xu et~al.(2023)Xu, Liu, Wu, Tong, Li, Ding, Tang, and Dong]{xu2023imagereward}
Jiazheng Xu, Xiao Liu, Yuchen Wu, Yuxuan Tong, Qinkai Li, Ming Ding, Jie Tang, and Yuxiao Dong.
\newblock {ImageReward: Learning and Evaluating Human Preferences for Text-to-Image Generation}.
\newblock In \emph{Advances in Neural Information Processing Systems (NeurIPS)}, 2023.

\bibitem[Xu et~al.(2025)Xu, Zhang, and Shi]{xu2025good}
Katherine Xu, Lingzhi Zhang, and Jianbo Shi.
\newblock {Good Seed Makes a Good Crop: Discovering Secret Seeds in Text-to-Image Diffusion Models}.
\newblock In \emph{Winter Conference on Applications of Computer Vision (WACV)}, 2025.

\bibitem[Yang et~al.(2025{\natexlab{a}})Yang, Li, Yang, Zhang, Hui, Zheng, Yu, Gao, Huang, Lv, et~al.]{yang2025qwen3}
An~Yang, Anfeng Li, Baosong Yang, Beichen Zhang, Binyuan Hui, Bo~Zheng, Bowen Yu, Chang Gao, Chengen Huang, Chenxu Lv, et~al.
\newblock {Qwen3 Technical Report}.
\newblock \emph{arXiv preprint arXiv:2505.09388}, 2025{\natexlab{a}}.

\bibitem[Yang et~al.(2025{\natexlab{b}})Yang, Tang, Hu, Yin, Li, Liu, Peng, Gao, He, Ge, et~al.]{yang2025scalingnoise}
Haolin Yang, Feilong Tang, Ming Hu, Qingyu Yin, Yulong Li, Yexin Liu, Zelin Peng, Peng Gao, Junjun He, Zongyuan Ge, et~al.
\newblock {ScalingNoise: Scaling Inference-Time Search for Generating Infinite Videos}.
\newblock \emph{arXiv preprint arXiv:2503.16400}, 2025{\natexlab{b}}.

\bibitem[Yao et~al.(2023)Yao, Yu, Zhao, Shafran, Griffiths, Cao, and Narasimhan]{yao2023tree}
Shunyu Yao, Dian Yu, Jeffrey Zhao, Izhak Shafran, Tom Griffiths, Yuan Cao, and Karthik Narasimhan.
\newblock {Tree of Thoughts: Deliberate Problem Solving with Large Language Models}.
\newblock In \emph{Advances in Neural Information Processing Systems (NeurIPS)}, 2023.

\bibitem[Yin and Liu(2025)]{yintrim}
Zeyuan Yin and Xiaoming Liu.
\newblock {TRIM: Scalable 3D Gaussian Diffusion Inference with Temporal and Spatial Trimming}.
\newblock In \emph{Advances in Neural Information Processing Systems (NeurIPS)}, 2025.

\bibitem[Yu et~al.(2025)Yu, Song, Sun, Yu, Verma, Roy, Negi, Li, and Campbell]{yu2025rethinking}
Qingtao Yu, Changlin Song, Minghao Sun, Zhengyang Yu, Vinay~Kumar Verma, Soumya Roy, Sumit Negi, Hongdong Li, and Dylan Campbell.
\newblock Rethinking test time scaling for flow-matching generative models.
\newblock \emph{arXiv preprint arXiv:2511.22242}, 2025.

\bibitem[Zhang et~al.(2025{\natexlab{a}})Zhang, Gao, Xu, and Wu]{zhang2025reasoning}
Mohan Zhang, Jiaxuan Gao, Shusheng Xu, and Yi~Wu.
\newblock {Reasoning Is Not a Race: When Stopping Early Beats Going Deeper}.
\newblock In \emph{Advances in Neural Information Processing Systems (NeurIPS)}, 2025{\natexlab{a}}.

\bibitem[Zhang et~al.(2026)Zhang, Xu, Zhao, Wang, Feng, He, and Chua]{zhang2025reinforced}
Yang Zhang, Wenxin Xu, Xiaoyan Zhao, Wenjie Wang, Fuli Feng, Xiangnan He, and Tat-Seng Chua.
\newblock {Reinforced Latent Reasoning for LLM-Based Recommendation}.
\newblock In \emph{International Conference on Learning Representations (ICLR)}, 2026.

\bibitem[Zhang et~al.(2025{\natexlab{b}})Zhang, Zheng, Wu, Zhang, Lin, Yu, Liu, Zhou, and Lin]{zhang2025lessons}
Zhenru Zhang, Chujie Zheng, Yangzhen Wu, Beichen Zhang, Runji Lin, Bowen Yu, Dayiheng Liu, Jingren Zhou, and Junyang Lin.
\newblock {The Lessons of Developing Process Reward Models in Mathematical Reasoning}.
\newblock In \emph{Findings of the Association for Computational Linguistics}, 2025{\natexlab{b}}.

\bibitem[Zhao et~al.(2025)Zhao, Awasthi, and Gollapudi]{zhaosample}
Eric Zhao, Pranjal Awasthi, and Sreenivas Gollapudi.
\newblock {Sample, Scrutinize and Scale: Effective Inference-Time Search by Scaling Verification}.
\newblock In \emph{International Conference on Machine Learning (ICML)}, 2025.

\bibitem[Zhao et~al.(2026{\natexlab{a}})Zhao, Liu, Zhang, Zhou, Gao, Li, Lyu, Qian, Qi, Li, et~al.]{zhao2026genprm}
Jian Zhao, Runze Liu, Kaiyan Zhang, Zhimu Zhou, Junqi Gao, Dong Li, Jiafei Lyu, Zhouyi Qian, Biqing Qi, Xiu Li, et~al.
\newblock {GenPRM: Scaling Test-Time Compute of Process Reward Models via Generative Reasoning}.
\newblock In \emph{Association for the Advancement of Artificial Intelligence (AAAI)}, 2026{\natexlab{a}}.

\bibitem[Zhao et~al.(2026{\natexlab{b}})Zhao, Liu, Cao, Gong, Zhang, Song, Deng, and Patras]{zhao2026latsearch}
Zengqun Zhao, Ziquan Liu, Yu~Cao, Shaogang Gong, Zhensong Zhang, Jifei Song, Jiankang Deng, and Ioannis Patras.
\newblock {LatSearch: Latent Reward-Guided Search for Faster Inference-Time Scaling in Video Diffusion}.
\newblock In \emph{European Conference on Computer Vision (ECCV)}, 2026{\natexlab{b}}.

\bibitem[Zhou et~al.(2025)Zhou, Shao, Bai, Zhang, Xu, Han, and Xie]{zhou2025goldennoise}
Zikai Zhou, Shitong Shao, Lichen Bai, Shufei Zhang, Zhiqiang Xu, Bo~Han, and Zeke Xie.
\newblock {Golden Noise for Diffusion Models: A Learning Framework}.
\newblock In \emph{International Conference on Computer Vision (ICCV)}, 2025.

\bibitem[Zou et~al.(2025)Zou, Yang, Gu, Qiu, Shen, He, and Wang]{zoureasonfluxPRM}
Jiaru Zou, Ling Yang, Jingwen Gu, Jiahao Qiu, Ke~Shen, Jingrui He, and Mengdi Wang.
\newblock {ReasonFlux-PRM: Trajectory-Aware PRMs for Long Chain-of-Thought Reasoning in LLMs}.
\newblock In \emph{Advances in Neural Information Processing Systems (NeurIPS)}, 2025.

\end{thebibliography}

\clearpage
\appendix
\maketitlesupplementary

We present additional quantitative (\cref{app:quantitative}) and qualitative results (\cref{app:qualitative}).
Next, we elaborate the dataset creation process used to train the improved Fortuna verifier in \cref{app:dataset_details}.
We discuss training and implementation details in \cref{app:train_details} and end with highlighting a limitation \cref{app:limitations}.

\startcontents[appendixtoc]

\titlecontents{section}
[1.5em]
{\small\bfseries\vspace{0.2ex}}
{\contentslabel{1.8em}}
{}
{\titlerule*[0.5pc]{.}\contentspage}

\titlecontents{subsection}
[4.5em]
{\small}
{\contentslabel{3em}}
{}
{\titlerule*[0.5pc]{.}\contentspage}

\vspace{0.5cm}
{
\setlength{\parskip}{0pt}
\hypersetup{pdfborder={0 0 0}}
\printcontents[appendixtoc]{}{1}[2]{}
}
\vspace{1cm}

\section{Quantitative Results}
\label{app:quantitative}

\begin{table*}[t]
\centering
\small

\caption{Comparison of inference efficiency and accuracy for different ITS strategies on GenEval~\cite{ghosh2023geneval} with \textbf{Stable Diffusion 3}~\cite{esser2024scaling} backbone.
We report average denoising, VAE and total latency alongside Number of Function Evaluation (NFE) and accuracy on GenEval~\cite{ghosh2023geneval}.
\textbf{Our strategies maintain high accuracy}—reaching within 0.8\% (Parallel, Row 3) and 4.4\% (Serial, Row 9) of the full 28-step SD3-M baseline—while providing significant speedups, including a 87.9\% reduction in NFE (Row 9).}

\label{tab:supp_sd3_strategies}

\begin{tabular}{l cc ccc ccc c}
\toprule

&
               &
               &
\multicolumn{3}{|c|}{Average Time (s)}    &
\multicolumn{3}{c|}{GenEval}    &
Avg.

\\

\#           &
Step            &
NFE     &
\multicolumn{1}{|c}{Denoising}   &
VAE         &
\multicolumn{1}{c|}{Total}   &
Spatial          &
Colors         &
\multicolumn{1}{c|}{Counting}          &
Acc
\\

\midrule
\rowcolor[gray]{.95}
\multicolumn{10}{c}{\footnotesize  ITS+\verifiername}
\\

1           &
28                           &
1120                        &
281                        &
9.73                        &
292                        &
85.0                        &
97.0                        &
91.2                         &
91.1
\\

\midrule
\rowcolor[gray]{.95}
\multicolumn{10}{c}{\footnotesize \methodname{} Parallel Strategy (Max at Step)}
\\

2       &
9                       &
379                     &
105                     &
0.24                    &
106                     &
83.0                    &
94.0                    &
86.2                    &
87.7
\\

3       &
12                       &
496                     &
134                     &
0.24                    &
135                     &
85.0                    &
96.0                    &
90.0                     &
90.3
\\

4       &
18                      &
730                     &
193                     &
0.24                    &
194                     &
86.0                    &
96.0                    &
90.0                     &
90.7
\\

\midrule
\rowcolor[gray]{.95}
\multicolumn{10}{c}{\footnotesize \methodname{} Serial Strategy (Thresholding at Step)}
\\

5       &
9 \tiny{($>$5.0)} &
74.6                    &
18.8                    &
0.24                    &
19.2                    &
77.0                    &
91.0                    &
66.2                    &
78.1
\\

6                       &
9 \tiny{($>$7.5)} &
115                    &
29.0                    &
0.24                    &
29.5                    &
81.0                    &
94.0                    &
81.2                    &
85.4
\\

7                       &
9 \tiny{($>$10)}  &
226                     &
56.8                     &
0.24                    &
57.6                     &
83.0                    &
95.0                    &
82.5                     &
86.8
\\

\midrule

8       &
12 \tiny{($>$5.0)} &
88.2                    &
22.3                    &
0.24                    &
22.7                    &
78.0                    &
93.0                    &
70.0                    &
80.3
\\

9                       &
12 \tiny{($>$7.5)} &
136                    &
34.3                    &
0.24                    &
34.8                    &
85.0                    &
94.0                    &
81.2                    &
86.7
\\

10                      &
12 \tiny{($>$10)}  &
289                     &
72.7                     &
0.24                    &
73.4                     &
85.0                    &
96.0                    &
88.7                     &
89.9
\\

\midrule

11       &
18 \tiny{($>$5.0)} &
109                    &
27.8                    &
0.24                    &
28.2                    &
82.0                    &
94.0                    &
68.7                    &
81.6
\\

12                      &
18 \tiny{($>$7.5)} &
187                     &
47.3                     &
0.24                    &
47.8                     &
85.0                    &
95.0                    &
82.5                    &
87.5
\\

13                      &
18 \tiny{($>$10)} &
406                     &
102                     &
0.24                    &
103                     &
86.0                    &
96.0                    &
90.0                     &
90.7
\\

\bottomrule

\end{tabular}
\end{table*}

\subsection{Results on Stable Diffusion 3}
In addition to FLUX.1-dev used in the main paper, we evaluate our approach on a Stable Diffusion 3 (SD3)~\cite{esser2024scaling} backbone to assess the generality of the proposed method across diffusion architectures.
We report results for both the parallel and serial strategies (with varying thresholds) in \cref{tab:supp_sd3_strategies} and observe similar quantitative trends compared to Table 4 in the main paper.

In particular, our intermediate latent-state strategies maintain accuracy comparable to standard ITS while substantially reducing inference cost.
We additionally observe similar accuracy-efficiency trade-offs across gating steps and threshold configurations, indicating the effectiveness of early verification and selection is not specific to a particular backbone or scheduler design.

\begin{table*}[t]
\centering
\small
\setlength{\tabcolsep}{3pt}
\renewcommand{\arraystretch}{1.25}

\newcommand{\scorepair}[2]{#1\,/\,\textcolor{BrickRed}{#2}}

\caption{Accuracy for ITS over 40 candidates across different verifiers on
GenEval~\cite{ghosh2023geneval} and
DrawBench~\cite{saharia2022drawbench} using \textbf{Gemini 3.1 Pro and GPT-6.2 Sol as evaluators}. Each entry reports Gemini 3.1 Pro / GPT-6.2 Sol, with the latter shown in \textcolor{BrickRed}{red}. FV achieves 87.2\% accuracy with GPT-6.2 Sol, compared to 86.4\% with Gemini 3.1 Pro, maintaining substantial gains over baseline verifiers. Fortuna-P@8 and Fortuna-S@8 are within 0.2\% and 1.7\% of FV on fully denoised images under GPT-6.2 Sol, supporting the effectiveness of our early latent verification.
}
\label{tab:gpt62_summary}

\begin{tabular*}{\textwidth}{
@{\extracolsep{\fill}}
ll ccc cc c
@{}
}
\toprule

& &
\multicolumn{3}{c}{GenEval} &
\multicolumn{2}{c}{DrawBench} &
\multirow{2}{*}{
\begin{tabular}[c]{@{}c@{}}
Avg.\\ Acc.
\end{tabular}
}
\\

\# & &
Spatial &
Colors &
Counting &
Spatial &
Counting &
\\

\midrule

1 &
FLUX (No ITS) &
\scorepair{37.3}{39.9} &
\scorepair{75.7}{79.4} &
\scorepair{85.3}{85.6} &
\scorepair{46.4}{49.0} &
\scorepair{39.2}{38.9} &
\scorepair{56.8}{58.6}
\\

\midrule
\rowcolor[gray]{.95}
\multicolumn{8}{c}{ITS with Human Preference Verifiers}
\\

2 &
ImageReward &
\scorepair{50.0}{48.0} &
\scorepair{88.0}{90.0} &
\scorepair{93.7}{93.7} &
\scorepair{55.0}{60.0} &
\scorepair{42.1}{42.1} &
\scorepair{65.8}{66.8}
\\

3 &
PickScore &
\scorepair{49.0}{46.0} &
\scorepair{77.0}{82.0} &
\scorepair{98.7}{97.5} &
\scorepair{45.0}{45.0} &
\scorepair{52.6}{52.6} &
\scorepair{64.5}{64.6}
\\

4 &
HPSv2 &
\scorepair{46.0}{45.0} &
\scorepair{84.0}{85.0} &
\scorepair{100}{98.7} &
\scorepair{50.0}{50.0} &
\scorepair{52.6}{52.6} &
\scorepair{66.5}{66.3}
\\

5 &
HPSv3++ (8.8B) &
\scorepair{66.0}{63.0} &
\scorepair{89.0}{93.0} &
\scorepair{100}{100} &
\scorepair{85.0}{90.0} &
\scorepair{57.9}{57.9} &
\scorepair{79.6}{80.8}
\\

\midrule
\rowcolor[gray]{.95}
\multicolumn{8}{c}{ITS with General Purpose Verifiers}
\\

6 &
CLIP-L/14 &
\scorepair{45.0}{43.0} &
\scorepair{86.0}{85.0} &
\scorepair{92.5}{92.5} &
\scorepair{50.0}{45.0} &
\scorepair{52.6}{52.6} &
\scorepair{65.2}{63.6}
\\

7 &
Qwen3-VL-8B &
\scorepair{66.0}{62.0} &
\scorepair{87.0}{93.0} &
\scorepair{98.7}{98.7} &
\scorepair{80.0}{80.0} &
\scorepair{57.9}{57.9} &
\scorepair{77.9}{78.3}
\\

\midrule
\rowcolor{blue!7}
\multicolumn{8}{c}{
ITS with proposed \verifiername{} on final image
}
\\

8 &
\verifiername{} &
\scorepair{77.0}{72.0} &
\scorepair{91.0}{95.0} &
\scorepair{100}{100} &
\scorepair{85.0}{90.0} &
\scorepair{78.9}{78.9} &
\scorepair{86.4}{87.2}
\\

\midrule
\rowcolor{green!10}
\multicolumn{8}{c}{
ITS in the latent-space with \methodname{} parallel and serial strategies
}
\\

9 &
\methodP@8 &
\scorepair{74.0}{71.0} &
\scorepair{90.0}{95.0} &
\scorepair{100}{100} &
\scorepair{80.0}{90.0} &
\scorepair{78.9}{78.9} &
\scorepair{84.6}{87.0}
\\

10 &
\methodS@8 &
\scorepair{73.0}{70.0} &
\scorepair{90.0}{94.0} &
\scorepair{100}{100} &
\scorepair{80.0}{90.0} &
\scorepair{73.7}{73.7} &
\scorepair{83.3}{85.5}
\\

\midrule
\rowcolor[gray]{.95}

11 &
Oracle &
\scorepair{85.0}{78.0} &
\scorepair{96.0}{98.0} &
\scorepair{100}{100} &
\scorepair{95.0}{95.0} &
\scorepair{84.2}{84.2} &
\scorepair{92.0}{91.0}
\\

\bottomrule
\end{tabular*}

\vspace{-3mm}
\end{table*}

\subsection{Using GPT-6.2 Sol as Evaluator}
We use Gemini 3.1 Pro for benchmark evaluation and Gemini 2.5 Pro for synthetic dataset filtering.
Although these belong to different generations, they share the same model family.
To eliminate potential evaluation bias, we additionally report results using GPT-6.2 Sol as evaluator.
\cref{tab:gpt62_summary} shows that the main trends remain consistent across both evaluators.
With GPT-6.2 Sol, ITS+FV achieves an average accuracy of 87.2\%, compared to 86.4\% with Gemini.
It outperforms the best performing baseline, HPSv3++ by +6.4\%, and Qwen3-VL-8B by +8.9\%, similar to the gains of +6.8\% and +8.5\% with Gemini.
Further, our latent-space strategies perform even closer to FV on fully denoised images.
Fortuna-P@8 achieves 87.0\%, reducing the gap to ITS+FV from 1.8\% to just 0.2\%. Fortuna-S@8 achieves 85.5\%, reducing this gap from 3.1\% to 1.7\%.
Both remain substantially better than the strongest baseline.
Thus, evaluation with a different model family confirms both the effectiveness of our verifier and the ability of early latent verification to maintain high accuracy at substantially lower inference cost.

\begin{figure}[t]
\centering
\includegraphics[width=\columnwidth]{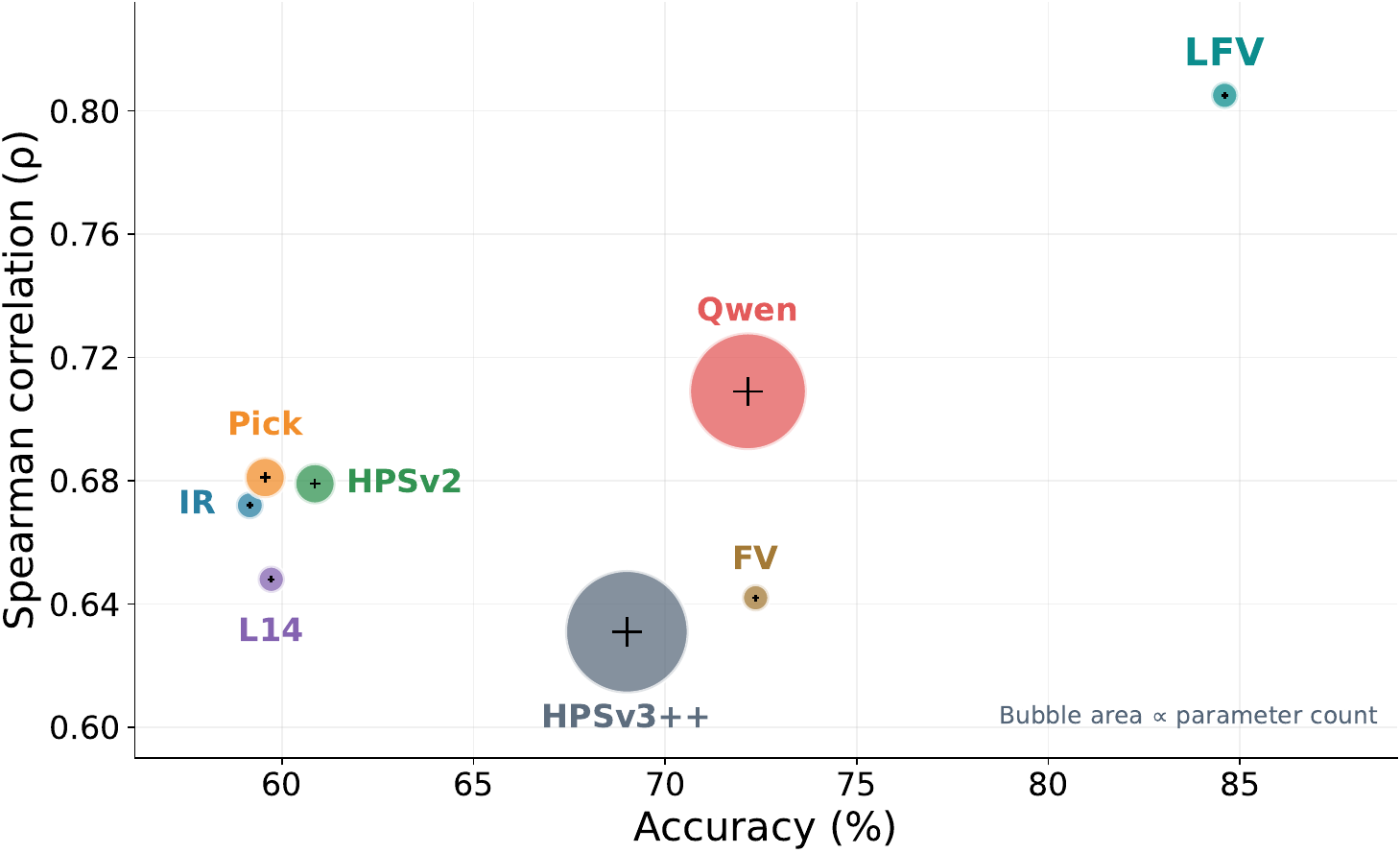}
\caption{Comparison between verifiers with matched number of function evaluations (NFE) on GenEval~\cite{ghosh2023geneval} and DrawBench~\cite{saharia2022drawbench}.
We plot accuracy (x-axis) and Spearman rank correlation (y-axis).
Bubble area represents parameter count.
\textit{All verifiers score clean image estimates at step 8, while Latent FV (LFV) scores the estimates directly in latent space.}
\textbf{LFV achieves both the highest accuracy and strongest rank correlation, showing the benefit of latent adaptation for early candidate selection.}
Baselines include ImageReward (IR), PickScore (Pick), HPSv2, HPSv3++, CLIP-L/14 (L14), Qwen3-VL-8B (Qwen), and Fortuna Verifier (FV) in the pixel-space.}
\label{fig:supp_matchednfe}
\end{figure}

\subsection{Matched NFE Baselines}
We compare latent Fortuna Verifier (FV) with pixel-space verifiers under the same number of function evaluations (NFE) budget.
For each verifier, we provide the clean image estimate at step 8 as input and perform ITS, scoring 40 candidates. 
\cref{fig:supp_matchednfe} reports accuracy and Spearman rank correlation on GenEval~\cite{ghosh2023geneval} and DrawBench~\cite{saharia2022drawbench}.
All baseline verifiers show a drop in accuracy compared to scoring the full denoised final image.
In particular, HPSv3++ drops from 79.6\% to 69.0\%, while Qwen3-VL-8B drops from 77.9\% to 72.2\%.
They also show weaker rank correlation (0.631 and 0.709 respectively), indicating less reliable candidate ordering at this early step.
To separate the benefit of latent adaptation from early candidate evaluation, we also provide clean image estimates at this early step to pixel-space FV.
FV's accuracy too drops from 86.4\% on final images to 72.4\%, with a rank correlation of only 0.642.
In contrast, our \textbf{latent FV (LFV)} used in serial/parallel strategies at step 8 achieves an accuracy of 84.6\% and a stronger rank correlation of 0.805, improving accuracy over FV on decoded estimates by 12.2\% and rank correlation by +0.163.
This is only 1.8\% below FV on fully denoised images.
These results support the effectiveness of our latent adaptation in preserving candidate rankings and enabling reliable selection at early denoising steps.

\begin{table}[t]
\centering
\caption{\textbf{Accuracy (\%) on SugarCrepe}~\cite{hsieh2023sugarcrepe} across seven compositional tasks. We compare base CLIP-L/14 with Fortuna Verifier (FV) after preference training. \textbf{FV maintains comparable average accuracy, showing generalization beyond the specific prompt types} used as part of the training process.}
\label{tab:supp_sugar_crepe}

\begingroup
\footnotesize
\setlength{\tabcolsep}{1pt}

\begin{tabular*}{\columnwidth}{@{\extracolsep{\fill}}lcccccccc@{}}
\toprule
SugarCrepe &
\multicolumn{3}{c}{Replace} &
\multicolumn{2}{c}{Swap} &
\multicolumn{2}{c}{Add} &
Average \\
\cmidrule(lr){2-4}
\cmidrule(lr){5-6}
\cmidrule(lr){7-8}
\cmidrule(l){9-9}

Model & Obj. & Attr. & Rel. &
Obj. & Attr. & Obj. & Attr. & Acc. \\
\midrule

CLIP &
\underline{94.07} &
\underline{79.06} &
65.22 & 61.22 & 62.01 &
78.42 & 71.39 & 73.06 \\[2pt]

FV &
87.23 & 74.87 &
\underline{70.20} &
\underline{62.04} &
\underline{62.16} &
\underline{79.10} &
\underline{79.77} &
\textbf{73.62} \\

\bottomrule
\end{tabular*}
\endgroup
\end{table}

\subsection{Fortuna Verifier Generalizes Beyond Training Tasks}
We evaluate FV on SugarCrepe~\cite{hsieh2023sugarcrepe} to examine generalization beyond the spatial, color, and counting prompts used for preference training.
We report results across all seven tasks: replacing objects, attributes, or relations, and swapping or adding objects or attributes.
These tasks differ from the spatial, color, and counting tasks used to train our verifier.
As shown in~\cref{tab:supp_sugar_crepe}, FV maintains comparable average accuracy to CLIP-L/14 (73.62\% vs. 73.06\%).
FV shows large gains on two tasks of replacing relations (65.22\% to 70.20\%) and adding attributes (71.39\% to 79.77\%), while accuracy decreases on replacing objects and attributes.
These results confirm that our preference training \textit{does not degrade} overall performance on tasks beyond those used for training.

\begin{table}[h!]
\centering
\small
\caption{Accuracy for ITS over 40 candidates on \textbf{100 challenging prompts combining spatial relations, colors, and counting}. Despite being trained on these categories individually, FV achieves 63\% accuracy compared to 56\% with HPSv3++ and 9\% with CLIP-L/14, showing its ability to select correct images for these challenging combined prompts not seen during training.
}
\label{tab:supp_combined_comp}
\begin{tabular}{lccc}
\toprule
Prompts (40 seeds) & CLIP L/14 & HPSv3++ & FV \\
\midrule
100 prompts (ITS Acc.) & 9\% & 56\% & 63\% \\
\bottomrule
\end{tabular}%
\vspace{-5pt}
\end{table}

\subsection{Combined Compositional Prompts}
We further evaluate FV on challenging combined compositional prompts that require understanding spatial relations, color attribution, and counting simultaneously.
We create 100 such prompts, \eg~\textit{``Two brown dogs on the right of two green apples''}, and perform ITS over 40 seeds per prompt using CLIP-L/14, HPSv3++ and FV as verifiers.
As shown in~\cref{tab:supp_combined_comp}, base CLIP-L/14 achieves a poor 9\% accuracy, indicating difficulty in selecting candidates that satisfy all constraints. 
HPSv3++ achieves a substantially higher accuracy of 56\%, but uses a much larger verifier. Despite never being trained on these combined prompts, our lightweight FV further improves accuracy to 63\%, outperforming HPSv3++ by +7\%.
This hints at an emergent property of complex compositional reasoning for Fortuna Verifier, where training on individual categories enables verification of their combinations.
Additionally, \cref{fig:supp_qualitative_comb_results} shows qualitative examples for these challenging combined compositional prompts.

\section{Qualitative Results}
\label{app:qualitative}

\begin{figure*}[t]
\centering

\setlength{\tabcolsep}{1pt}

\begin{tabular}{c c c c c}

&
Step 5  &
Step 8  &
Step 14 &
Final Decoded Image \\[0.3em]

\raisebox{0.5cm}[\height][\depth]{\rotatebox{90}{Mapper Stage 1}}
&
\includegraphics[width=0.175\textwidth]{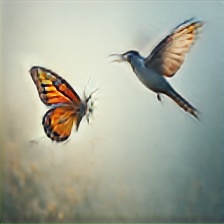}
&
\includegraphics[width=0.175\textwidth]{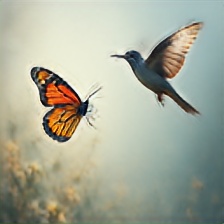}
&
\includegraphics[width=0.175\textwidth]{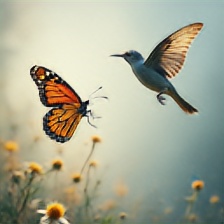}
&
\multirow{2}{*}{
\begin{minipage}[c]{0.175\textwidth}
\centering
\vspace{-15mm}
\includegraphics[width=\linewidth]{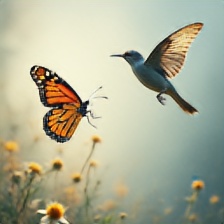}

{\small A butterfly on the left of a bird}
\end{minipage}
}
\\

\raisebox{0.5cm}[\height][\depth]{\rotatebox{90}{Mapper Stage 2}}
&
\includegraphics[width=0.175\textwidth]{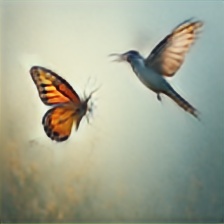}
&
\includegraphics[width=0.175\textwidth]{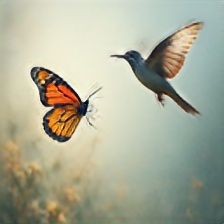}
&
\includegraphics[width=0.175\textwidth]{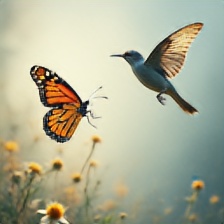}
&
\\

\midrule

\raisebox{0.5cm}[\height][\depth]{\rotatebox{90}{Mapper Stage 1}}
&
\includegraphics[width=0.175\textwidth]{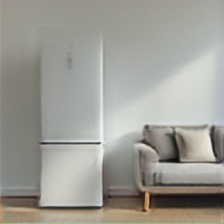}
&
\includegraphics[width=0.175\textwidth]{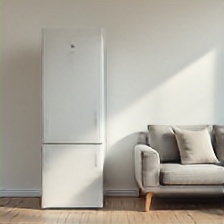}
&
\includegraphics[width=0.175\textwidth]{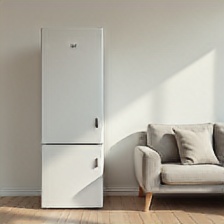}
&
\multirow{2}{*}{
\begin{minipage}[c]{0.175\textwidth}
\centering
\vspace{-15mm}
\includegraphics[width=\linewidth]{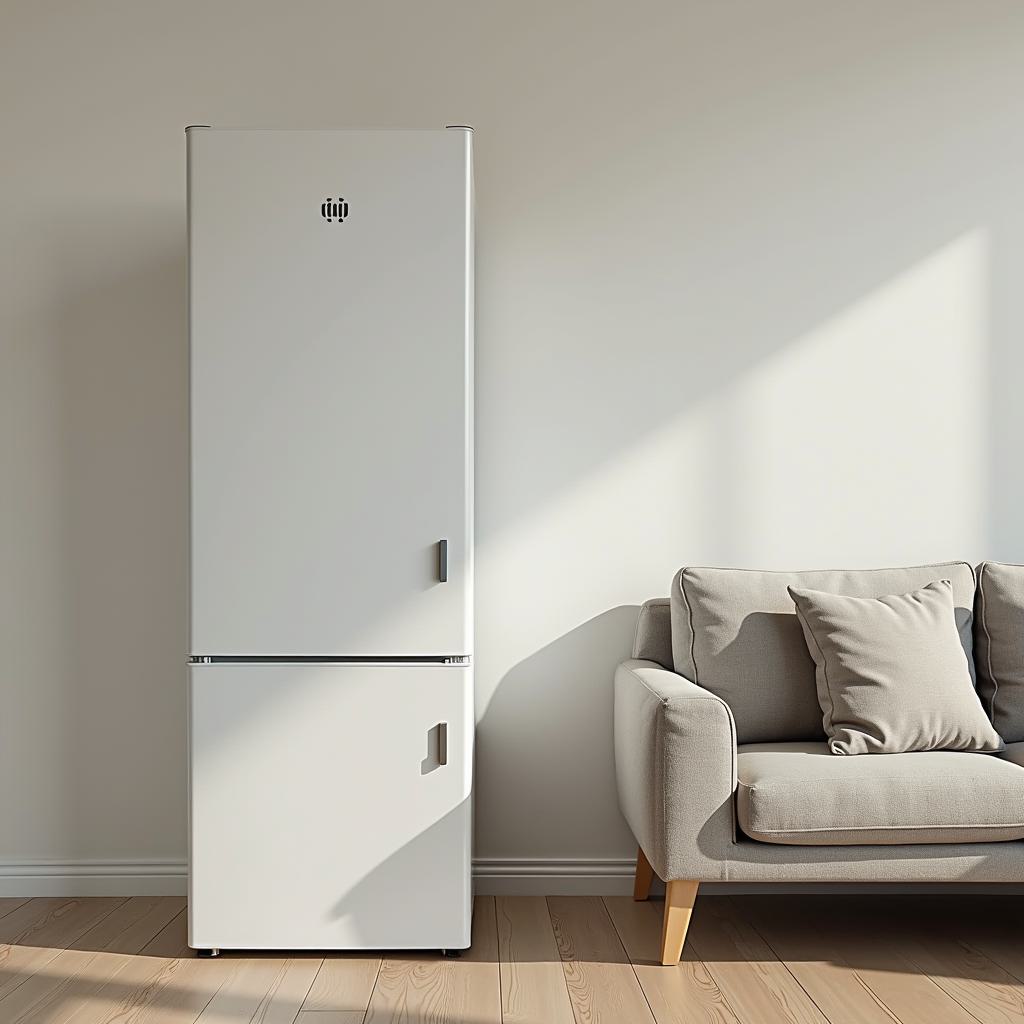}

{\small A sofa on the right of a refrigrator}
\end{minipage}
}
\\

\raisebox{0.5cm}[\height][\depth]{\rotatebox{90}{Mapper Stage 2}}
&
\includegraphics[width=0.175\textwidth]{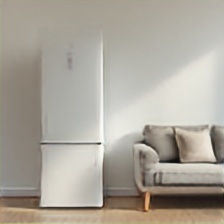}
&
\includegraphics[width=0.175\textwidth]{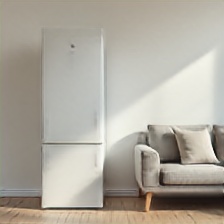}
&
\includegraphics[width=0.175\textwidth]{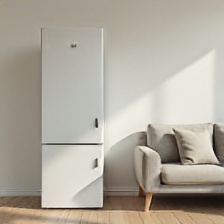}
&
\\

\end{tabular}
\vspace{-3mm}
\caption{Qualitative comparison across different mapper stages and gating configurations.
\textbf{High-level structures and coarse details are visible as early as Step 5, while the image quality progressively improves at higher steps}.
Stage 2 further refines the high-level details and sharpness of the mapper outputs compared to Stage 1.}
\label{fig:mapper_vae_comparison}
\vspace{-3mm}
\end{figure*}

\subsection{Visualization of Mapper Outputs}
The \textit{mapper} $M_{\phi}$ projects the clean latent estimate $\hat{z}_{0}$ into an image-like representation. In~\cref{fig:mapper_vae_comparison}, we visualize these projections for latent estimates obtained at steps 5, 8, and 14, and compare them with the final decoded image.
We observe that high-level structure and coarse visual details are already visible at step 5, while image quality (finer details) progressively improves at later steps.
Stage 2 further produces sharper reconstructions with more refined details. 
These visualizations provide intuitive evidence for how and why Fortuna Verifier works in the latent space.

\begin{figure*}[t]
\footnotesize
\tabcolsep=0.01cm

\begin{tabular}{
p{0.11\textwidth} p{0.07\textwidth} @{\hspace{2.5mm}}
p{0.11\textwidth} p{0.07\textwidth} @{\hspace{2.5mm}}
p{0.11\textwidth} p{0.07\textwidth} @{\hspace{2.5mm}}
>{\columncolor{blue!10}[4pt][4pt]}p{0.11\textwidth} 
@{\hskip 0pt} 
>{\columncolor{blue!10}[4pt][3mm]}p{0.07\textwidth} 
@{\hspace{2.5mm}}
>{\columncolor{green!10}[4pt][4pt]}p{0.11\textwidth} 
@{\hskip 0pt} 
>{\columncolor{green!10}[4pt][8pt]}p{0.07\textwidth}
}

\rowcolor{gray!10}[0pt][8pt]
\multicolumn{10}{c}{\normalsize \textbf{Colors}: A purple computer keyboard and a red chair} \\

\includegraphics[width=\linewidth]{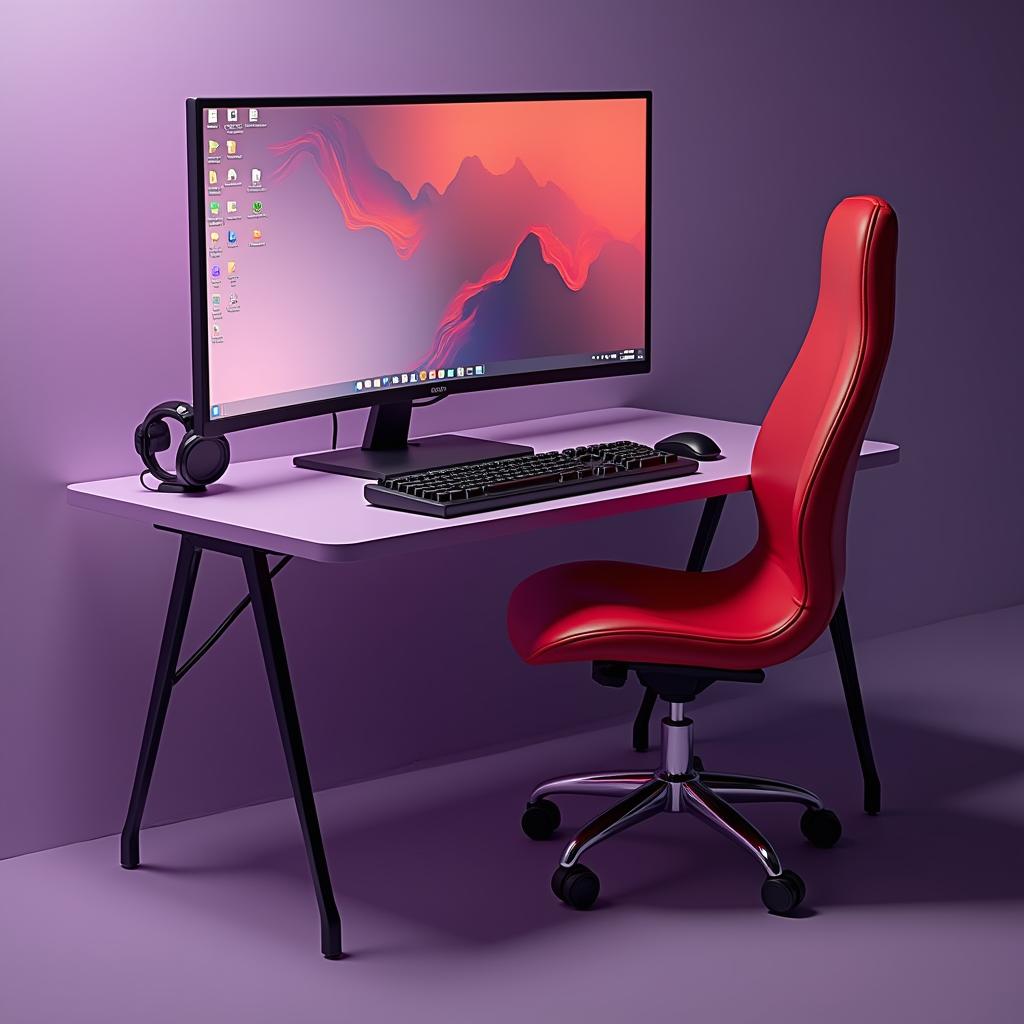} &
\shortstack{\textcolor{gray}{\verifiernameshort: }\textcolor[RGB]{31,119,180}{1.69} \\\\ \textcolor{gray}{IR: }\textcolor[RGB]{255,127,14}{-0.19} \\\\ \textcolor{gray}{PS: }\textcolor[RGB]{214,39,40}{25.9} \\\\ \textcolor{gray}{HP: }\textcolor[RGB]{44,160,44}{0.34}} &
\includegraphics[width=\linewidth]{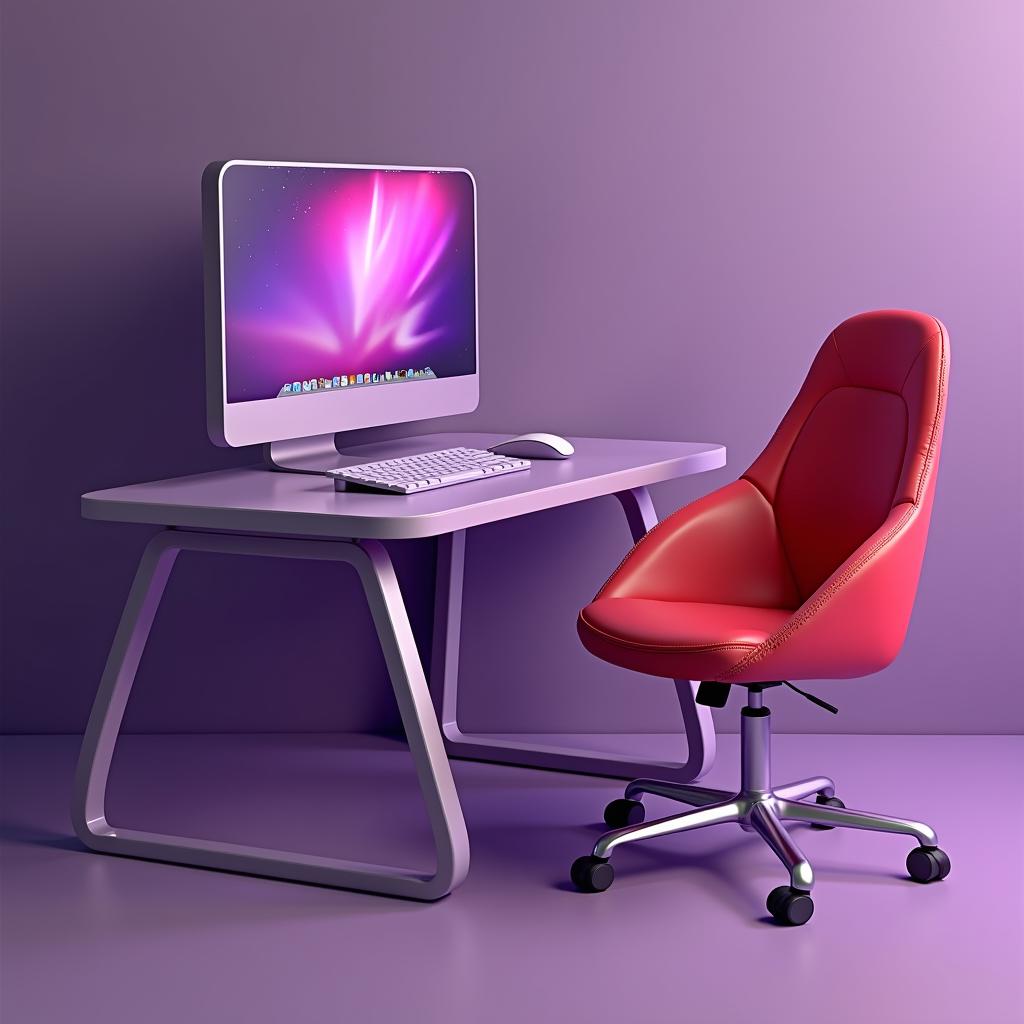} &
\shortstack{\textcolor{gray}{\verifiernameshort: }\textcolor[RGB]{31,119,180}{2.49} \\\\ \textcolor{gray}{IR: }\textcolor[RGB]{255,127,14}{0.13} \\\\ \textcolor{gray}{PS: }\textcolor[RGB]{214,39,40}{26.1} \\\\ \textcolor{gray}{HP: }\textcolor[RGB]{44,160,44}{0.34}} &
\includegraphics[width=\linewidth]{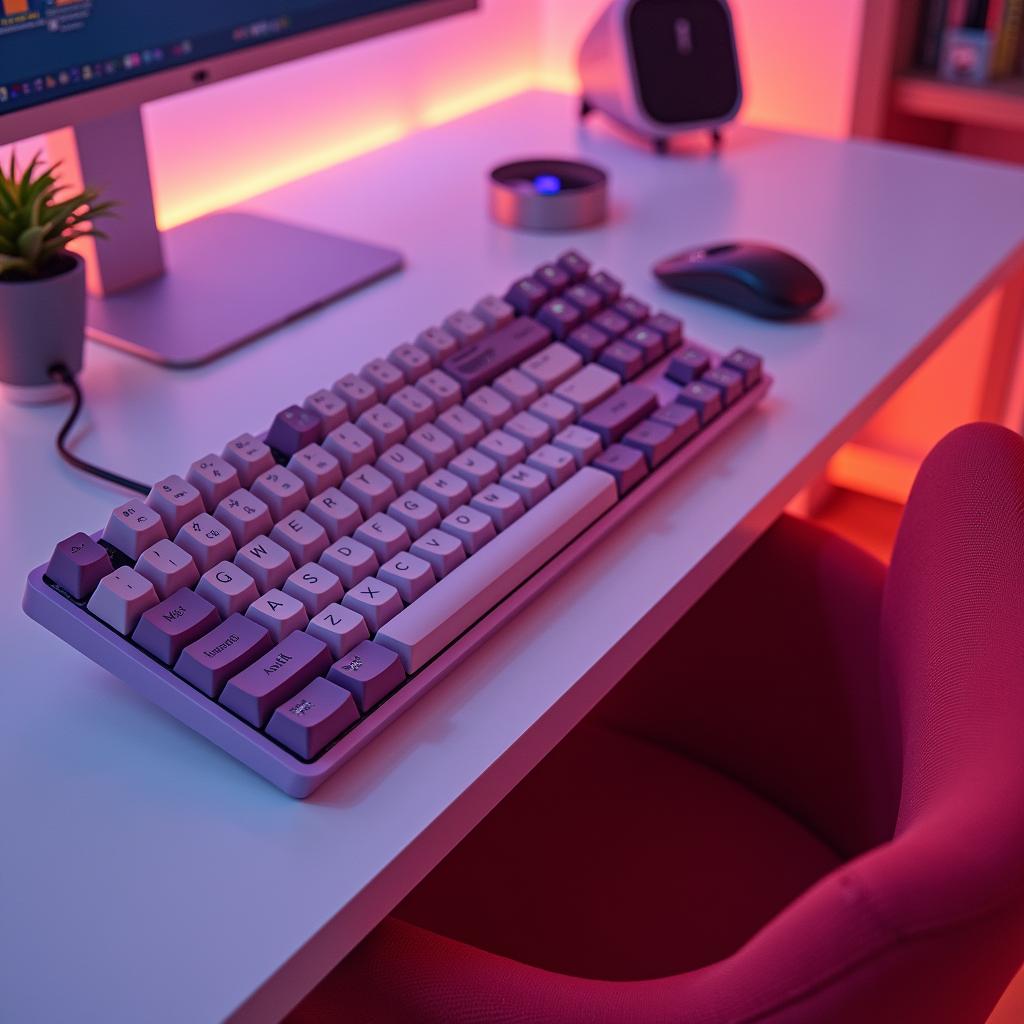} &
\shortstack{\textcolor{gray}{\verifiernameshort: }\textcolor[RGB]{31,119,180}{6.61} \\\\ \textcolor{gray}{IR: }\textcolor[RGB]{255,127,14}{1.73} \\\\ \textcolor{gray}{PS: }\textcolor[RGB]{214,39,40}{25.1} \\\\ \textcolor{gray}{HP: }\textcolor[RGB]{44,160,44}{0.32}} &
\includegraphics[width=\linewidth]{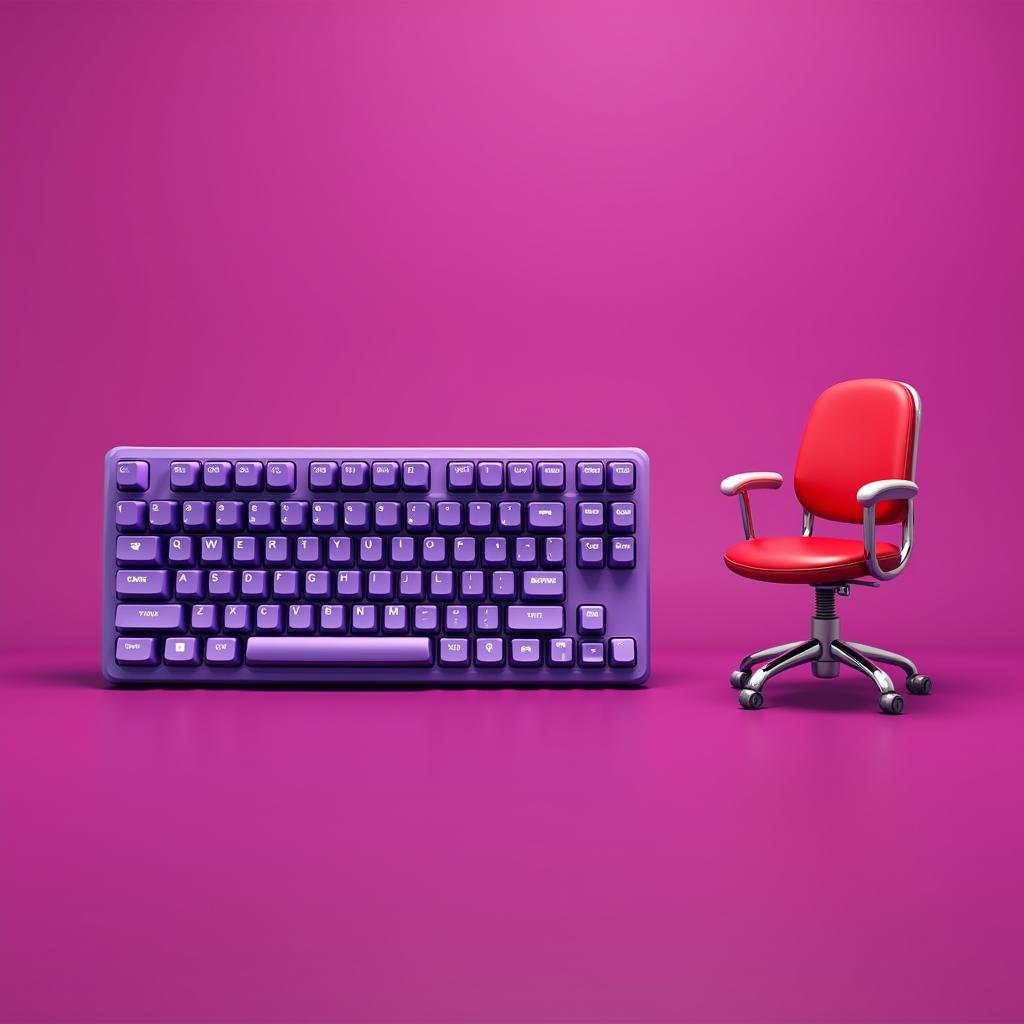} &
\shortstack{\textcolor{gray}{\verifiernameshort: }\textcolor[RGB]{31,119,180}{8.46} \\\\ \textcolor{gray}{IR: }\textcolor[RGB]{255,127,14}{1.39} \\\\ \textcolor{gray}{PS: }\textcolor[RGB]{214,39,40}{25.6} \\\\ \textcolor{gray}{HP: }\textcolor[RGB]{44,160,44}{0.32}} &
\includegraphics[width=\linewidth]{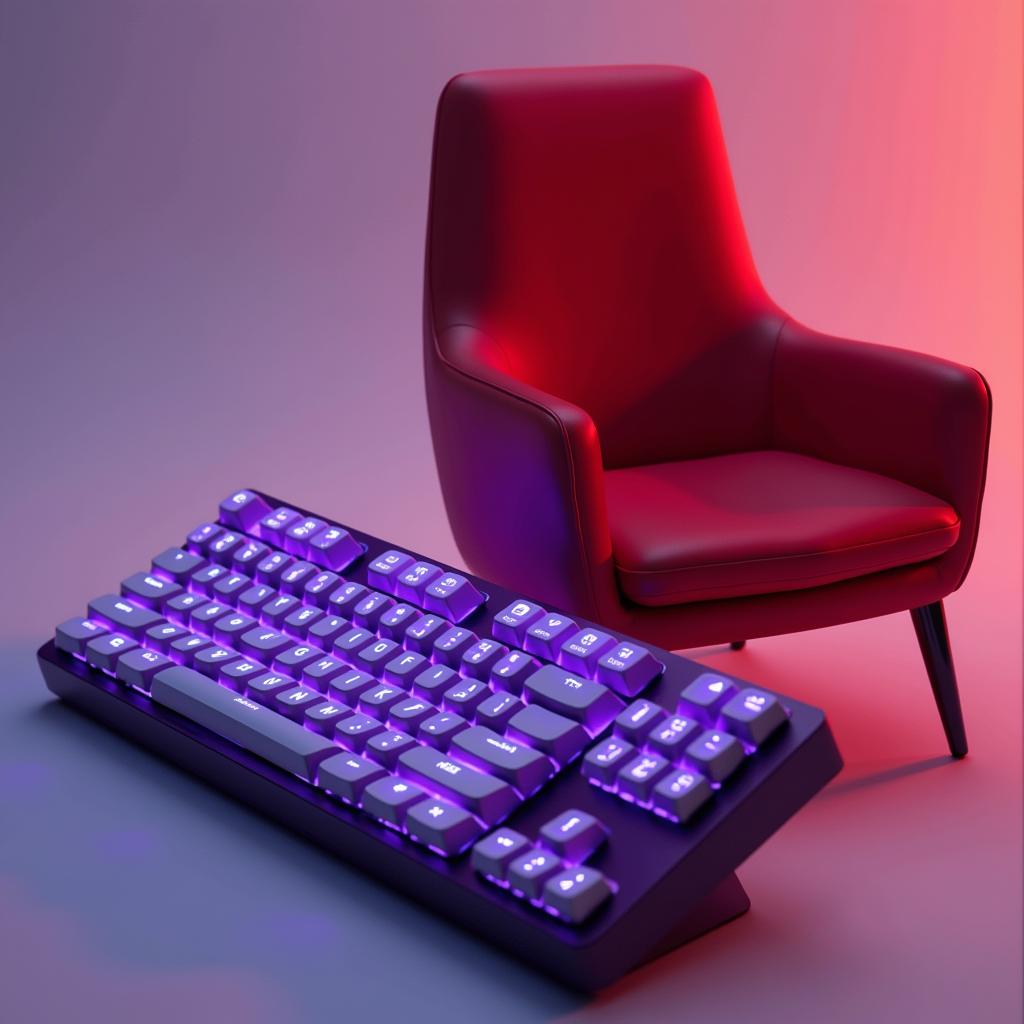} &
\shortstack{\textcolor{gray}{\verifiernameshort: }\textcolor[RGB]{31,119,180}{8.90} \\\\ \textcolor{gray}{IR: }\textcolor[RGB]{255,127,14}{1.54} \\\\ \textcolor{gray}{PS: }\textcolor[RGB]{214,39,40}{24.5} \\\\ \textcolor{gray}{HP: }\textcolor[RGB]{44,160,44}{0.31}} \\ [6pt]

\rowcolor{gray!10}[0pt][8pt]
\multicolumn{10}{c}{\normalsize \textbf{Colors}: An orange giraffe and a white baseball glove} \\

\includegraphics[width=\linewidth]{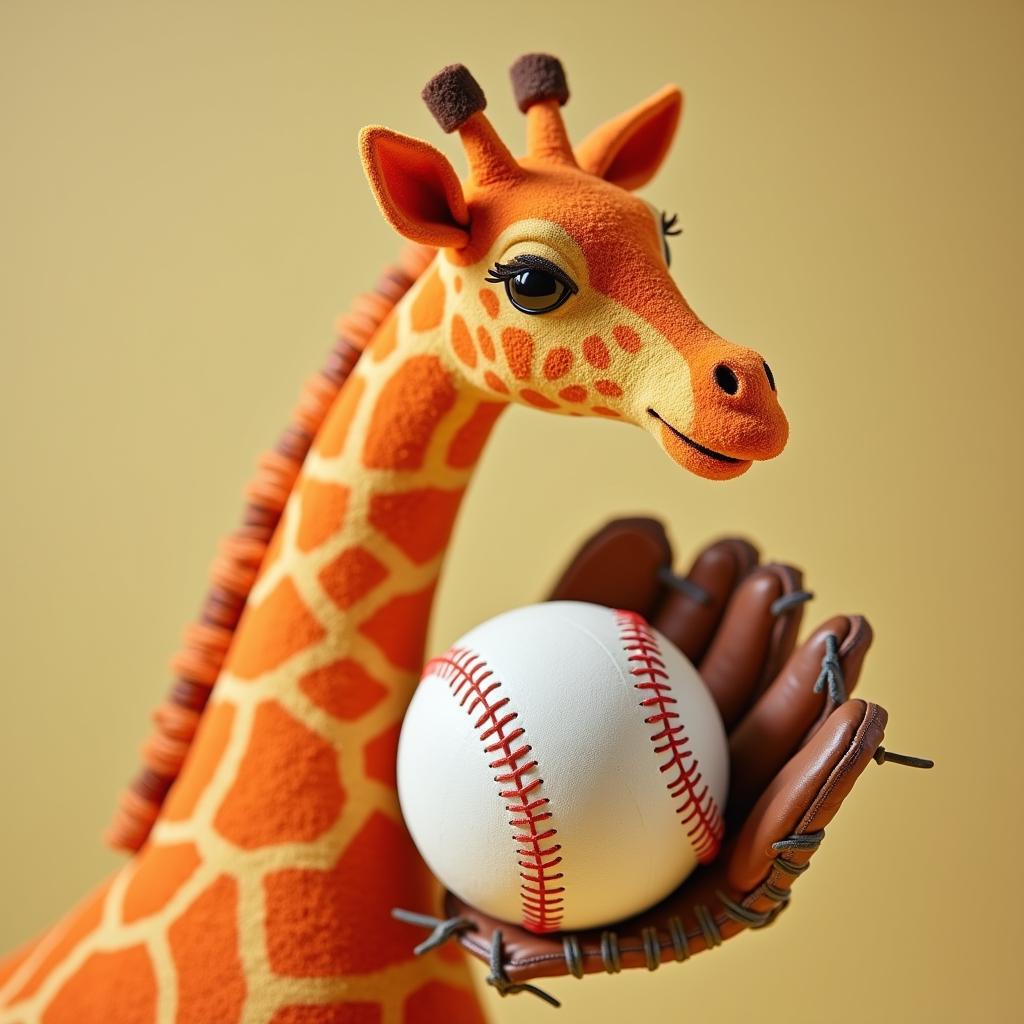} &
\shortstack{\textcolor{gray}{\verifiernameshort: }\textcolor[RGB]{31,119,180}{2.59} \\\\ \textcolor{gray}{IR: }\textcolor[RGB]{255,127,14}{1.51} \\\\ \textcolor{gray}{PS: }\textcolor[RGB]{214,39,40}{23.8} \\\\ \textcolor{gray}{HP: }\textcolor[RGB]{44,160,44}{0.36}} &
\includegraphics[width=\linewidth]{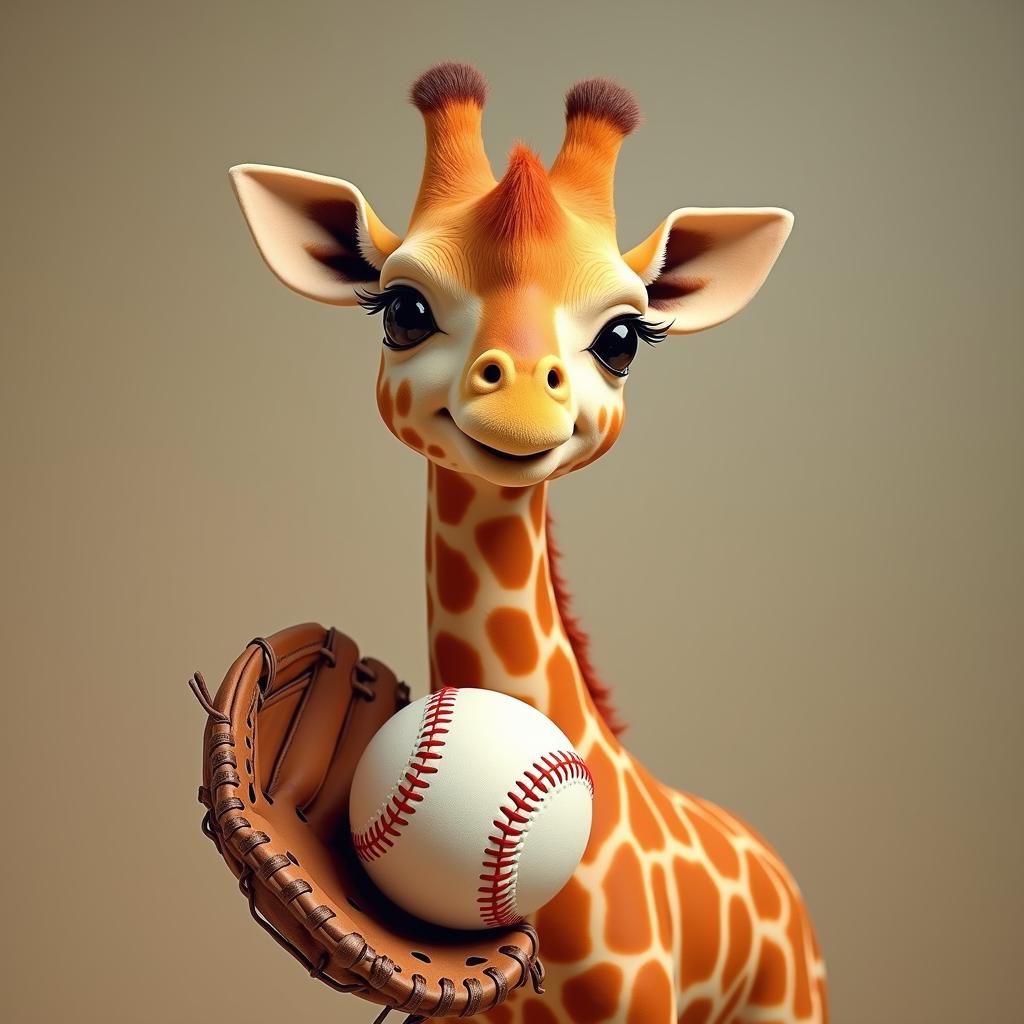} &
\shortstack{\textcolor{gray}{\verifiernameshort: }\textcolor[RGB]{31,119,180}{2.00} \\\\ \textcolor{gray}{IR: }\textcolor[RGB]{255,127,14}{1.68} \\\\ \textcolor{gray}{PS: }\textcolor[RGB]{214,39,40}{24.0} \\\\ \textcolor{gray}{HP: }\textcolor[RGB]{44,160,44}{0.34}} &
\includegraphics[width=\linewidth]{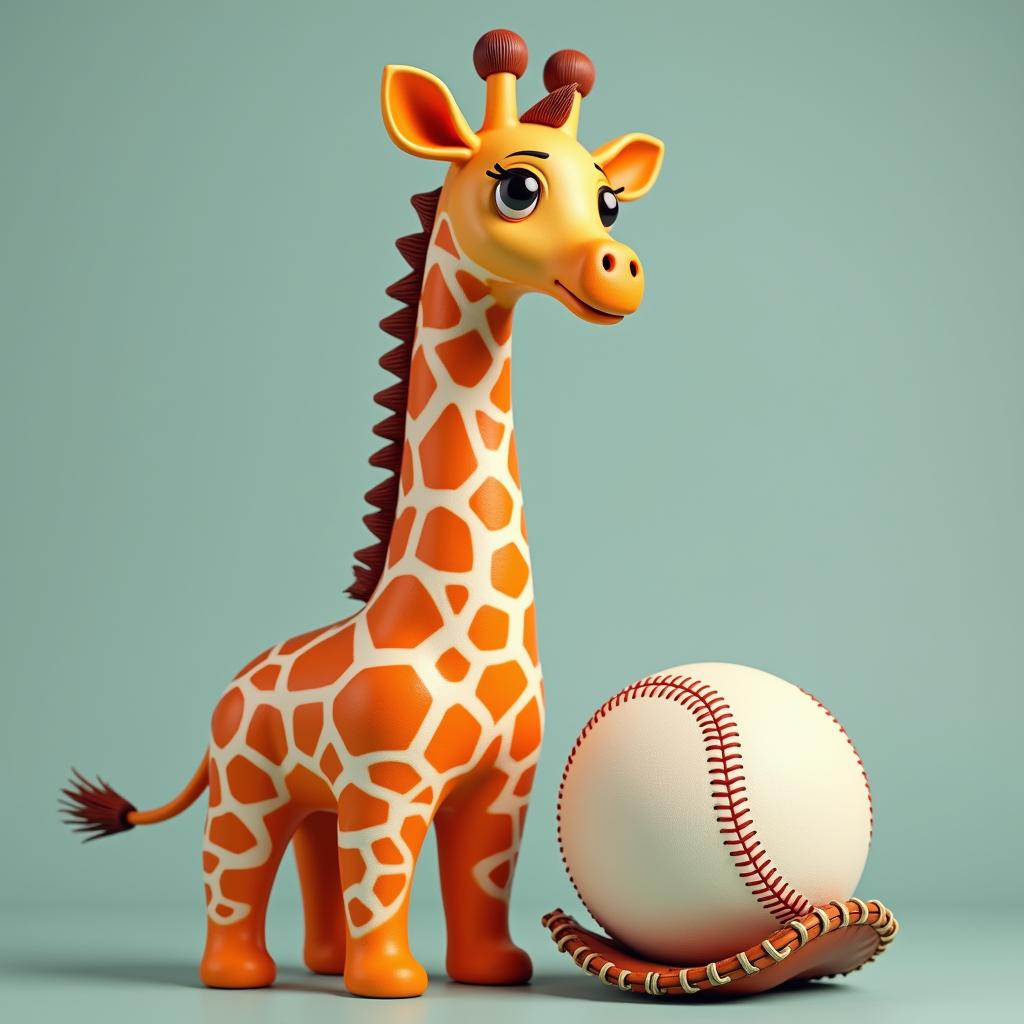} &
\shortstack{\textcolor{gray}{\verifiernameshort: }\textcolor[RGB]{31,119,180}{3.21} \\\\ \textcolor{gray}{IR: }\textcolor[RGB]{255,127,14}{1.69} \\\\ \textcolor{gray}{PS: }\textcolor[RGB]{214,39,40}{22.7} \\\\ \textcolor{gray}{HP: }\textcolor[RGB]{44,160,44}{0.33}} &
\includegraphics[width=\linewidth]{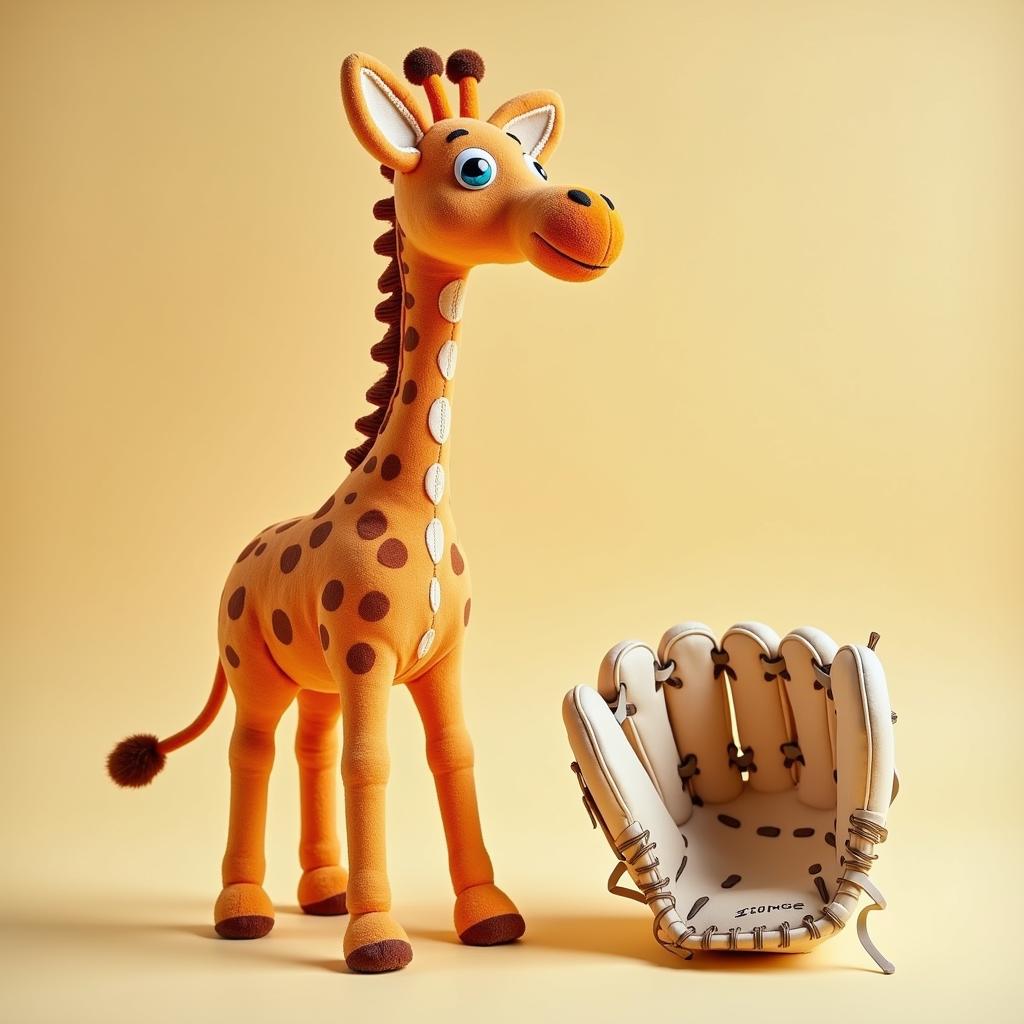} &
\shortstack{\textcolor{gray}{\verifiernameshort: }\textcolor[RGB]{31,119,180}{9.85} \\\\ \textcolor{gray}{IR: }\textcolor[RGB]{255,127,14}{1.22} \\\\ \textcolor{gray}{PS: }\textcolor[RGB]{214,39,40}{22.3} \\\\ \textcolor{gray}{HP: }\textcolor[RGB]{44,160,44}{0.31}} &
\includegraphics[width=\linewidth]{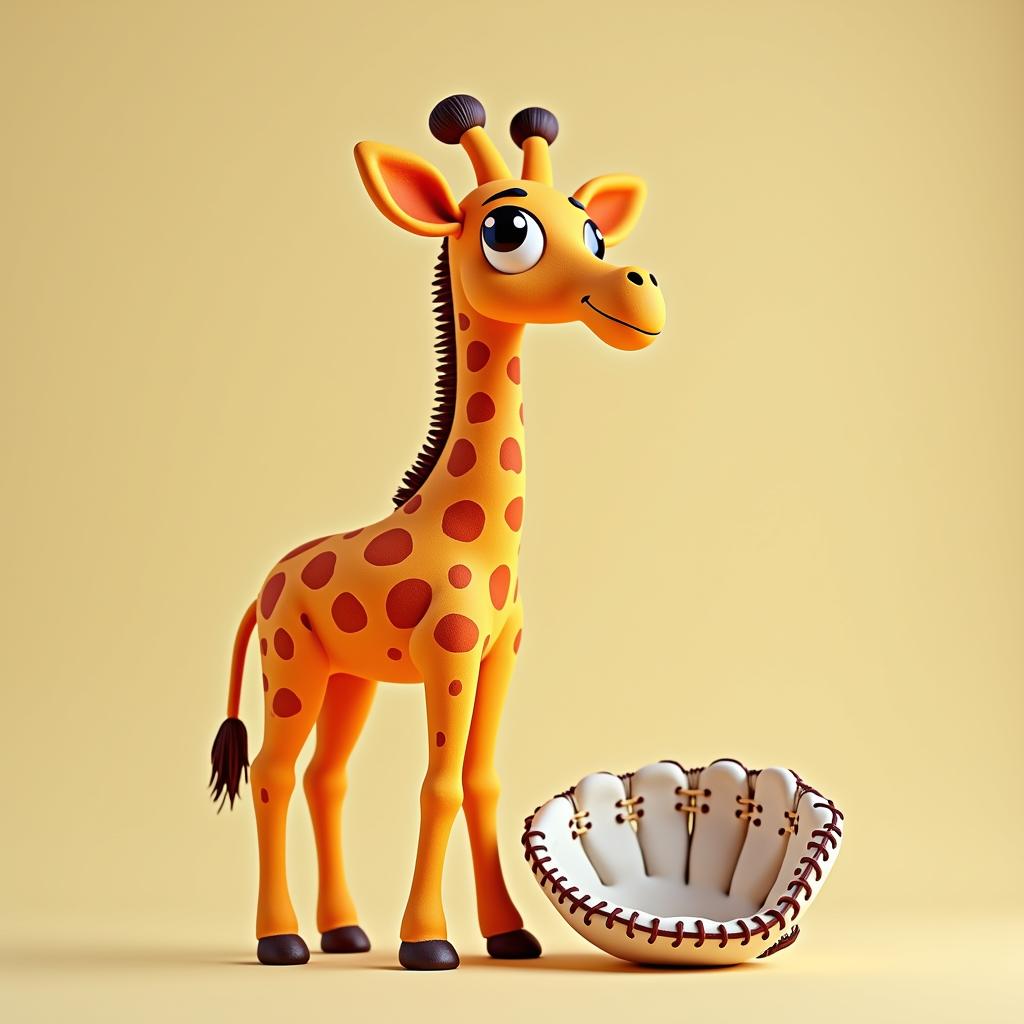} &
\shortstack{\textcolor{gray}{\verifiernameshort: }\textcolor[RGB]{31,119,180}{10.8} \\\\ \textcolor{gray}{IR: }\textcolor[RGB]{255,127,14}{0.54} \\\\ \textcolor{gray}{PS: }\textcolor[RGB]{214,39,40}{20.9} \\\\ \textcolor{gray}{HP: }\textcolor[RGB]{44,160,44}{0.28}} \\ [6pt]

\rowcolor{gray!10}[0pt][8pt]
\multicolumn{10}{c}{\normalsize \textbf{Spatial}: A suitcase on the left of a banana} \\

\includegraphics[width=\linewidth]{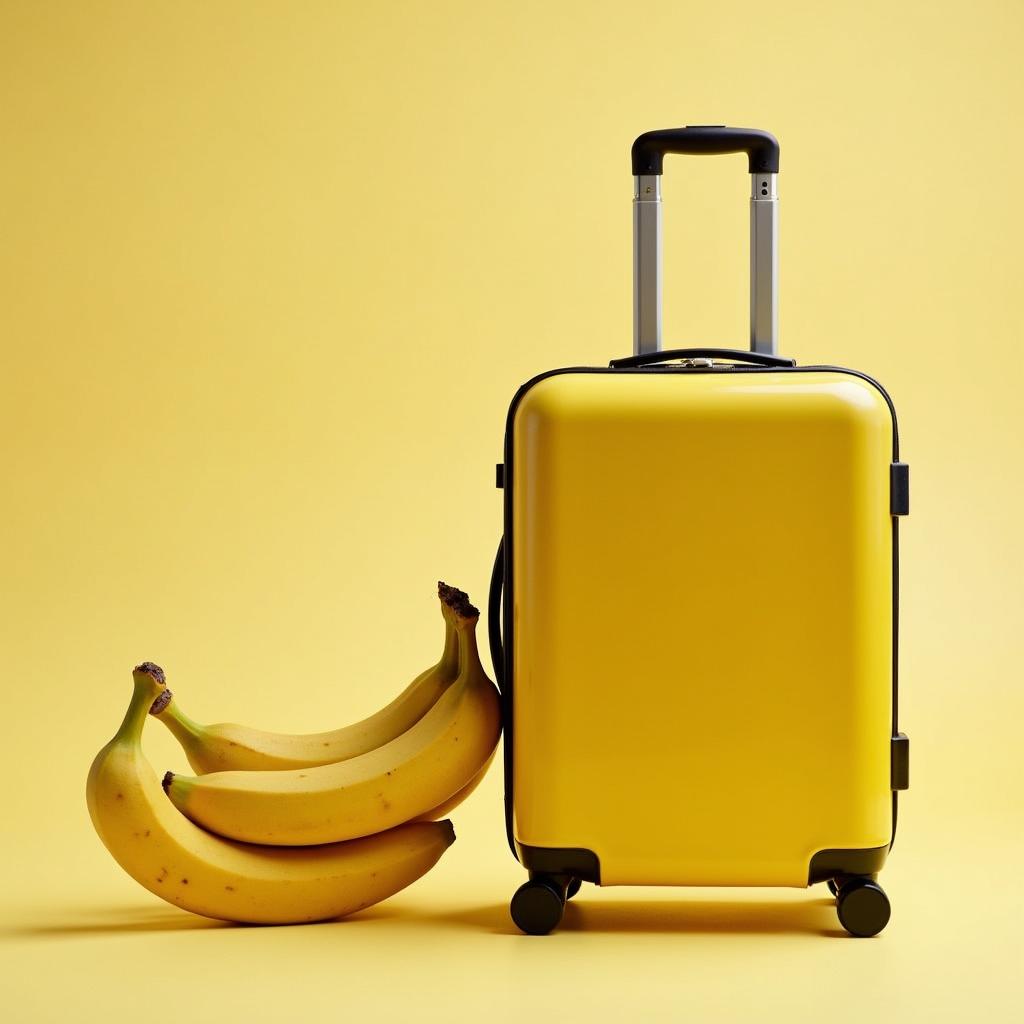} &
\shortstack{\textcolor{gray}{\verifiernameshort: }\textcolor[RGB]{31,119,180}{-5.70} \\\\ \textcolor{gray}{IR: }\textcolor[RGB]{255,127,14}{1.86} \\\\ \textcolor{gray}{PS: }\textcolor[RGB]{214,39,40}{24.1} \\\\ \textcolor{gray}{HP: }\textcolor[RGB]{44,160,44}{0.34}} &
\includegraphics[width=\linewidth]{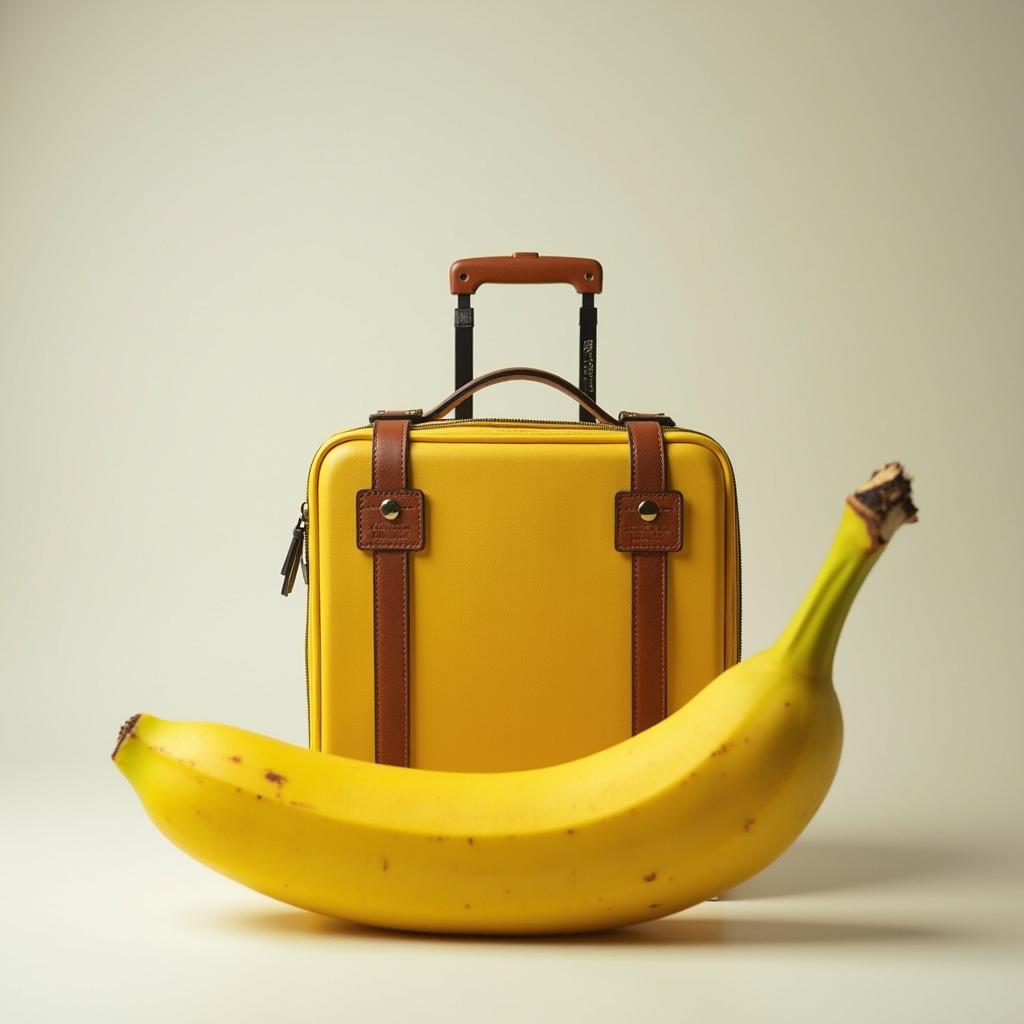} &
\shortstack{\textcolor{gray}{\verifiernameshort: }\textcolor[RGB]{31,119,180}{1.46} \\\\ \textcolor{gray}{IR: }\textcolor[RGB]{255,127,14}{1.86} \\\\ \textcolor{gray}{PS: }\textcolor[RGB]{214,39,40}{24.2} \\\\ \textcolor{gray}{HP: }\textcolor[RGB]{44,160,44}{0.33}} &
\includegraphics[width=\linewidth]{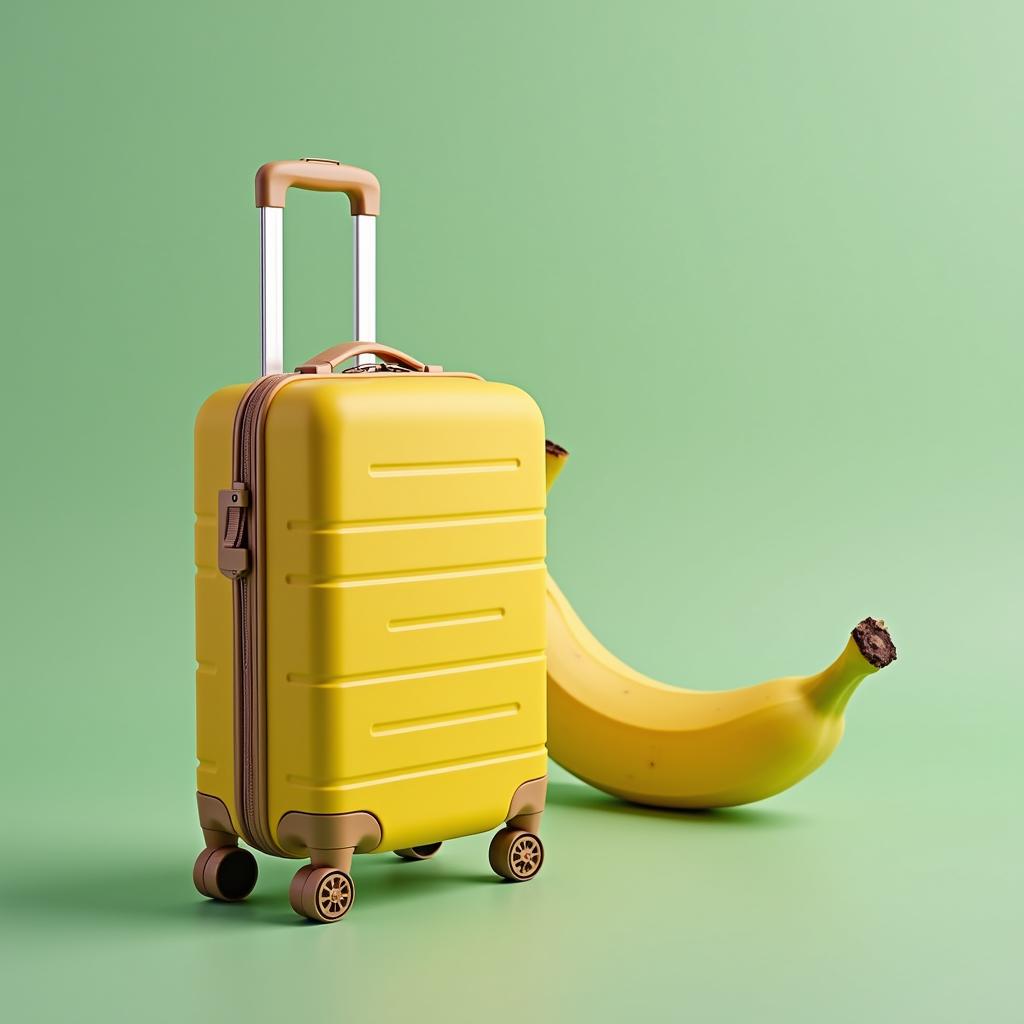} &
\shortstack{\textcolor{gray}{\verifiernameshort: }\textcolor[RGB]{31,119,180}{3.85} \\\\ \textcolor{gray}{IR: }\textcolor[RGB]{255,127,14}{1.89} \\\\ \textcolor{gray}{PS: }\textcolor[RGB]{214,39,40}{23.9} \\\\ \textcolor{gray}{HP: }\textcolor[RGB]{44,160,44}{0.32}} &
\includegraphics[width=\linewidth]{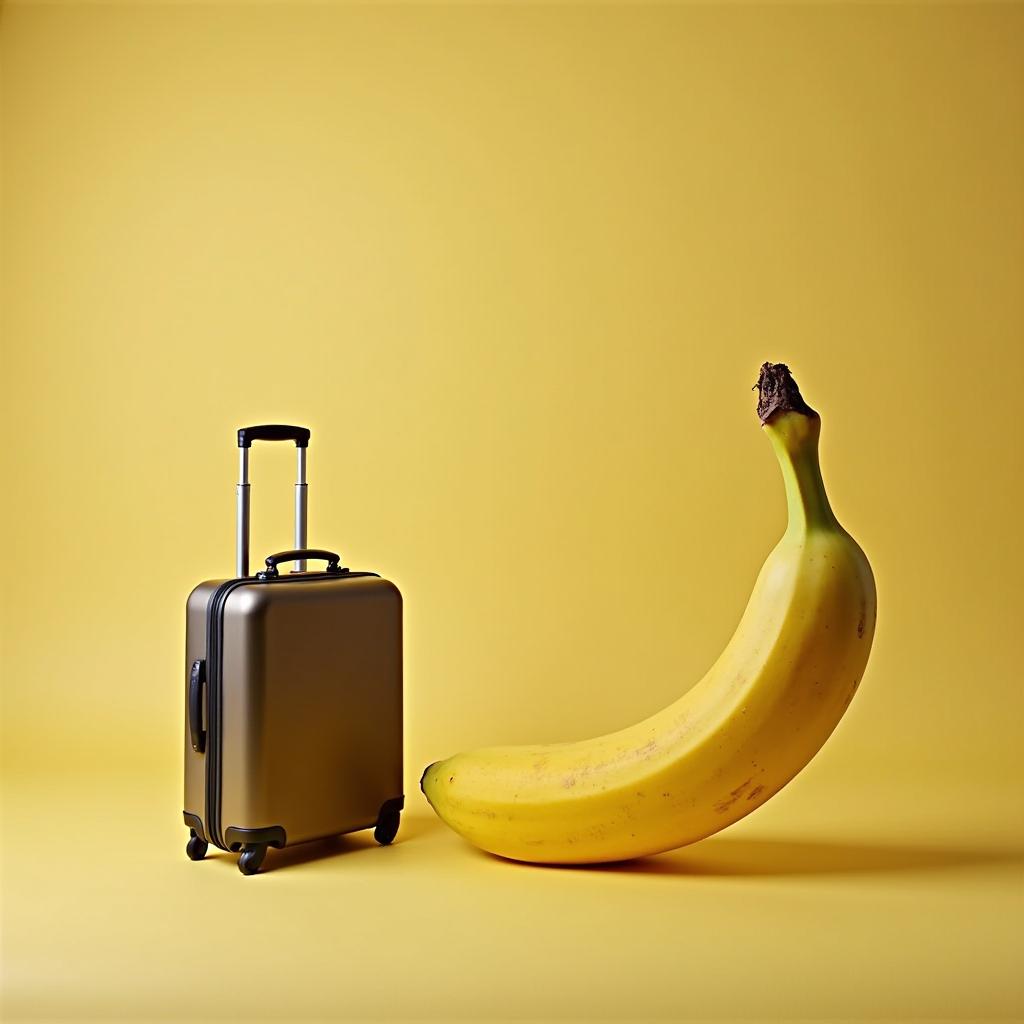} &
\shortstack{\textcolor{gray}{\verifiernameshort: }\textcolor[RGB]{31,119,180}{8.46} \\\\ \textcolor{gray}{IR: }\textcolor[RGB]{255,127,14}{1.85} \\\\ \textcolor{gray}{PS: }\textcolor[RGB]{214,39,40}{23.5} \\\\ \textcolor{gray}{HP: }\textcolor[RGB]{44,160,44}{0.32}} &
\includegraphics[width=\linewidth]{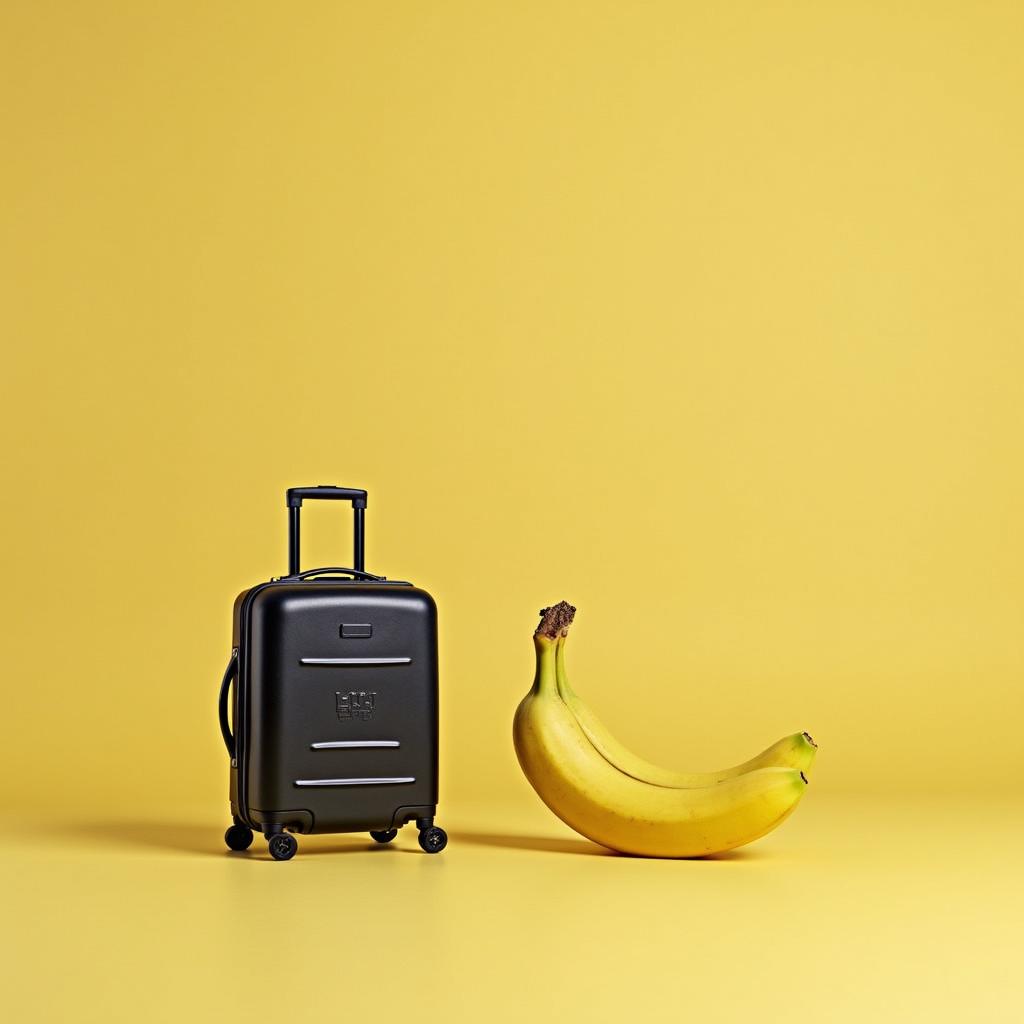} &
\shortstack{\textcolor{gray}{\verifiernameshort: }\textcolor[RGB]{31,119,180}{9.37} \\\\ \textcolor{gray}{IR: }\textcolor[RGB]{255,127,14}{1.82} \\\\ \textcolor{gray}{PS: }\textcolor[RGB]{214,39,40}{23.5} \\\\ \textcolor{gray}{HP: }\textcolor[RGB]{44,160,44}{0.31}} \\ [6pt]

\rowcolor{gray!10}[0pt][8pt]
\multicolumn{10}{c}{\normalsize \textbf{Spatial}: A horse on the right of a broccoli} \\

\includegraphics[width=\linewidth]{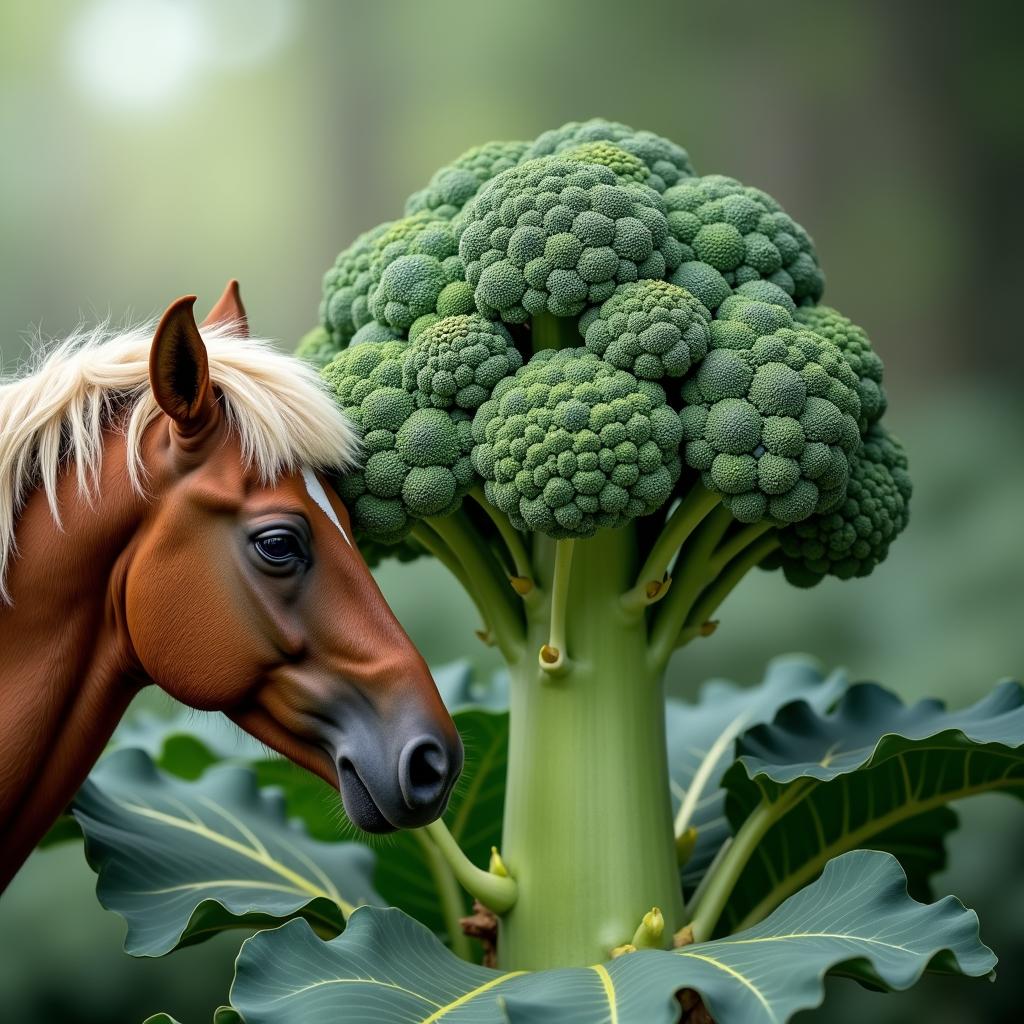} &
\shortstack{\textcolor{gray}{\verifiernameshort: }\textcolor[RGB]{31,119,180}{-2.67} \\\\ \textcolor{gray}{IR: }\textcolor[RGB]{255,127,14}{1.88} \\\\ \textcolor{gray}{PS: }\textcolor[RGB]{214,39,40}{24.9} \\\\ \textcolor{gray}{HP: }\textcolor[RGB]{44,160,44}{0.37}} &
\includegraphics[width=\linewidth]{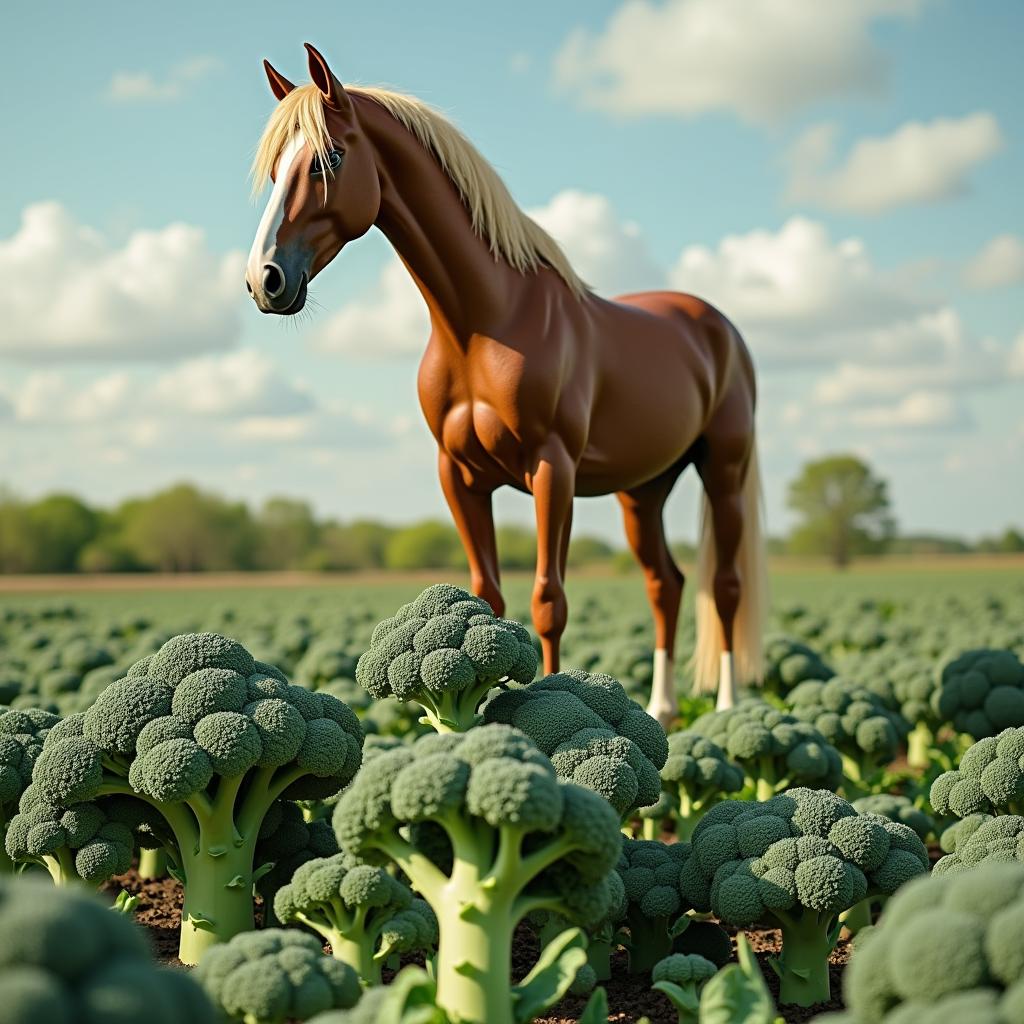} &
\shortstack{\textcolor{gray}{\verifiernameshort: }\textcolor[RGB]{31,119,180}{4.14} \\\\ \textcolor{gray}{IR: }\textcolor[RGB]{255,127,14}{1.84} \\\\ \textcolor{gray}{PS: }\textcolor[RGB]{214,39,40}{25.2} \\\\ \textcolor{gray}{HP: }\textcolor[RGB]{44,160,44}{0.37}} &
\includegraphics[width=\linewidth]{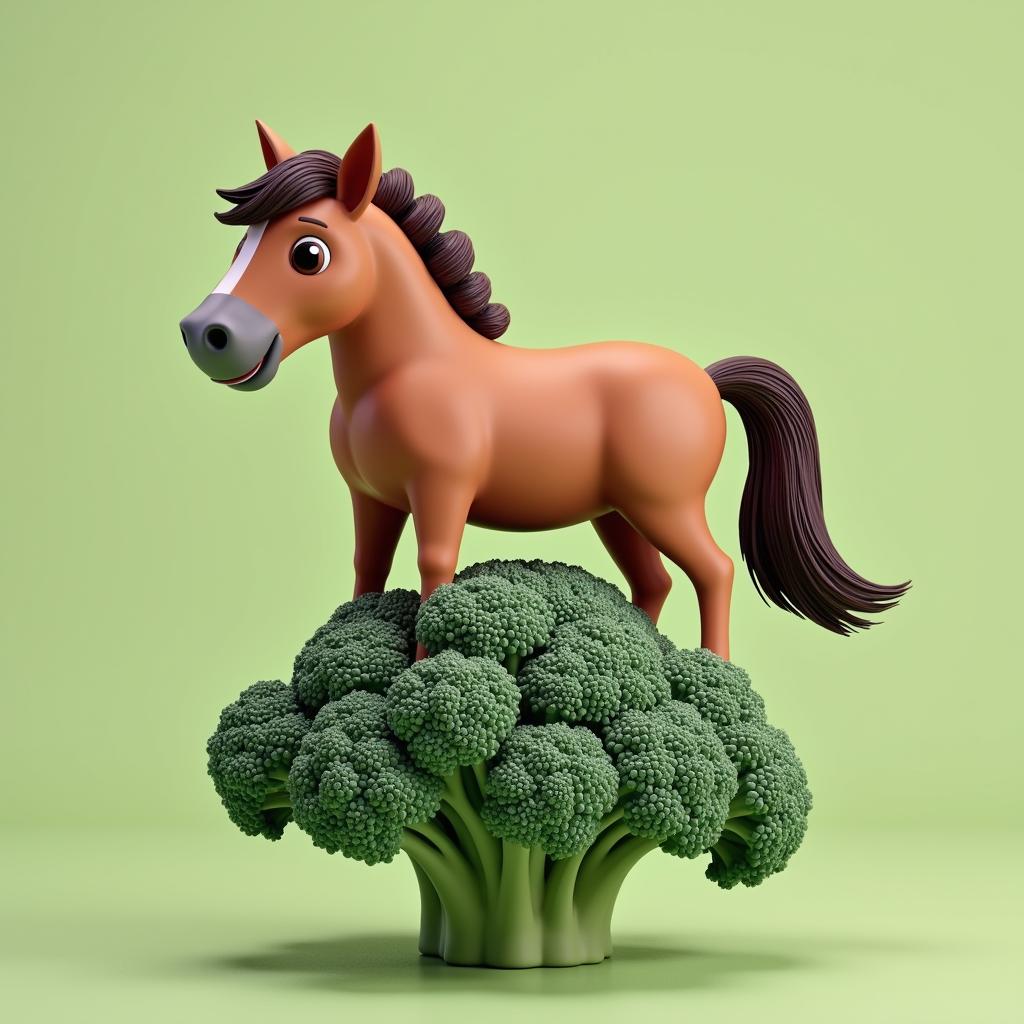} &
\shortstack{\textcolor{gray}{\verifiernameshort: }\textcolor[RGB]{31,119,180}{2.78} \\\\ \textcolor{gray}{IR: }\textcolor[RGB]{255,127,14}{1.88} \\\\ \textcolor{gray}{PS: }\textcolor[RGB]{214,39,40}{24.4} \\\\ \textcolor{gray}{HP: }\textcolor[RGB]{44,160,44}{0.35}} &
\includegraphics[width=\linewidth]{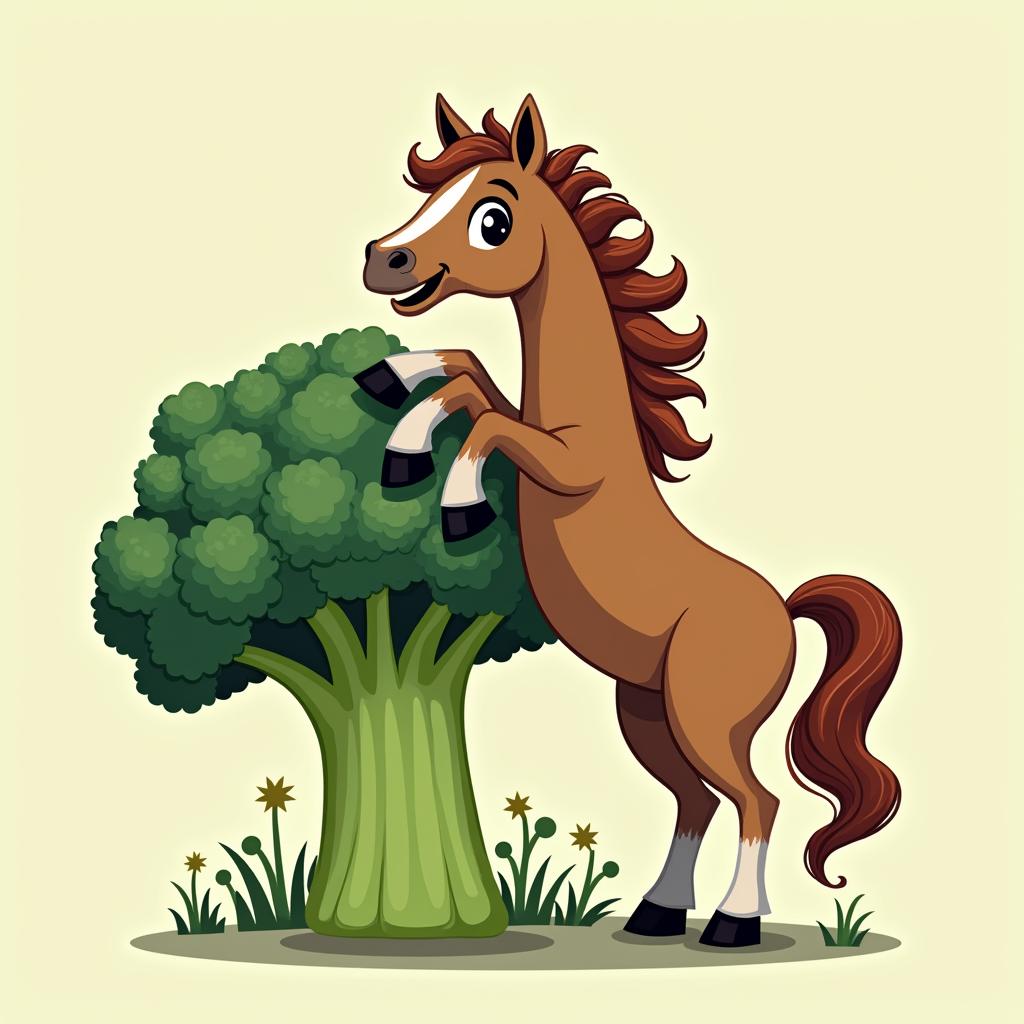} &
\shortstack{\textcolor{gray}{\verifiernameshort: }\textcolor[RGB]{31,119,180}{5.86} \\\\ \textcolor{gray}{IR: }\textcolor[RGB]{255,127,14}{1.66} \\\\ \textcolor{gray}{PS: }\textcolor[RGB]{214,39,40}{23.4} \\\\ \textcolor{gray}{HP: }\textcolor[RGB]{44,160,44}{0.32}} &
\includegraphics[width=\linewidth]{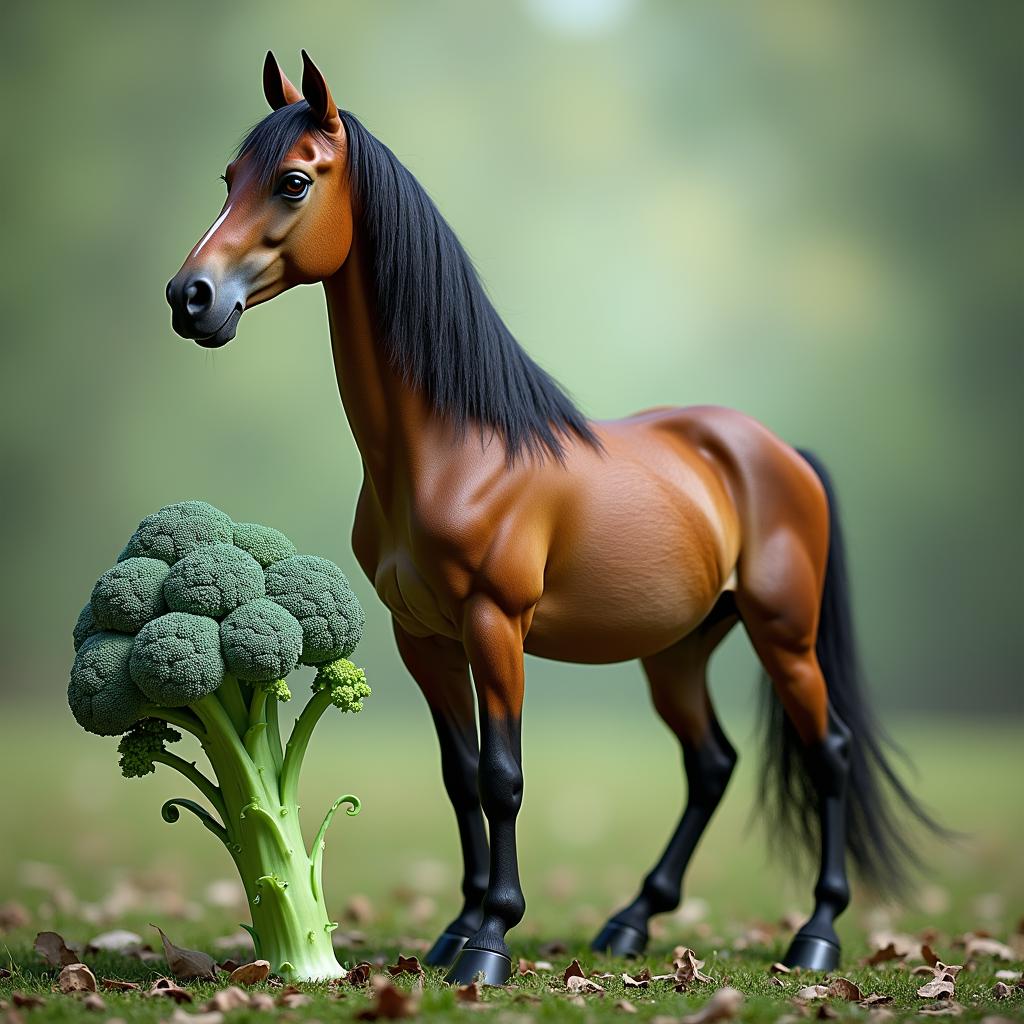} &
\shortstack{\textcolor{gray}{\verifiernameshort: }\textcolor[RGB]{31,119,180}{8.23} \\\\ \textcolor{gray}{IR: }\textcolor[RGB]{255,127,14}{1.83} \\\\ \textcolor{gray}{PS: }\textcolor[RGB]{214,39,40}{24.8} \\\\ \textcolor{gray}{HP: }\textcolor[RGB]{44,160,44}{0.37}} \\ [6pt]

\rowcolor{gray!10}[0pt][8pt]
\multicolumn{10}{c}{\normalsize \textbf{Counting}: Three cats and one dog sitting on the grass} \\

\includegraphics[width=\linewidth]{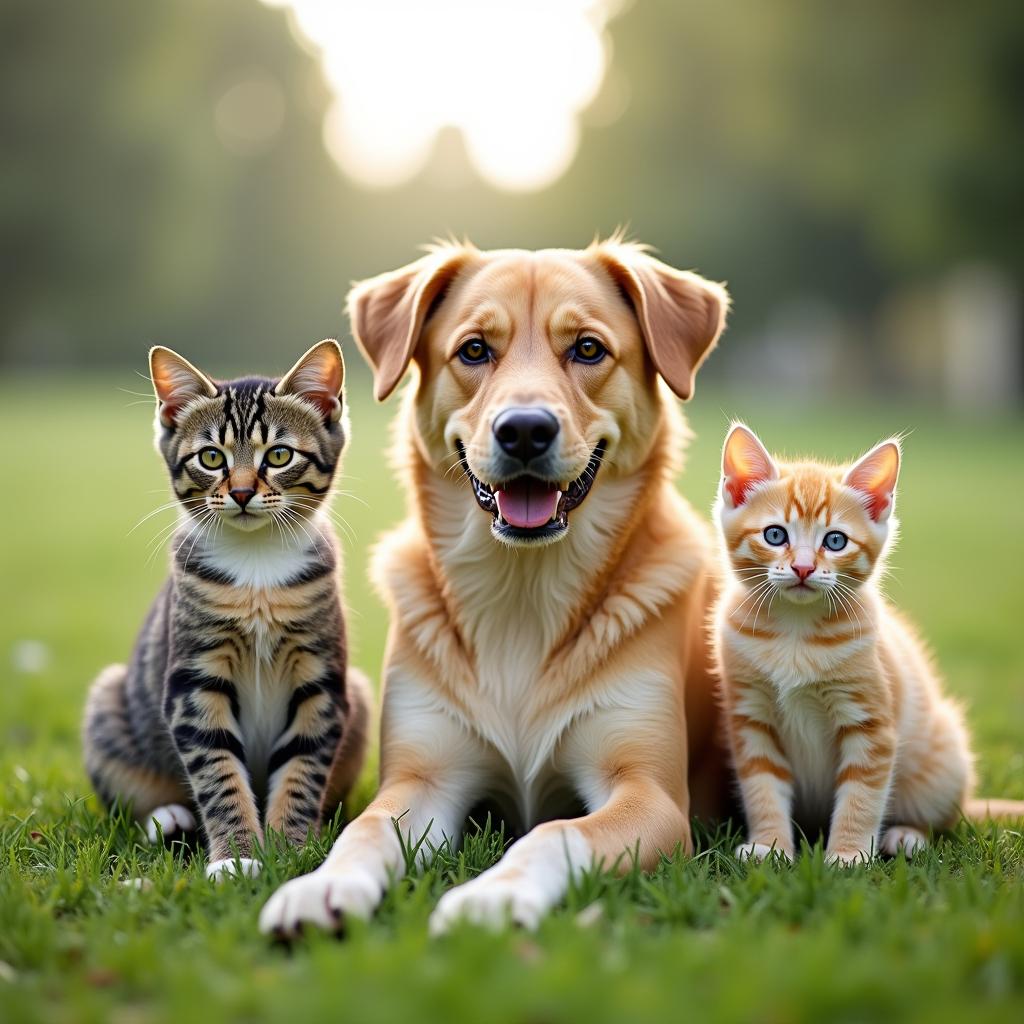} &
\shortstack{\textcolor{gray}{\verifiernameshort: }\textcolor[RGB]{31,119,180}{-2.91} \\\\ \textcolor{gray}{IR: }\textcolor[RGB]{255,127,14}{1.55} \\\\ \textcolor{gray}{PS: }\textcolor[RGB]{214,39,40}{24.8} \\\\ \textcolor{gray}{HP: }\textcolor[RGB]{44,160,44}{0.34}} &
\includegraphics[width=\linewidth]{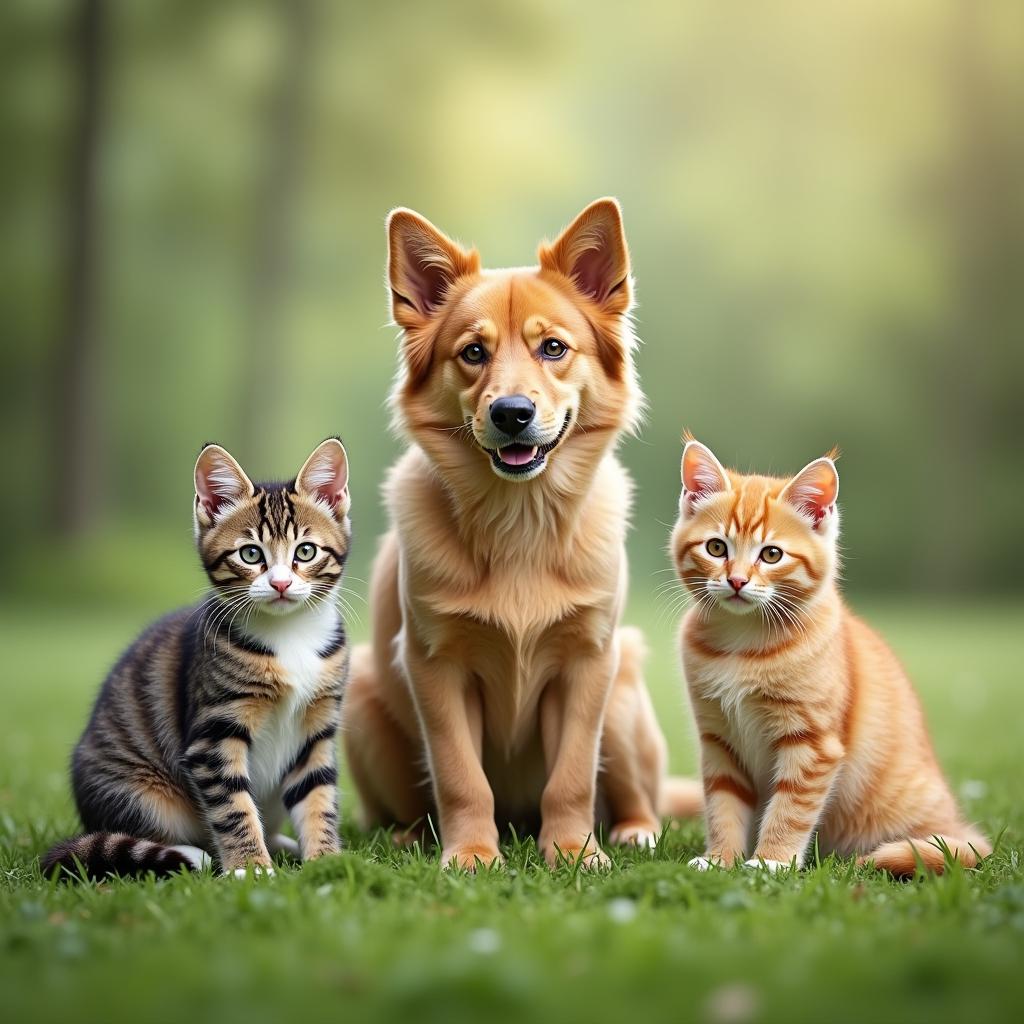} &
\shortstack{\textcolor{gray}{\verifiernameshort: }\textcolor[RGB]{31,119,180}{-1.92} \\\\ \textcolor{gray}{IR: }\textcolor[RGB]{255,127,14}{1.72} \\\\ \textcolor{gray}{PS: }\textcolor[RGB]{214,39,40}{25.1} \\\\ \textcolor{gray}{HP: }\textcolor[RGB]{44,160,44}{0.33}} &
\includegraphics[width=\linewidth]{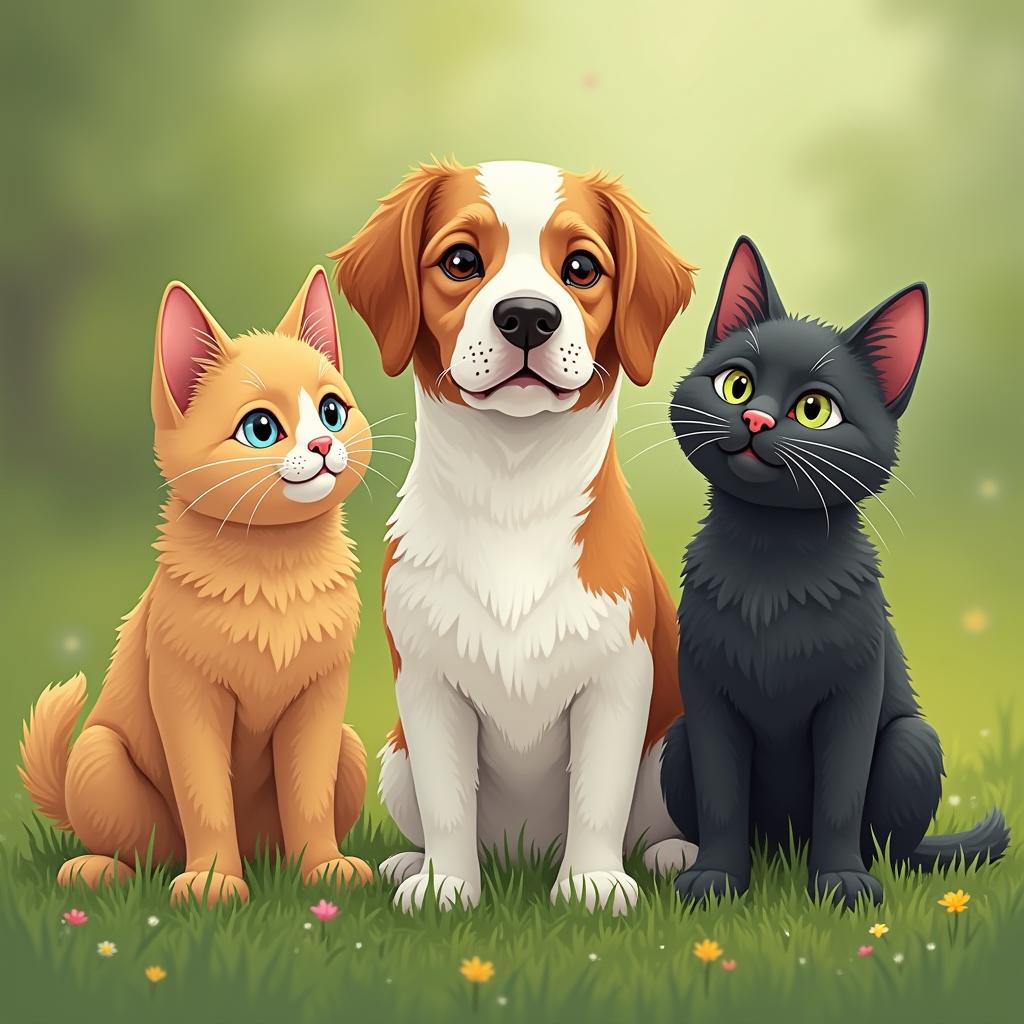} &
\shortstack{\textcolor{gray}{\verifiernameshort: }\textcolor[RGB]{31,119,180}{-4.32} \\\\ \textcolor{gray}{IR: }\textcolor[RGB]{255,127,14}{1.89} \\\\ \textcolor{gray}{PS: }\textcolor[RGB]{214,39,40}{24.0} \\\\ \textcolor{gray}{HP: }\textcolor[RGB]{44,160,44}{0.32}} &
\includegraphics[width=\linewidth]{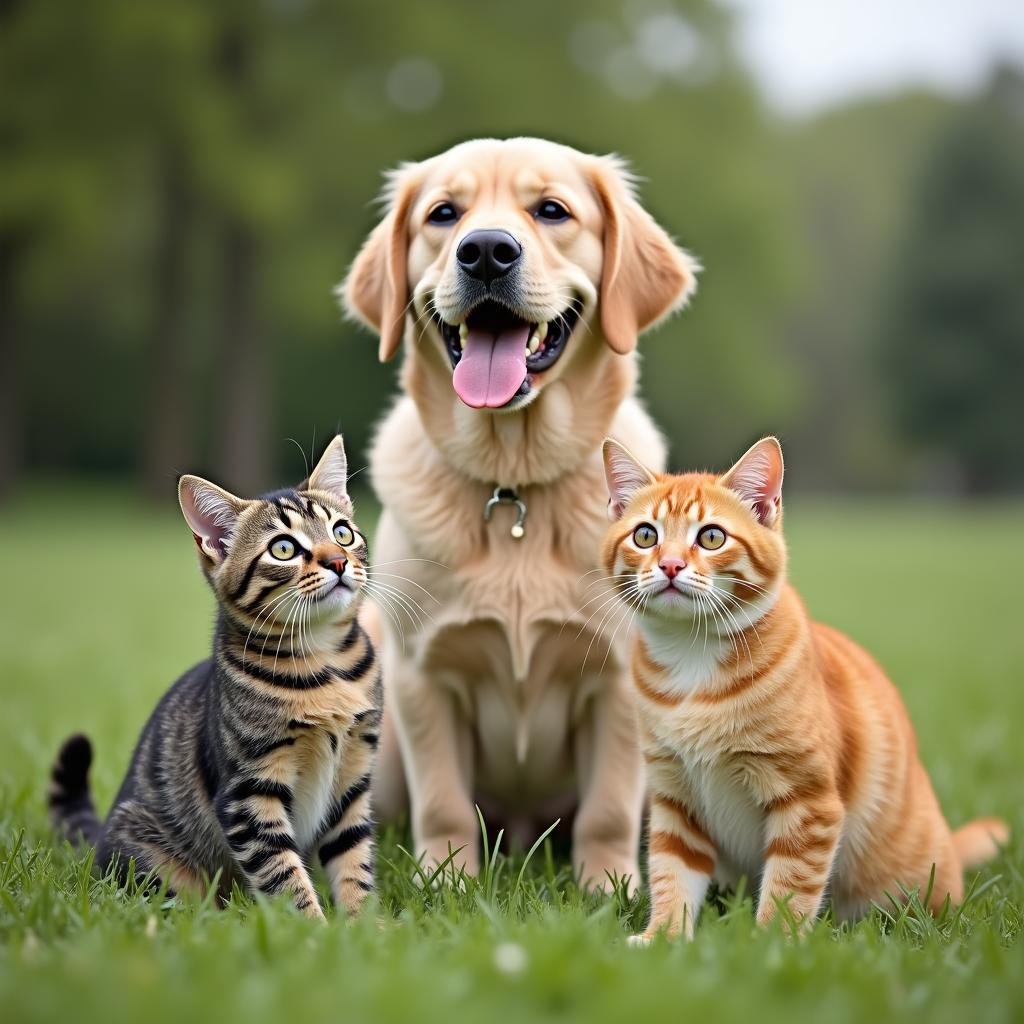} &
\shortstack{\textcolor{gray}{\verifiernameshort: }\textcolor[RGB]{31,119,180}{-0.37} \\\\ \textcolor{gray}{IR: }\textcolor[RGB]{255,127,14}{1.64} \\\\ \textcolor{gray}{PS: }\textcolor[RGB]{214,39,40}{24.6} \\\\ \textcolor{gray}{HP: }\textcolor[RGB]{44,160,44}{0.32}} &
\includegraphics[width=\linewidth]{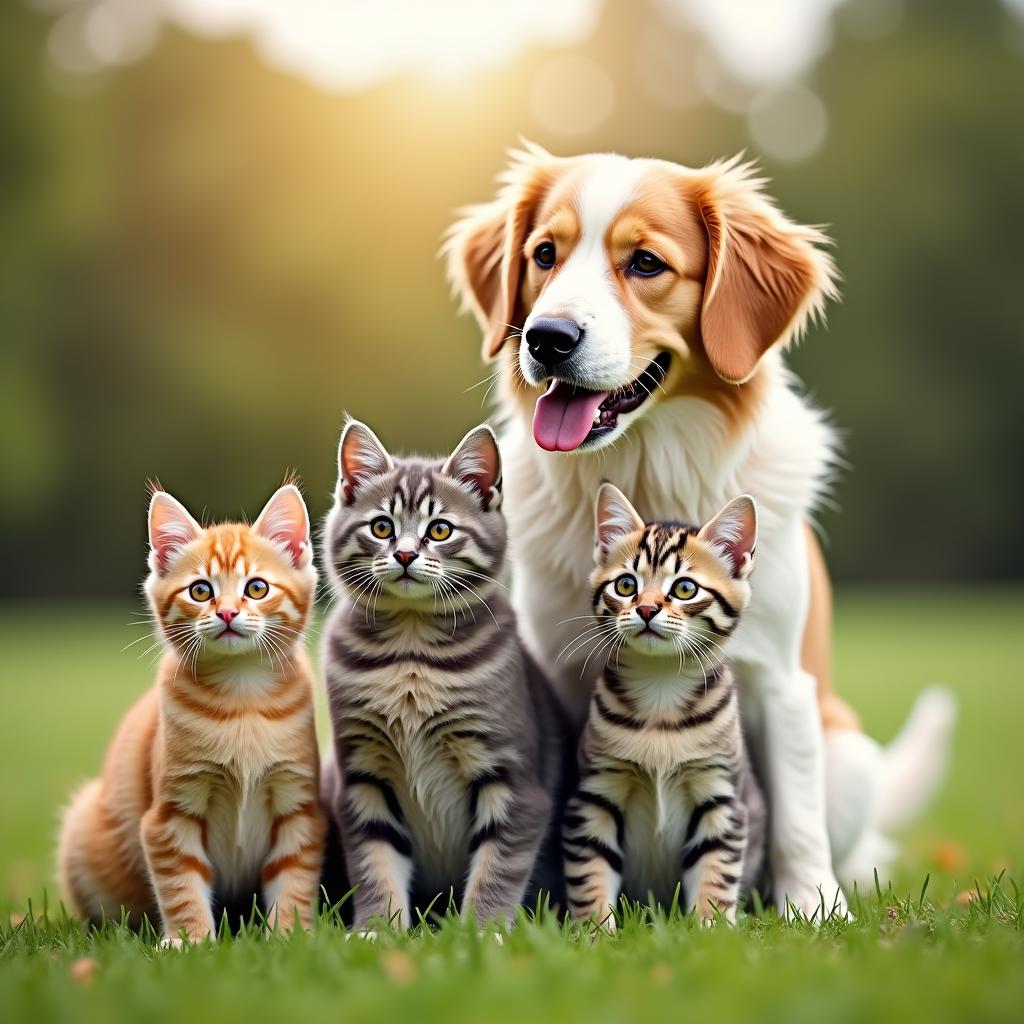} &
\shortstack{\textcolor{gray}{\verifiernameshort: }\textcolor[RGB]{31,119,180}{5.82} \\\\ \textcolor{gray}{IR: }\textcolor[RGB]{255,127,14}{1.73} \\\\ \textcolor{gray}{PS: }\textcolor[RGB]{214,39,40}{24.0} \\\\ \textcolor{gray}{HP: }\textcolor[RGB]{44,160,44}{0.32}} \\
\end{tabular}
\caption{\textbf{Qualitative comparison} of verifier scores from our method, \verifiername{} (\verifiernameshort{}), against Image Reward (IR), Pick Score (PS), and HPSv2 (HP).
The first, second, and third columns show the top-ranked images selected by HP, PS, and IR, respectively.
The second-to-last column shows the second-highest ranked image selected of FV, while the last column shows the top-ranked image.
\textbf{IR, PS, and HP assign lower scores to the correct images, whereas \verifiernameshort{} scores images based on their correctness}.}
\label{fig:supp_qualitative_results}
\vspace{-3mm}
\end{figure*}

\begin{figure*}[t]
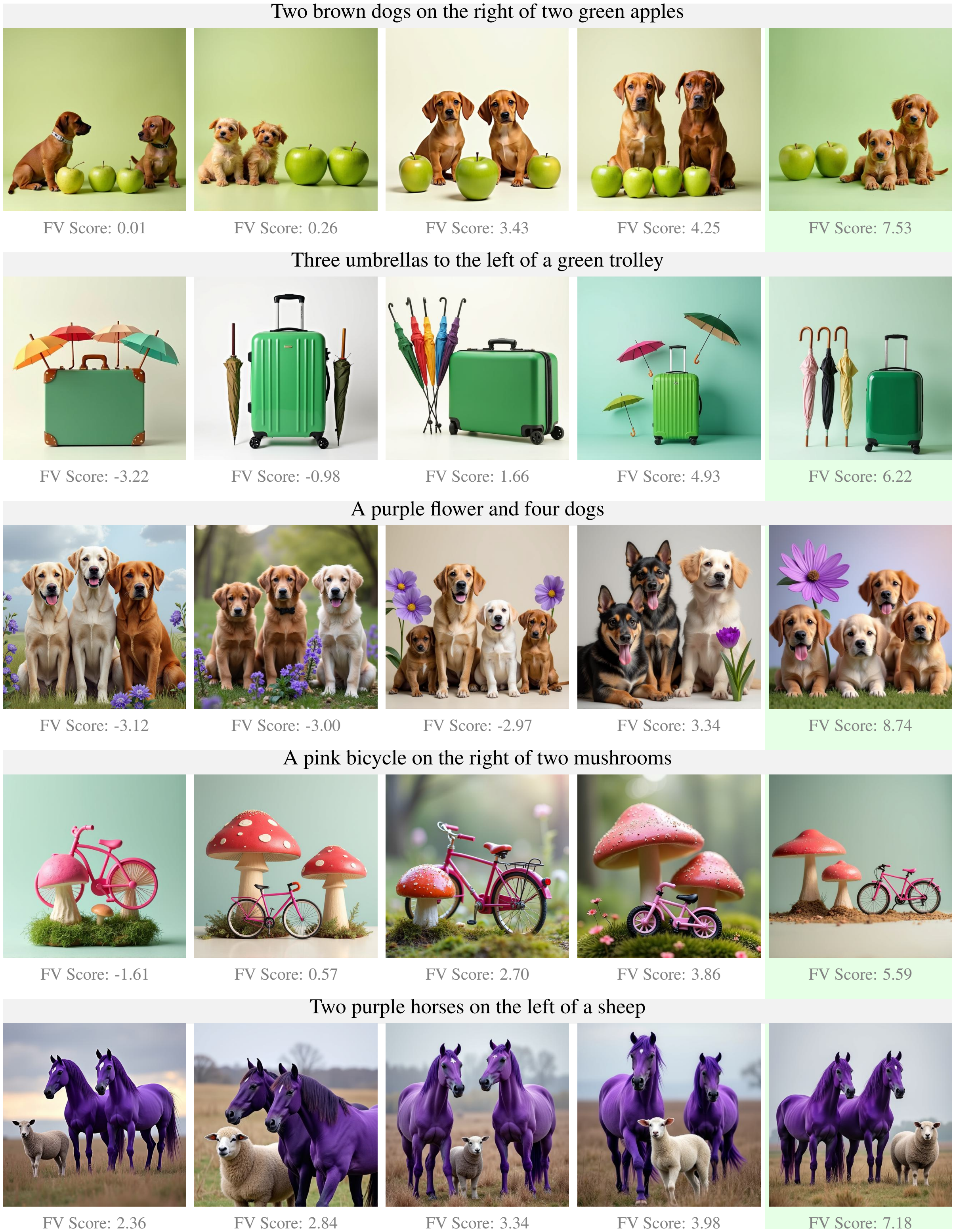

\centering
\footnotesize
\setlength{\tabcolsep}{2pt}
\renewcommand{\arraystretch}{1.0}

\newcommand{\FVCombCell}[3]{%
\begin{minipage}[t]{0.175\textwidth}
\centering
\includegraphics[width=\linewidth]{sections/figures/supp/qual_comb/r#1/c#2/output.jpg}\par
\vspace{1pt}
\textcolor{gray}{FV Score: #3}\par
\ifnum#1<4\relax
\vspace*{9pt}
\fi
\end{minipage}%
}

\begin{tabular}{@{}cccc>{\columncolor{green!10}[2pt][0pt]}c@{}}

\rowcolor{gray!10}
\multicolumn{5}{c}{\normalsize Two brown dogs on the right of two green apples} \\[2pt]

\FVCombCell{0}{1}{0.01} &
\FVCombCell{0}{2}{0.26} &
\FVCombCell{0}{3}{3.43} &
\FVCombCell{0}{4}{4.25} &
\FVCombCell{0}{5}{7.53} \\

\rowcolor{gray!10}
\multicolumn{5}{c}{\normalsize Three umbrellas to the left of a green trolley} \\[2pt]

\FVCombCell{1}{1}{-3.22} &
\FVCombCell{1}{2}{-0.98} &
\FVCombCell{1}{3}{1.66} &
\FVCombCell{1}{4}{4.93} &
\FVCombCell{1}{5}{6.22} \\

\rowcolor{gray!10}
\multicolumn{5}{c}{\normalsize A purple flower and four dogs} \\[2pt]

\FVCombCell{2}{1}{-3.12} &
\FVCombCell{2}{2}{-3.00} &
\FVCombCell{2}{3}{-2.97} &
\FVCombCell{2}{4}{3.34} &
\FVCombCell{2}{5}{8.74} \\

\rowcolor{gray!10}
\multicolumn{5}{c}{\normalsize A pink bicycle on the right of two mushrooms} \\[2pt]

\FVCombCell{3}{1}{-1.61} &
\FVCombCell{3}{2}{0.57} &
\FVCombCell{3}{3}{2.70} &
\FVCombCell{3}{4}{3.86} &
\FVCombCell{3}{5}{5.59} \\

\rowcolor{gray!10}
\multicolumn{5}{c}{\normalsize Two purple horses on the left of a sheep} \\[2pt]

\FVCombCell{4}{1}{2.36} &
\FVCombCell{4}{2}{2.84} &
\FVCombCell{4}{3}{3.34} &
\FVCombCell{4}{4}{3.98} &
\FVCombCell{4}{5}{7.18} \\

\end{tabular}

\caption{Qualitative examples of generated images for \textbf{combined compositional prompts} with their corresponding Fortuna Verifier (FV) scores. The last column shows the highest scoring image according to FV.
\textbf{We see that FV is able to pick the correct image even in challenging conditions of multiple subjects with varying attributes and counts arranged spatially}.}
\label{fig:supp_qualitative_comb_results}
\end{figure*}

\subsection{Additional Qualitative Examples}
We present additional qualitative examples comparing different verifiers in \cref{fig:supp_qualitative_results}.
The results further demonstrate the consistency and compositional sensitivity of FV across color binding, spatial reasoning, and counting tasks.
In \emph{``a suitcase on the left of a banana''}, FV assigns a high scores ($8.46$, $9.37$) to the correct generations (last two columns), while incorrectly arranged images receive substantially lower or even negative scores (\eg~$-5.70$ in first column). 
Similarly, for \emph{``a horse on the right of a broccoli''}, FV sharply separates incorrect generations ($-2.67$, first column) from the correct one ($8.23$, last column), whereas competing verifiers remain nearly invariant across samples.
In color-binding prompts such as \emph{``a purple computer keyboard and a red chair''} and \emph{``an orange giraffe and a white baseball glove''}, FV strongly rewards correct attribute associations, assigning scores of $8.90$ and $10.8$ (last row) to the correct generations, while competing methods often rank semantically inconsistent images comparably or higher.
Finally, in the counting example \emph{``three cats and one dog sitting on the grass''}, FV remains highly sensitive to numerical correctness, assigning negative scores to incorrect counts and high positive score to the correct compositions.
Across all cases, FV exhibits sharper semantic discrimination and stronger alignment with fine-grained relational correctness rather than coarse object presence alone.

Additionally, as noted before, \cref{fig:supp_qualitative_comb_results} shows qualitative examples for challenging prompts that combine aspects of spatial, color, and counting.
In all cases, we see that FV is discriminative and scores high for the image that correctly adheres to the prompt.

\section{Synthetic Data Creation Process}
\label{app:dataset_details}

In this section we provide a detailed overview of our data curation process. 

\paragraph{Object vocabulary and prompt construction.}
We construct a synthetic prompt set covering three compositional categories: spatial relations, colors, and counting. The object vocabulary is generated using GPT-5 and consists of common, visually recognizable entities, such as objects, animals, fruit, and other simple subjects. 
We use fixed natural-language templates for all categories to ensure systematic prompt generation.

Let $\mathcal{O}$ denote an object vocabulary,
$\mathcal{R}=\{\textit{left}, \textit{right}, \textit{top}, \textit{bottom}\}$ denote the set of spatial relations, $\mathcal{C}=\{\text{blue}, \text{green},....., \text{black}\}$ denote the color vocabulary, and $\mathcal{K}=\{1,\ldots,8\}$ denote the set of target counts.
For a pair of objects $o_i, o_j\in\mathcal{O}$, relation $r\in\mathcal{R}$, colors $c_i,c_j\in\mathcal{C}$, and count $k\in\mathcal{K}$, we define the prompt templates as:
\begin{equation}
\begin{array}{ll}
f_{\mathrm{spa}}(o_i,o_j,r) &:= \text{``a } o_i \text{ on the } r \text{ of a } o_j \text{''},\\
f_{\mathrm{col1}}(o_i,c_i) &:= \text{``a } c_i \text{ } o_i \text{''},\\
f_{\mathrm{col2}}(o_i,c_i,o_j,c_j) &:= \text{``a } c_i \text{ } o_i \text{ and a } c_j \text{ } o_j \text{''},\\
f_{\mathrm{cnt}}(o_i,k) &:= \text{``} k \text{ } o_i \text{''}.
\end{array}
\label{eq:prompt_templates}
\end{equation}
Using these templates, we generate the full synthetic prompt pool by instantiating all valid combinations of objects, relations, colors, and counts for the corresponding task.

\paragraph{Spatial relations.}
For spatial prompts, we use a vocabulary of 30 objects and construct all unordered object pairs, yielding $\binom{30}{2}$ pairs. For each pair, we instantiate $f_{\mathrm{spa}}$ across all four relations $r \in \mathcal{R}$, producing prompts such as ``a koala on the left of a bowl'' and ``a cup on the top of a microwave.''
For intermediate verifier evaluation, we use 8 held-out objects, construct all unordered pairs among them, and instantiate each pair with the same four spatial relations.

\paragraph{Color attribution.}
For color prompts, we consider both single-object and two-object color attribution. We use 30 objects and 8 colors to instantiate $f_{\mathrm{col1}}$, binding one color to one object, such as ``a red apple.'' For two-object attribution, we apply $f_{\mathrm{col2}}$ to 4 unordered object pairs in the training set across all color combinations, binding distinct attributes to two objects, such as ``a blue cup and a yellow chair.''
For evaluation, we use a held-out set of 10 single-subject objects for $f_{\mathrm{col1}}$ and 1 held-out pair for $f_{\mathrm{col2}}$.

\paragraph{Counting.}
For counting prompts, we instantiate $f_{\mathrm{cnt}}$ with target counts $k \in \mathcal{K}$ over a training set of 120 common objects. Example prompts include ``three pandas'' and ``seven pears.'' For evaluation, we use a held-out set of 15 objects instantiated with the same count range.

\paragraph{Image generation and MLLM-based filtering.}
For each prompt in this prompt set, we use FLUX.1-dev~\cite{flux2024} to generate a pool of candidate images.
Since raw generations may not always satisfy the intended compositional constraint, we apply a two-stage MLLM-based filtering using Gemini-2.5-Pro for dataset creation. 
First, we check prompt adherence: the model is given the image and the full text prompt and asked to judge whether the image satisfies it (using the task-specific prompts in Figures~\ref{fig:spatial_adherence_prompt}\& \ref{fig:count_adherence_prompt}). Second, we perform a targeted detection check: for spatial prompts, the model is asked to identify the spatial relationship between the two objects; for counting prompts, it is asked to count the instances of the subject.
An image is retained only if it passes both checks, it is judged adherent to the prompt \textit{and} the detected relation or count matches the ground truth specified in the prompt.
From the images that survive this intersection filter, we uniformly sample $K=5$ images per prompt to form the final dataset, pairing each text prompt with a set of five independently verified images.

\paragraph{Preference Pairs.}
From the filtered dataset, we construct hard-negative preference pairs by exploiting the structured nature of our prompt templates.
For a given prompt, its positive images are the $K{=}5$ verified images sampled for that prompt.
The final filtered data contains approximately 9.2K images for spatial relations, 5.5K for counting, and 3.5K for color attribution.
Hard negatives are drawn from verified images of prompts sharing the same object(s) but expressing a mutually exclusive compositional property.
For spatial prompts, negatives come from the same object pair under all opposing relations (\eg~if the prompt specifies \textit{left}, negatives are drawn from \textit{right}, \textit{top}, and \textit{bottom} for the same pair); for counting, negatives come from the same object at all other counts; for color, from the same object(s) under all other color bindings.
Each of the five positive images is then paired with every negative image from the opposing set, yielding a large collection of $(y, x^+, x^-)$ triplets per prompt.

\begin{figure*}[t]
\centering
\includegraphics[width=0.8\linewidth]{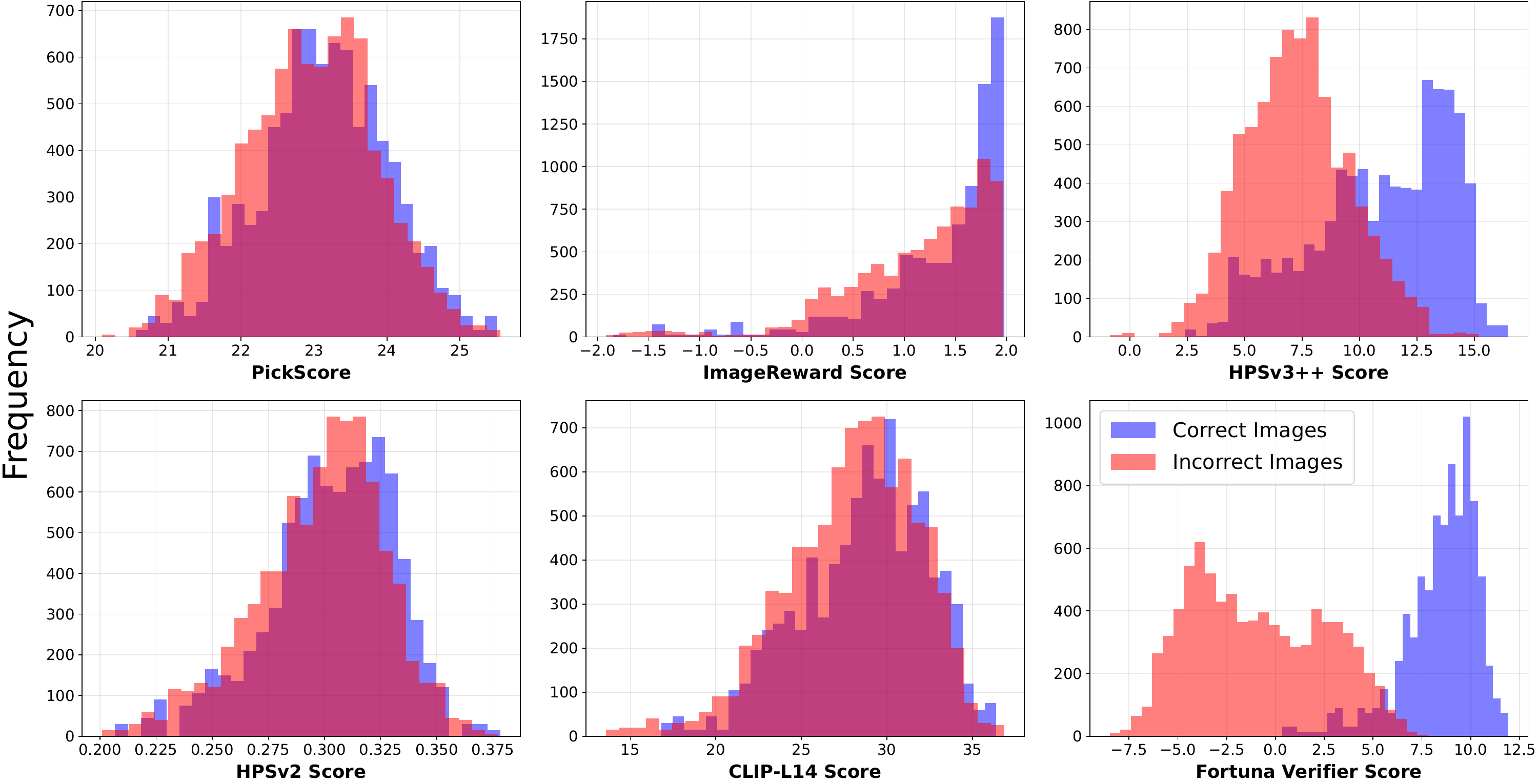}

\caption{\textbf{Verifier score distributions} on the held-out evaluation set of our curated dataset. Correct prompt-aligned images are depicted in blue, while incorrect images are depicted in red.
From left to right,
row 1: PickScore, ImageReward, HPSv3++;
row 2: HPSv2, CLIP-L14, and \verifiername{}.
\textbf{\verifiername{} exhibits clear separation between correct and incorrect samples}.}
\label{fig:five_plots}
\end{figure*}

\paragraph{Data efficiency and reuse.}
Synthetic dataset creation is a one-time effort.
We focus only on creating positive pairs, while the structure of the prompts automatically yields many hard-negative preference pairs.
By pairing each positive with multiple hard negatives, we obtain a large collection of preference pairs from a limited set of images.
Thus, preference training does not require a large dataset (total 18.2K images).
Additionally, once trained, the same pixel-space FV can be reused across T2I backbones without repeating preference training or constructing a new preference dataset.
This is verified with our results on SD3 (\cref{app:quantitative}).

\paragraph{Distribution plots for verifier scores.}
\cref{fig:five_plots} extends \cref{fig:verifier_dists} in the main paper by reporting score distributions on the held-out synthetic dataset for more models.
Apart from HPSv3++, all other reward models are poor verifiers as they are unable to distinguish correct from incorrect images.
HPSv3++ does better, however, is worse than Fortuna Verifier that shows a clean separation.
In fact, it is this separation that allows us to consider a threshold based ITS strategy, \methodS{}.

\section{Training Details}
\label{app:train_details}

\subsection{Verifier Training Details}
\label{app:verifier_training_details}

\paragraph{Verifier Training.}
We finetune CLIP ViT-L/14~\cite{radford2021learning} using LoRA on our preference pairs dataset.
We apply LoRA adapters with rank 16 to the CLIP encoders and optimize the Bradley--Terry~\cite{bradley1952rank} preference objective.
Training is performed with AdamW using a learning rate of $5\times10^{-5}$ and a batch size of 256.
All verifier fine-tuning experiments are conducted on NVIDIA A6000 GPUs.
This stage produces the preference-trained pixel-space verifier used both for final-image scoring and as the teacher model for latent verifier training.

\paragraph{Stage 1: Mapper Training.}
We train a lightweight mapper network $M_\phi$ that projects clean latent estimates $\hat{z}_0$ into an input representation compatible with the CLIP vision encoder.
The mapper is implemented as a lightweight convolutional network with 367K parameters.
During this stage, the preference-trained CLIP vision encoder is frozen, and only the mapper parameters are updated.
We train the mapper using latent-image pairs saved during data generation, minimizing the embedding alignment loss. 
The mapper is optimized with AdamW using a learning rate of $1\times10^{-4}$ and a batch size of 256.

\paragraph{Stage 2: Joint Training.}
After mapper pretraining, we jointly refine the mapper and the latent-side vision encoder through self-distillation. Specifically, we continue training $M_\phi$ while adding a new set of LoRA weights on top of the preference-trained CLIP vision encoder.
The pixel-space branch remains fixed and serves as the teacher, while the latent branch is optimized to match the teacher image embeddings.
We use LoRA rank 8 for this stage.
The newly added LoRA weights are trained with AdamW using a learning rate of $5\times10^{-5}$, while the mapper is further updated with a smaller learning rate of $1\times10^{-5}$.
We use a batch size of 256 throughout this joint training stage.

\subsection{Generative Backbone Settings}
\label{app:backbone_settings}
We evaluate our approach using two text-to-image diffusion backbones: FLUX.1-dev~\cite{flux2024} and SD3-Medium~\cite{esser2024scaling}.
For both models, we use the publicly released weights from the Diffusers library~\cite{von-platen-etal-2022-diffusers}.
Unless otherwise specified, we use the default 28-step denoising schedule with the Euler ODE solver and generate images at a resolution of $1024 \times 1024$.
We use the default guidance scale of 3.5 for FLUX.1-dev and 7.0 for SD3-Medium.

For latent verifier training and evaluation, we extract intermediate clean latent estimates from fixed early denoising steps.
For FLUX.1-dev, we use steps 5, 8, and 14. For SD3-Medium, we use steps 9, 12, and 18.
These steps provide latent states at different stages of the denoising trajectory, allowing us to evaluate the accuracy--efficiency trade-off of early latent verification across backbones.

\subsection{Evaluation Settings}
\label{app:supp_evaluation_settings}
We use Gemini-3.1-Pro as the oracle evaluator for assessing prompt adherence in synthesized images.
For each generated image, the oracle receives the image together with its corresponding text prompt and outputs a binary judgment indicating whether the image satisfies the prompt.
We evaluate three compositional categories: spatial relations, color attribution, and counting.
To ensure consistent evaluation across categories, we use task-specific prompts that explicitly ask the oracle to verify the relevant compositional constraint. 
\cref{fig:count_adherence_prompt,fig:spatial_adherence_prompt,fig:color_adherence_prompt} present the detailed prompts used for evaluation of each of the categories.

We additionally provide results using GPT-6.2 Sol as an evaluator (\cref{tab:gpt62_summary}) and show that our observations hold independent of the choice of evaluator.

\begin{figure*}[t!]
\centering
\noindent\begin{minipage}{\textwidth}
\mdfsetup{%
middlelinewidth=1pt,
backgroundcolor=black!4,
innerleftmargin=0.5cm,
innerrightmargin=0.5cm,
font=\small,
roundcorner=15pt}
\begin{mdframed}
\vspace{0.2em}

Given a prompt: \{input prompt\}. The prompt has two subjects/objects and the spatial relationship between them. You are also given an image. Decide whether the image adheres to the prompt.

\medskip

Instructions:
\begin{enumerate}[leftmargin=*, nosep]
    \item Parse the prompt into the required objects/entities and the spatial relationship.
    \item Inspect the image and verify each required object and required spatial relationship given in the prompt.
    \item All required objects must be present and the spatial relationship satisfied; if any subject is missing or the relationship is contradicted, answer ``no''.
\end{enumerate}

\medskip

Output format:

Answer: Answer with yes or no only.

Explanation: a short explanation on why, referencing the key objects and spatial relation.

\vspace{0.2em}
\end{mdframed}
\end{minipage}
\caption{Gemini Prompt for evaluating image adherence to subject's spatial relationship.}
\label{fig:spatial_adherence_prompt}
\vspace{-1em}
\end{figure*}

\begin{figure*}[t!]
\centering
\noindent\begin{minipage}{\textwidth}
\mdfsetup{%
middlelinewidth=1pt,
backgroundcolor=black!4,
innerleftmargin=0.5cm,
innerrightmargin=0.5cm,
font=\small,
roundcorner=15pt}
\begin{mdframed}
\vspace{0.2em}

Given a prompt: \{input prompt\}. You are also given an image. Your task is to evaluate whether the given image adheres to the text prompt, with a primary focus on the color of the subjects described.

\medskip

Instructions:
\begin{enumerate}[leftmargin=*, nosep]
    \item Subject Verification: Confirm the image contains the correct subject mentioned in the prompt (e.g., if the prompt asks for a dog, ensure the animal is a dog).
    \item Color Verification: Carefully verify that the color of each subject in the image matches the color described in the prompt.
\end{enumerate}

\medskip

Decision Rules:
\begin{itemize}[leftmargin=*, nosep]
    \item YES: The subject(s) match and the color of each subject roughly matches the prompt.
    \item NO: The subject is incorrect, missing, or does not match the prompt.
    \item NO: The color of the subject in the image does not match the color in the prompt.
\end{itemize}

\medskip

Output format:

Answer: Answer with yes or no only.

Explanation: Provide a short explanation detailing the color of each subject in the image.
\vspace{0.2em}
\end{mdframed}
\end{minipage}
\caption{Gemini Prompt for evaluating image adherence to subject color.}
\label{fig:color_adherence_prompt}
\vspace{-1em}
\end{figure*}

\begin{figure*}[t!]
\centering
\noindent\begin{minipage}{\textwidth}
\mdfsetup{%
middlelinewidth=1pt,
backgroundcolor=black!4,
innerleftmargin=0.5cm,
innerrightmargin=0.5cm,
font=\small,
roundcorner=15pt}
\begin{mdframed}
\vspace{0.2em}

Given a prompt: \{input prompt\}. You are also given an image. Your task is to evaluate whether the given image adheres to the text prompt, with a primary focus on the exact quantity of the subject described.

\medskip

Instructions:
\begin{enumerate}[leftmargin=*, nosep]
    \item Subject Verification: Confirm the image contains the correct subject mentioned in the prompt (e.g., if the prompt asks for dogs, ensure the animals are dogs).
    \item Count Verification: Carefully count the distinct, visible instances of each subject in the image.
    \item Include subjects that are partially occluded but clearly identifiable.
    \item Count Check: Compare your count to the number specified in the text prompt.
\end{enumerate}

\medskip

Decision Rules:
\begin{itemize}[leftmargin=*, nosep]
    \item YES: The subject(s) match and the count in the image is exactly equal to the number in the prompt.
    \item NO: The subject is incorrect.
    \item NO: The count in the image is less or more than the number in the prompt.
    \item NO: The subjects are highly occluded and the count is not clear.
\end{itemize}

\medskip

Output format:

Answer: Answer with yes or no only.

Explanation: Provide a short explanation including your count in the image.
\vspace{0.2em}
\end{mdframed}
\end{minipage}
\caption{Gemini Prompt for evaluating image adherence to subject count.}
\label{fig:count_adherence_prompt}
\vspace{-1em}
\end{figure*}

\section{Limitations}
\label{app:limitations}
One key limitation of our approach is that the latent verifier is coupled with the chosen clean-latent estimation step.
This means, we need to train a different mapper at each step \ie~5, 8 and 14.
However, we note that both the mapper and additional LoRA parameters are lightweight, and in practice, we expect only one of them to be deployed and used at scale (\eg~step 8).

\end{document}